\documentclass[11pt]{asiresearch}
\usepackage[T1]{fontenc}
\IfFileExists{XCharter.sty}{\usepackage{XCharter}}{%
  \usepackage{charter}}

\usepackage{textcomp}
\usepackage{amsmath,amssymb,bm}
\usepackage{url}
\usepackage{appendix}
\usepackage{titletoc}

\usepackage{wrapfig}
\usepackage{enumitem}
\usepackage{booktabs,graphicx,multirow,array}
\usepackage{xcolor,colortbl}
\usepackage{caption}
\usepackage{subcaption}
\usepackage{adjustbox}
\usepackage{placeins}
\usepackage{float}
\definecolor{DDLOursRow}{gray}{0.975}
\definecolor{DDLPanelRow}{gray}{0.955}
\newcommand{\DDLBest}[1]{{\bfseries #1}}
\newcommand{\DDLSecond}[1]{\underline{#1}}
\newcommand{\DDLTableStyle}{%
  \normalfont\rmfamily\fontsize{9}{11}\selectfont
  \setlength{\tabcolsep}{3.5pt}%
  \renewcommand{\arraystretch}{1.1}%
  \captionsetup{format=plain,font=small,labelfont=bf,labelsep=space,skip=6pt,
    justification=raggedright,singlelinecheck=false}%
}
\newcommand{\DDLReportTableStyle}{%
  \DDLTableStyle
  \setlength{\tabcolsep}{4pt}%
  \renewcommand{\arraystretch}{1.14}%
}
\newcommand{\DDLCompactTableStyle}{%
  \DDLTableStyle
  \fontsize{8.5}{10.5}\selectfont
  \setlength{\tabcolsep}{1.25pt}%
}
\newcommand{\DDLTableNote}[1]{%
  \par\vspace{4pt}%
  {\normalfont\rmfamily\fontsize{8}{10}\selectfont\raggedright #1\par}%
}
\IfFileExists{algpseudocode.sty}{%
  \usepackage{algorithm}\usepackage{algpseudocode}%
}{
\floatstyle{ruled}
\newfloat{algorithm}{htbp}{loa}
\floatname{algorithm}{Algorithm}
\floatstyle{plain}
\newcounter{ddlline}
\newlength{\ddllevel}
\newenvironment{algorithmic}[1][1]{%
  \setcounter{ddlline}{0}\setlength{\ddllevel}{0pt}%
  \begin{list}{}{\setlength{\leftmargin}{1.55em}\setlength{\topsep}{2pt}%
  \setlength{\itemsep}{0pt}\setlength{\parsep}{0pt}\setlength{\labelsep}{.45em}}%
}{\end{list}}
\newcommand\Require{\item[]\hspace*{-1.55em}\textbf{Require:} }
\newcommand\Ensure{\item[]\hspace*{-1.55em}\textbf{Ensure:} }
\newcommand\State{\stepcounter{ddlline}\item[\scriptsize\arabic{ddlline}:]\hspace*{\ddllevel}\ignorespaces}
\newcommand\For[1]{\State\textbf{for} #1 \textbf{do}\addtolength{\ddllevel}{1.2em}}
\newcommand\If[1]{\State\textbf{if} #1 \textbf{then}\addtolength{\ddllevel}{1.2em}}
\newcommand\EndFor{\addtolength{\ddllevel}{-1.2em}\State\textbf{end for}}
\newcommand\EndIf{\addtolength{\ddllevel}{-1.2em}\State\textbf{end if}}
\newcommand\Comment[1]{\unskip\nobreak\hfill\enspace$\triangleright$~#1}
\newcommand\Return{\textbf{return}\space}
}
\usepackage{tikz}
\usetikzlibrary{arrows.meta,positioning,fit,calc,backgrounds,patterns,decorations.pathreplacing}

\definecolor{figKey}{RGB}{0,114,178}
\definecolor{figVal}{RGB}{0,146,108}
\definecolor{figGate}{RGB}{204,121,0}
\definecolor{figInk}{RGB}{45,50,56}
\definecolor{figLine}{RGB}{128,134,142}
\definecolor{figFill}{RGB}{243,244,246}
\definecolor{figMute}{RGB}{176,184,193}

\tikzset{
  figbase/.style={
    draw=figLine, line width=0.5pt, rounded corners=2pt, align=center,
    inner xsep=5pt, inner ysep=4pt, font=\footnotesize, text=figInk
  },
  figstate/.style={figbase, fill=figFill},
  figkey/.style={figbase, draw=figKey!75, fill=figKey!8},
  figval/.style={figbase, draw=figVal!75, fill=figVal!9},
  figgate/.style={figbase, draw=figGate!80, fill=figGate!10},
  figarrow/.style={
    -{Stealth[length=4.5pt,width=3.6pt]}, line width=0.6pt, draw=figInk!80,
    rounded corners=2pt
  },
  figcarry/.style={figarrow, draw=figLine, line width=0.9pt},
  figop/.style={
    circle, draw=figInk!80, fill=white, line width=0.5pt, inner sep=0pt,
    minimum size=11pt, font=\footnotesize, text=figInk
  },
  fignote/.style={font=\scriptsize, text=figInk!75, align=center, inner sep=1pt},
  figbrace/.style={
    decorate, decoration={brace, amplitude=4pt}, line width=0.5pt, draw=figLine
  },
}

\providecommand{\RR}{\mathbb{R}}

\newcommand{\Pib}{\boldsymbol{\Pi}}

\DeclareMathOperator{\Diag}{Diag}

\title{\huge \bfseries Gated and Higher-Rank Delta Learning}
\author{\textbf{Steve Ta}$^1$~~~~\textbf{Yifan Zhang}$^{1\dagger}$~~~~%
\textbf{Shuzhen Li}$^1$~~~~\textbf{Jianyi Zhang}$^1$~~~~\textbf{Hossein Valavi}$^1$\\[1.5mm]$^1$Princeton University}
\date{\today\\}

\begin{document}
\maketitle

\begin{abstract}
Deep Delta Learning (DDL) corrects one key--value prediction per
sublayer, leaving the residual state unchanged in directions orthogonal
to the key. We derive two extensions from a common weighted ridge
regression objective. In Gated Delta Learning (GDL), a ridge penalty
scales the entire incoming state by $\gamma_l=1-\eta_l\lambda_l$. DDL-2 jointly corrects
the $r$ most recent predictions with an update of rank at most $r$.
GDL-2 combines both extensions. For the resulting update, we derive
a descent condition and the spectrum of the homogeneous operator.
At a fixed pretraining budget, GDL-2 achieves the lowest LAMBADA
perplexity when its learned window weights initially favor the
current key. Initializing those weights equally gives the
highest mean accuracy on BABILong QA1--QA5 with distractors. Rank-1
GDL leads on MQAR and StateBench.
The trained models rely on directions that carry little energy.
Across four windowed checkpoints, the leading singular component
captures 95.8--98.7\% of correction energy on average. Keeping only
that component raises next-token loss on every tested window, even
after we restore the original norm. A layer's influence can also
persist as its write fades. Gating reduces the fraction of a write
retained six layers later, yet skipping the source layer changes
later updates by similar amounts with and without the gate.
\end{abstract}

\projectpage{https://github.com/nanogptpro/nanogptpro}

\section{Introduction}

A residual connection lets each layer write to a state that later
layers can read~\citep{he2016deep}. Even a small component of a write
may affect what those layers compute before the write fades.
Deep Delta Learning (DDL)~\citep{zhang2026deep} reads a value from a
matrix using a key and writes the prediction error back along that key.
This rule adapts the associative memory used in fast-weight
sequence models~\citep{schlag2021linear,yang2024gated,yang2024parallelizing}
to the sequence of layers in a network.

DDL penalizes the squared prediction error on the current key--value
pair (Section~\ref{sec:ddl_background}). If two successive keys are
orthogonal, the second layer leaves the first prediction intact, even
if it has become obsolete. If the keys overlap, correcting the second
prediction can disturb the first without incurring any penalty on
the earlier key.

We change this objective in two ways. Gated Delta Learning
(GDL, Section~\ref{sec:gddl}) adds a ridge penalty on the state. A gradient
step then multiplies the state by $\gamma_l=1-\eta_l\lambda_l$ before
adding the correction, so the layer can attenuate even the components
orthogonal to its key. Higher-rank DDL (DDL-2, Section~\ref{sec:rankr_method})
recomputes the prediction errors on the $r$ most recent pairs and
corrects them jointly. GDL-2 combines the gate and the window
(Figure~\ref{fig:ddl_overview}).

\begin{figure}[H]
    \centering
\captionsetup[subfigure]{
    font=footnotesize,
    justification=raggedright,
    singlelinecheck=false,
    width=\linewidth
}
\captionsetup{
    font=small,
    justification=raggedright,
    singlelinecheck=false,
    width=\linewidth
}
    \begin{subfigure}[t]{0.49\linewidth}
        \centering
    \begin{tikzpicture}[x=1cm,y=1cm]
        \node[figstate, minimum width=1.5cm] (xin)  at (0,0)    {$\Xb_l$};
        \node[figop]                         (plus) at (0,4.85) {$+$};
        \node[figstate, minimum width=1.5cm] (xout) at (0,5.75) {$\Xb_{l+1}$};

        \node[figkey,  minimum width=3.7cm, minimum height=0.95cm] (read)  at (3.05,1.35)
            {\textbf{Read}\\[-1pt] $\kb_l^\top\Xb_l$};
        \node[figval,  minimum width=3.7cm, minimum height=0.95cm] (comp)  at (3.05,2.65)
            {\textbf{Compare}\\[-1pt] $\vb_l^\top-\kb_l^\top\Xb_l$};
        \node[figgate, minimum width=3.7cm, minimum height=0.95cm] (write) at (3.05,3.95)
            {\textbf{Write}\\[-1pt] $\eta_l\kb_l\bigl(\vb_l^\top-\kb_l^\top\Xb_l\bigr)$};

        \draw[figcarry] (xin) -- (plus);
        \draw[figarrow] (plus) -- (xout);
        \node[fignote, anchor=east] at (-0.18,2.65)
            {carry\\[1pt] $\gamma_l\Xb_l$};

        \draw[figarrow] (xin.east) -| (read.south);
        \draw[figarrow] (read) -- (comp);
        \draw[figarrow] (comp) -- (write);
        \draw[figarrow] (write.north) |- (plus.east);

        \node[fignote, text=figKey,  anchor=west, font=\footnotesize] (k) at (5.25,1.35) {$\kb_l$};
        \node[fignote, text=figVal,  anchor=west, font=\footnotesize] (v) at (5.25,2.65) {$\vb_l$};
        \node[fignote, text=figGate, anchor=west, font=\footnotesize] (e) at (5.25,3.95) {$\eta_l$};
        \draw[figarrow, draw=figKey]  (k) -- (read);
        \draw[figarrow, draw=figVal]  (v) -- (comp);
        \draw[figarrow, draw=figGate] (e) -- (write);
    \end{tikzpicture}
        \caption{\textbf{One key (DDL, GDL).} With a unit-norm key,
        $\beta_l=1$ replaces the selected readout in DDL.}
        \label{fig:deep_delta_block}
    \end{subfigure}\hfill
    \begin{subfigure}[t]{0.49\linewidth}
        \centering
    \begin{tikzpicture}[x=1cm,y=1cm]
        \node[figstate, minimum width=1.5cm] (xin)  at (0,0)    {$\Xb_l$};
        \node[figop]                         (plus) at (0,4.85) {$+$};
        \node[figstate, minimum width=1.5cm] (xout) at (0,5.75) {$\Xb_{l+1}$};

        \node[figkey,  minimum width=3.7cm, minimum height=0.95cm] (read)  at (3.05,1.35)
            {\textbf{Read}\\[-1pt] $\Kb_l^\top\Xb_l$};
        \node[figval,  minimum width=3.7cm, minimum height=0.95cm] (comp)  at (3.05,2.65)
            {\textbf{Compare}\\[-1pt] $\Vb_l-\Kb_l^\top\Xb_l$};
        \node[figgate, minimum width=3.7cm, minimum height=0.95cm] (write) at (3.05,3.95)
            {\textbf{Weighted write}\\[-1pt] $\eta_l\Kb_l\Pib_l\bigl(\Vb_l-\Kb_l^\top\Xb_l\bigr)$};

        \draw[figcarry] (xin) -- (plus);
        \draw[figarrow] (plus) -- (xout);
        \node[fignote, anchor=east] at (-0.18,2.65)
            {carry\\[1pt] $\gamma_l\Xb_l$};

        \draw[figarrow] (xin.east) -| (read.south);
        \draw[figarrow] (read) -- (comp);
        \draw[figarrow] (comp) -- (write);
        \draw[figarrow] (write.north) |- (plus.east);

        \node[fignote, text=figKey,  anchor=west, font=\footnotesize] (k) at (5.25,1.35) {$\Kb_l$};
        \node[fignote, text=figVal,  anchor=west, font=\footnotesize] (v) at (5.25,2.65) {$\Vb_l$};
        \node[fignote, text=figGate, anchor=west, font=\footnotesize] (e) at (5.25,3.95) {$\Pib_l$};
        \draw[figarrow, draw=figKey]  (k) -- (read);
        \draw[figarrow, draw=figVal]  (v) -- (comp);
        \draw[figarrow, draw=figGate] (e) -- (write);
    \end{tikzpicture}
        \caption{\textbf{A window of keys (DDL-2, GDL-2).} The correction
        $\Ub_l$ combines up to $r$ errors (Eq.~\eqref{eq:actual_correction}).}
        \label{fig:ddl2_higher_rank_block}
    \end{subfigure}
    \par\bigskip
    \begin{subfigure}[t]{0.49\linewidth}
        \centering
    \begin{tikzpicture}[x=1cm,y=1cm]
        \node[figstate, minimum width=4.6cm] (s0) at (0,0)
            {$\Xb_l$\quad{\scriptsize $B\times T\times d\times d_v$}};
        \node[figstate, minimum width=4.6cm] (s1) at (0,5.75)
            {$\Xb_{l+1}$\quad{\scriptsize $B\times T\times d\times d_v$}};

        \node[figkey,  minimum width=3.5cm, minimum height=0.95cm] (c) at (0.55,1.35)
            {\textbf{Compress}\\[-1pt] $\Xb_l\mapsto\xb_l^{\mathrm{in}}\in\RR^{d}$};
        \node[figval,  minimum width=3.5cm, minimum height=0.95cm] (p) at (0.55,2.65)
            {\textbf{Process}\\[-1pt] $\Fb_l\bigl(\operatorname{RMSNorm}(\xb_l^{\mathrm{in}})\bigr)$};
        \node[figgate, minimum width=3.5cm, minimum height=0.95cm] (r) at (0.55,3.95)
            {\textbf{Rewrite}\\[-1pt] $\Xb_{l+1}=\Xb_l+\beta_l\kb_l\Delta_l$};

        \draw[figarrow] (s0.north -| c) -- (c);
        \draw[figarrow] (c) -- (p);
        \draw[figarrow] (p) -- (r);
        \draw[figarrow] (r) -- (r |- s1.south);

        \draw[figcarry] ([xshift=-1.85cm]s0.north) |- (r.west);
        \node[fignote, anchor=east] at (-1.95,2.65) {persistent\\ state};

        \node[fignote, anchor=west] at (2.5,2.65) {attention or MLP\\ at width $d$};
        \node[fignote, anchor=west] at (2.5,3.95) {$\Delta_l=\vb_l^\top-\kb_l^\top\Xb_l$};
    \end{tikzpicture}
        \caption{\textbf{Shared interface.} Each sublayer operates at width
        $d$ and updates the $d\times d_v$ state. Here we show DDL.}
        \label{fig:ddl_transformer_structure}
    \end{subfigure}\hfill
\begin{subfigure}[t]{0.49\linewidth}
    \centering
\begin{tikzpicture}[x=0.92cm,y=1.32cm,
    cell/.style={minimum width=1.31cm, minimum height=0.62cm, inner sep=1pt,
                 font=\scriptsize},
    hdr/.style={fignote, minimum width=1.31cm}]

    \foreach \x/\sub in {0/{l-s_l+1}, 1.6/{l-s_l+2}, 3.8/{l-1}, 5.4/{l}} {
        \node[hdr]            at (\x,4.72) {$\sub$};
        \node[figgate, cell]  at (\x,3.95) {$\pi_{l,\sub}$};
        \node[figval,  cell]  at (\x,2.65) {$\vb_{\sub}$};
        \node[figkey,  cell]  at (\x,1.35) {$\kb_{\sub}$};
    }
    \foreach \y in {4.72,3.95,2.65,1.35} {
        \node[fignote] at (2.7,\y) {$\cdots$};
    }

    \node[fignote, text=figGate, anchor=east] at (-0.88,3.95) {weights\\[1pt] $\Pib_l$};
    \node[fignote, text=figVal,  anchor=east] at (-0.88,2.65) {values\\[1pt] $\Vb_l$};
    \node[fignote, text=figKey,  anchor=east] at (-0.88,1.35) {keys\\[1pt] $\Kb_l$};
    \node[fignote, anchor=east] at (-0.88,4.72) {sublayer};

    \draw[figbrace] (-0.7,5.02) -- (6.1,5.02)
        node[midway, above=5pt, fignote]
        {causal window $\mathcal{I}_l$:\; $s_l=\min\{r,\,l+1\}$ sublayers};
\end{tikzpicture}
    \caption{\textbf{Causal window.} Each column supplies one key,
    value and weight to the update in (b).}
    \label{fig:ddl2_window}
\end{subfigure}

    \caption{\textbf{From rank-1 to higher-rank residual updates.}
    The carry factor is $\gamma_l=1$ in DDL and DDL-2 and
    $\gamma_l=1-\eta_l\lambda_l$ in GDL and GDL-2.
    Panels (a) and (c) are adapted from \citet{zhang2026deep}.}
    \label{fig:ddl_overview}
\end{figure}

The gate controls how much of the incoming state a layer retains.
The window determines which predictions it can revisit without
widening that state. Reusing earlier keys and values requires
no new parameters if we keep their weights equal (Fixed). We can also learn one
weight per window position at each sublayer. Section~\ref{sec:analysis}
characterizes the update operator and gives a step size that guarantees
descent on the local objective.

We train language models on 49.2B tokens each. The windowed models
use the four most recent key--value pairs. With current-layer
initialization (CLI), GDL-2 achieves the lowest LAMBADA perplexity
(16.81). With uniform initialization (UniformInit), it achieves the highest mean
accuracy on BABILong QA1--QA5 with 1K distractor tokens (50.94\%).
Rank-1 GDL leads on multi-query associative recall and StateBench
(Sections~\ref{sec:results} and~\ref{sec:memory_results}).
On 33-digit addition, one-key DDL leads after 5{,}000 steps and
two-key GDL-2-Fixed leads after 10{,}000, on both exact match and
teacher-forced token accuracy (Section~\ref{sec:synthetic_results}).

To test whether the trained models use the extra directions, we keep
all available keys and replace each correction with its best rank-1
approximation (Section~\ref{sec:correction_rank}). Loss rises in all
four windowed checkpoints even after we restore each correction's norm.
When we project one sublayer at a time in GDL-2-UniformInit, the largest
loss increase occurs at the first MLP. Only two keys are available
there, so projection removes just the second singular component.
Its median energy share is 1.49\%, yet removing it raises loss by 0.321 nats per token.

We trace earlier writes and test the effect of skipping their source
layers (Section~\ref{sec:depth_diagnostics}). Gating reduces the fraction
retained six layers later in all 60 comparisons across five model pairs.
Yet skipping the source changes later updates by similar amounts with
and without the gate. The loss penalty for skipping it is higher in
the gated model in only 30 cases.

\section{Background}
\label{sec:ddl_background}

\subsection{Deep Delta Learning}

Deep Delta Learning (DDL)~\citep{zhang2026deep} adapts the classical Delta rule
to deep residual computation by interpreting each layer as a small associative
memory that predicts a value from a key and then edits its state using the
resulting prediction residual~\citep{schlag2021linear,yang2024gated,
yang2024parallelizing}. Let
$\Xb_l\in\mathbb{R}^{d\times d_v}$ be the layer state, let
$\kb_l\in\mathbb{R}^{d}$ be the current key, and let
$\vb_l\in\mathbb{R}^{d_v}$ be the target value. The state predicts
$\hat{\vb}_l=\Xb_l^\top\kb_l$, and the basic DDL update writes the residual
$\vb_l-\hat{\vb}_l$ back along the key direction:
\begin{equation}
\Xb_{l+1}
=
\Xb_l+\eta_l\kb_l\bigl(\vb_l^\top-\kb_l^\top\Xb_l\bigr)
=
\bigl(\Ib_d-\eta_l\kb_l\kb_l^\top\bigr)\Xb_l
+
\eta_l\kb_l\vb_l^\top ,
\label{eq:ddl_background_update}
\end{equation}
where $\eta_l\ge 0$ is a data-dependent write rate.
Eq.~\eqref{eq:ddl_background_update} is exactly one online gradient step on the
instantaneous squared prediction error
$\frac12\|\Xb^\top\kb_l-\vb_l\|_2^2$. The operator
$\Ib_d-\eta_l\kb_l\kb_l^\top$ retains all components of the state orthogonal
to $\kb_l$ and edits only the one-dimensional subspace spanned by the key,
while the write term $\eta_l\kb_l\vb_l^\top$ injects the target value along
that same direction. The updated prediction on the current key is
$\bigl(1-\eta_l\|\kb_l\|_2^2\bigr)\Xb_l^\top\kb_l+\eta_l\|\kb_l\|_2^2\vb_l$.
Hence, when $0\le \eta_l\|\kb_l\|_2^2\le 1$, DDL interpolates between the old
prediction and the target, and when $\kb_l\neq 0$ and
$\eta_l=\|\kb_l\|_2^{-2}$, it replaces the prediction on $\kb_l$ exactly by
$\vb_l$. Many implementations further parameterize
$\eta_l=\beta_l/(\|\kb_l\|_2^2+\varepsilon)$,
which separates a dimensionless write gain $\beta_l$ from the raw key
magnitude. Figure~\ref{fig:deep_delta_block} shows the rank-1 update
and Figure~\ref{fig:ddl_transformer_structure} shows its
Compress--Process--Rewrite interface.

A rank-1 edit leaves the state undisturbed off the queried direction, but it
can modify only one direction at a time. Higher-rank DDL replaces the rank-1
outer product $\kb_l\kb_l^\top$ by a causal low-rank Gram operator while
preserving the same erase-retain-write structure.

\subsection{Expanded Residual States}
\label{sec:convolutional_interface}

We follow the expanded-state interface of Deep Delta Learning
\citep{zhang2026deep}.  The persistent residual state at sublayer $l$ has
shape $\Xb_l\in\mathbb{R}^{B\times T\times d\times d_v}$, where $B$ is batch
size, $T$ is the token length, $d$ is the Transformer hidden width, and $d_v$
is the number of value channels.  A compressor
$\mathcal{C}_l$ maps the expanded state to a width-$d$ sublayer input, so
the attention and MLP operations keep their original compute
width; only the residual state is expanded.  There are two alternative
compressors.  Channel-axis convolution (CC) mixes the value channels at the
\emph{same token}.  Token-axis convolution (TC) applies a causal depthwise
convolution of length $k_t$ along tokens and then reads out the value
channels with a learned vector.  An optional embedding convolution (EC)
creates the $d_v$ value channels from the token embeddings through a causal
convolution of length $k_e$; without EC, the embedding is repeated across
channels.  Appendix~\ref{app:conv_operators} defines the three operators.
TC and EC have \emph{token-axis} receptive fields, and DDL-2 has a
\emph{layer-axis} window $\mathcal I_l$: TC/EC depend on earlier tokens
within one layer, while DDL-2 combines key--value directions from earlier
layers at the current token.

\begin{figure}[H]
\centering
\begin{tikzpicture}[x=1cm,y=1cm, node distance=0.33cm,
    box/.style={minimum height=0.95cm, inner xsep=3.5pt}]
  \node[figstate, box] (embed)
    {Embeddings\\[-1pt] {\scriptsize $B\times T\times d$}};
  \node[figkey,   box, right=of embed] (ec)
    {\textbf{EC}\\[-1pt] {\scriptsize initialize / repeat}};
  \node[figstate, box, right=of ec] (state)
    {State $\Xb_l$\\[-1pt] {\scriptsize $B\times T\times d\times d_v$}};
  \node[figkey,   box, right=of state] (comp)
    {\textbf{CC / TC}\\[-1pt] {\scriptsize compress}};
  \node[figval,   box, right=of comp] (backbone)
    {RMSNorm\\[-1pt] {\scriptsize + attention / MLP}};
  \node[figgate,  box, right=of backbone] (rewrite)
    {\textbf{Rewrite}\\[-1pt] {\scriptsize DDL / GDL / DDL-2}};
  \node[figstate, box, right=of rewrite] (next) {$\Xb_{l+1}$};

  \draw[figarrow] (embed) -- (ec);
  \draw[figarrow] (ec) -- (state);
  \draw[figarrow] (state) -- (comp);
  \draw[figarrow] (comp) -- (backbone);
  \draw[figarrow] (backbone) -- (rewrite);
  \draw[figarrow] (rewrite) -- (next);

  \draw[figcarry] (state.north) -- ++(0,0.42) -| (rewrite.north);
  \node[fignote, anchor=south]
    at ($(state.north)!0.5!(rewrite.north)+(0,0.47)$) {persistent-state read / carry};

  \node[fignote, text=figKey,  anchor=north]
    at ([yshift=-3pt]ec.south)      {optional; causal\\ along tokens};
  \node[fignote, text=figKey,  anchor=north]
    at ([yshift=-3pt]comp.south)    {CC: token-local\\ TC: causal along tokens};
  \node[fignote, text=figGate, anchor=north]
    at ([yshift=-3pt]rewrite.south) {DDL-2 window:\\ causal along layers};

  \draw[figbrace] ([yshift=-0.95cm]rewrite.south east) -- ([yshift=-0.95cm]comp.south west)
    node[midway, below=5pt, fignote]
      {one sublayer, repeated for every attention and MLP block};
\end{tikzpicture}
\caption{
\textbf{Expanded-state interface.}
EC initializes the expanded state once, CC/TC compress its current content for each width-$d$ attention or MLP sublayer, and the selected DDL-family rule rewrites the persistent expanded state through depth.
CC is token-local; TC and EC are causal along tokens; in DDL-2, the key window is causal along layers.
}
\label{fig:conv_interface}
\end{figure}
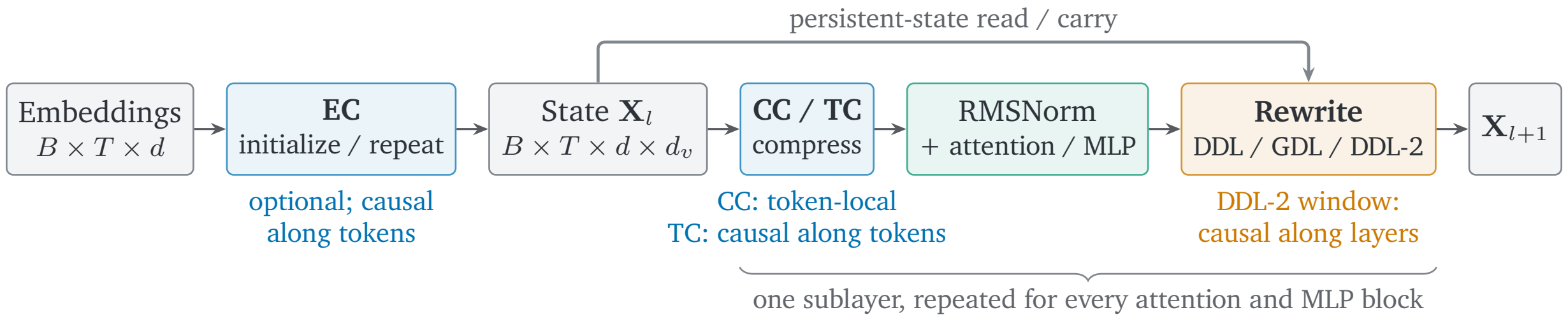

\paragraph{Variant notation.}
In this paper, bare \textbf{DDL-CC} and \textbf{DDL-TC} mean the CC and
TC compressors with repeated-embedding initialization, respectively; the
\textbf{-EC} suffix enables learnable embedding convolution.  The original
DDL reference uses CC/TC as the names of its default EC-enabled
configurations~\citep{zhang2026deep}.  \textbf{GDL} in place of DDL adds the
ridge-controlled global retention of Section~\ref{sec:gddl}, so GDL-CC-EC is
DDL-CC-EC with the gate.  \textbf{DDL-2} replaces the rank-1 correction with the causal higher-rank
update of Section~\ref{sec:rankr_method}, and \textbf{GDL-2} is DDL-2 with the gate.  All DDL-2 and GDL-2 models use the CC-EC configuration, so their names
carry no compressor suffix.  In both families, \textbf{-Fixed} gives all
pairs in the window equal weight throughout training
(Eq.~\eqref{eq:rankr_gradient_update}).  The other two variants learn the
weights (Section~\ref{subsec:weighted_rankr}).  \textbf{-UniformInit}
starts with equal weights, while \textbf{-CLI} initially concentrates the
weight on the current layer.  All variants keep the attention and MLP
width fixed.
In the reference expanded-state configurations, $d_v=4$ and $k_t=k_e=4$
\citep{zhang2026deep}.  DDL-2 and GDL-2 use $d_v=4$ and $k_e=4$, and the
windowed language models use $r=4$ consecutive sublayer updates.

\section{Gated Delta Learning}
\label{sec:gddl}

GDL is rank-1 DDL with a ridge penalty on the state;
Section~\ref{sec:analysis} derives it as a gradient step on the penalized
objective.
For a layer state $\Xb_l\in\mathbb{R}^{d\times d_v}$, key
$\kb_l\in\mathbb{R}^{d}$, target $\vb_l\in\mathbb{R}^{d_v}$, and ridge
coefficient $\lambda_l\ge 0$, define
\[
\eta_l
:=
\frac{\beta_l}{\|\kb_l\|_2^2+\lambda_l+\varepsilon},
\qquad
\gamma_l:=1-\eta_l\lambda_l,
\qquad
\beta_l\in(0,2).
\]
The GDL update is
\begin{equation}
\Xb_{l+1}
=
\gamma_l\Xb_l
+
\eta_l\kb_l\bigl(\vb_l^\top-\kb_l^\top\Xb_l\bigr).
\label{eq:gddl_update}
\end{equation}
Equivalently,
\[
\Xb_{l+1}
=
\bigl(\gamma_l\Ib_d-\eta_l\kb_l\kb_l^\top\bigr)\Xb_l
+
\eta_l\kb_l\vb_l^\top .
\]
The coefficient $\gamma_l$ controls global retention, while the rank-1
correction erases the current prediction $\kb_l^\top\Xb_l$ and writes the
target $\vb_l^\top$. A positive carry gate additionally requires
$\eta_l\lambda_l\le 1-\varepsilon_\gamma$, a constraint separate from the
descent condition in Section~\ref{sec:analysis}.

When $\lambda_l=0$, we have $\gamma_l=1$, and
Eq.~\eqref{eq:gddl_update} reduces to the rank-1 DDL update.

\section{Higher-Rank Deep Delta Learning}
\label{sec:rankr_method}

Index attention and MLP updates consecutively by $l=0,1,\ldots$.
For each token, update $l$ uses the most recent $s_l$ pairs, including
its own (Figure~\ref{fig:ddl2_window}). The window size $r$ caps the
number of available pairs,

\[
s_l:=\min\{r,l+1\},
\qquad
\mathcal{I}_l:=\{l-s_l+1,\ldots,l\}.
\]
Following the causal windows in FALCON-3~\citep{zhang2026fast},
we collect keys as columns and values as rows,

\[
\Kb_l
=
\bigl[\kb_{l-s_l+1},\kb_{l-s_l+2},\ldots,\kb_l\bigr]
\in\mathbb{R}^{d\times s_l},
\qquad
\Vb_l
=
\begin{bmatrix}
\vb_{l-s_l+1}^\top \\
\vb_{l-s_l+2}^\top \\
\vdots \\
\vb_l^\top
\end{bmatrix}
\in\mathbb{R}^{s_l\times d_v}.
\]
The direct higher-rank analogue of GDL is one gradient step of size $\eta_l$
on the causal windowed ridge objective
\begin{equation}
\mathcal{L}^{(r)}_l(\Xb)
=
\frac{1}{2s_l}\|\Kb_l^\top\Xb-\Vb_l\|_F^2
+
\frac{\lambda_l}{2}\|\Xb\|_F^2 ,
\label{eq:rankr_ridge_objective}
\end{equation}
which gives
\begin{equation}
\Xb_{l+1}
=
\gamma_l\Xb_l
+
\frac{\eta_l}{s_l}\Kb_l(\Vb_l-\Kb_l^\top\Xb_l),
\qquad
\gamma_l:=1-\eta_l\lambda_l .
\label{eq:rankr_gradient_update}
\end{equation}
With one pair, Eq.~\eqref{eq:rankr_gradient_update} reduces to GDL.
Setting $\lambda_l=0$ as well recovers the original DDL update.

\subsection{Weighted Higher-Rank DDL}
\label{subsec:weighted_rankr}

The uniform average in Eq.~\eqref{eq:rankr_ridge_objective} can be replaced by
learned causal nonnegative weights $\pi_{l,i}\ge 0$, $i\in\mathcal{I}_l$,
that sum to one. Collect them, in the same ordering as $\Kb_l$ and $\Vb_l$,
in the diagonal matrix
$\Pib_l:=\Diag\bigl(\pi_{l,l-s_l+1},\ldots,\pi_{l,l}\bigr)\in\mathbb{R}^{s_l\times s_l}$.
By default, $\pi_l$ is a learned simplex vector, independent of the current
activations, keys, values, and state; we parameterize it as a softmax over
trainable logits. The weighted causal ridge objective is
\begin{equation}
\mathcal{L}^{(r,\pi)}_l(\Xb)
=
\frac12
\sum_{i\in\mathcal{I}_l}
\pi_{l,i}\|\Xb^\top\kb_i-\vb_i\|_2^2
+
\frac{\lambda_l}{2}\|\Xb\|_F^2 ,
\label{eq:weighted_rankr_ridge_objective}
\end{equation}
and one gradient step with step size $\eta_l$, taken with $\Pib_l$ held fixed,
gives
\begin{equation}
\Xb_{l+1}
=
\gamma_l\Xb_l
+
\eta_l\Kb_l\Pib_l\bigl(\Vb_l-\Kb_l^\top\Xb_l\bigr),
\qquad
\gamma_l:=1-\eta_l\lambda_l .
\label{eq:weighted_rankr_gradient_update}
\end{equation}

Uniform initialization (UniformInit) assigns each pair weight $1/s_l$ and recovers
Eq.~\eqref{eq:rankr_gradient_update}. Current-layer initialization (CLI)
concentrates the weight on the newest pair. In the one-hot limit,
$\pi_{l,l}=1$, the update reduces to rank-1 DDL without the gate and
rank-1 GDL with it, for the same step size.
Finite softmax logits approximate this limit. Training can shift weight
to older pairs under either initialization (Appendix~\ref{app:derivations}).

\paragraph{Rank of the correction.}
Let $\Delta_l=\Vb_l-\Kb_l^\top\Xb_l$ collect the prediction errors
at the incoming state (Figure~\ref{fig:ddl2_higher_rank_block}).
Differentiating Eq.~\eqref{eq:weighted_rankr_ridge_objective} at $\Xb_l$
gives $\lambda_l\Xb_l-\Kb_l\Pib_l\Delta_l$. Subtracting this gradient
times $\eta_l$ separates the scalar carry from the additive correction,
\begin{equation}
  \Ub_l := \Xb_{l+1}-\gamma_l\Xb_l
  = \eta_l\Kb_l\Pib_l\Delta_l \in \RR^{d\times d_v}.
  \label{eq:actual_correction}
\end{equation}
Factoring $\Kb_l\Pib_l\Delta_l$ as
$(\Kb_l\Pib_l^{1/2})(\Pib_l^{1/2}\Delta_l)$ gives
\begin{equation}
  \operatorname{rank}(\Ub_l)
  \le \min\{\operatorname{rank}(\Kb_l\Pib_l^{1/2}),
             \operatorname{rank}(\Delta_l)\}
  \le \min\{d,d_v,s_l\}.
  \label{eq:correction_bound}
\end{equation}
The first inequality follows because the column space of the product
lies in that of its left factor and its row space lies in that of
$\Delta_l$. The bound is attainable even with fixed uniform weights
(Appendix~\ref{app:proofs}). At $d_v=4$, four keys permit
a rank-4 correction. With more keys the model can revisit additional
errors, but the correction still has four columns.

\section{Analysis}
\label{sec:analysis}

Each update above is one gradient step on a local ridge objective. We state
the results for the weighted update in
Eq.~\eqref{eq:weighted_rankr_gradient_update}. The unweighted update is the
case $\Pib_l=s_l^{-1}\Ib_{s_l}$, and GDL is the case $s_l=1$.
Appendix~\ref{app:proofs} gives the proofs, with each special case written
out.

\begin{proposition}[Gradient step and descent]
\label{prop:descent}
Fix a layer $l$ and hold $\Pib_l$ fixed. The update in
Eq.~\eqref{eq:weighted_rankr_gradient_update} is exactly one gradient step of
size $\eta_l$ on $\mathcal{L}^{(r,\pi)}_l$, which is smooth with constant
\[
L_l^{(r,\pi)}
=
\|\Kb_l\Pib_l^{1/2}\|_2^2+\lambda_l .
\]
Let $\Xb_l^+$ denote the post-update state. If
$\eta_l\in(0,2/L_l^{(r,\pi)})$, then
\[
\mathcal{L}^{(r,\pi)}_l(\Xb_l^+)
\le
\mathcal{L}^{(r,\pi)}_l(\Xb_l)
-
\frac{\eta_l(2-\eta_l L_l^{(r,\pi)})}{2}
\|\nabla_{\Xb}\mathcal{L}^{(r,\pi)}_l(\Xb_l)\|_F^2 .
\]
The normalized choice
$\eta_l=\beta_l/(\|\Kb_l\Pib_l^{1/2}\|_2^2+\lambda_l+\varepsilon)$ with
$\beta_l\in(0,2)$ is a valid descent step whenever $L_l^{(r,\pi)}>0$. For the
unweighted update the constant is
$L_l^{(r)}=\|\Kb_l\|_2^2/s_l+\lambda_l$, and for GDL it is
$L_l^{(1)}=\|\kb_l\|_2^2+\lambda_l$.
\end{proposition}

\begin{proposition}[Spectrum of the homogeneous operator]
\label{prop:spectrum}
Let $\tau_1,\ldots,\tau_{\tilde q_l}$ be the nonzero singular values of
$\Kb_l\Pib_l^{1/2}$, where
$\tilde q_l=\operatorname{rank}(\Kb_l\Pib_l^{1/2})$. The homogeneous operator
in Eq.~\eqref{eq:weighted_rankr_gradient_update},
\[
\Mb_l^{(r,\pi)}
=
(1-\eta_l\lambda_l)\Ib_d-\eta_l\Kb_l\Pib_l\Kb_l^\top ,
\]
has eigenvalues $1-\eta_l\left(\lambda_l+\tau_j^2\right)$,
$j=1,\ldots,\tilde q_l$, on $\operatorname{range}(\Kb_l\Pib_l^{1/2})$ and
$1-\eta_l\lambda_l$ on
$\operatorname{null}\bigl((\Kb_l\Pib_l^{1/2})^\top\bigr)$. For the unweighted
update, $\tau_j^2=\sigma_j^2/s_l$, where $\sigma_j$ are the nonzero singular
values of $\Kb_l$. For GDL, the eigenvalues are
$\gamma_l-\eta_l\|\kb_l\|_2^2$ on $\operatorname{span}(\kb_l)$ and $\gamma_l$
on $\kb_l^\perp$.
\end{proposition}

The implementation in Eq.~\eqref{eq:gddl_impl_update} uses the normalized
key $\hat{\kb}_l$ and the effective penalty $\lambda_{\mathrm{eff},l}$.
It clips $\eta_l\lambda_{\mathrm{eff},l}$ to $[0,1-\varepsilon_\gamma]$
to keep the carry positive. When clipping is inactive, the update is
exactly the gradient step above with these substitutions.

\section{Experiments}
\label{sec:experiments}

We compare language models at a fixed token budget and vary the window
size in a separate arithmetic task. We then measure throughput, trace
the influence of earlier writes and test which correction directions
affect predictions. Appendix~\ref{app:full_experiments} reports scores by task.

\subsection{Experimental Setup}
\label{sec:experimental_setup}

\paragraph{Language-model pretraining.}
We train models with 353M--358M parameters for 100{,}000 steps on FineWeb-Edu,
using sequence length 1{,}024 and a global batch of 480 sequences
(approximately 49.2B training tokens). All runs use \texttt{width-muP}.
The Transformer baseline uses multi-head attention with RoPE. We compare
against HyperConnections, mHC, Attention Residual, and Linear Depth Memory (LDM)~\citep{gonzalez2026depthmemory},
as well as rank-1 DDL, GDL, and the causal-window updates DDL-2 and
GDL-2. The language benchmarks include five windowed models
(Table~\ref{tab:perplexity_results_medium}) with $r=4$ and $d_v=4$.
The depth diagnostics cover four of them, excluding DDL-2-UniformInit.
Table~\ref{tab:model_sizes} gives the reference backbones.
Appendix~\ref{app:throughput} compares parameter counts for fixed
and learned weights.

\paragraph{Language modeling and downstream tasks.}
We report perplexity per token on FineWeb-Edu at step
100{,}000~\citep{lozhkov2024fineweb}, per whitespace-delimited word on
WikiText-2~\citep{merity2016pointer}, and on the final word of each
LAMBADA example~\citep{paperno2016lambada}. We also report final-word
accuracy on LAMBADA. For Dolma, Subreddits, ArXiv, and
GitHub~\citep{soldaini2024dolma,gao2020pile}, we use the shared GPT-2
tokenizer because code and LaTeX often contain long strings without
spaces.

For each of the zero-shot and one-shot settings, we average accuracy
over ten tasks with equal weight. These are PIQA~\citep{bisk2020piqa},
HellaSwag~\citep{zellers2019hellaswag}, WinoGrande~\citep{sakaguchi2020winogrande},
ARC-Easy and ARC-Challenge~\citep{clark2018think},
OpenBookQA~\citep{mihaylov2018can}, SIQA~\citep{sap2019socialiqa},
SciQ~\citep{welbl2017crowdsourcing}, RACE~\citep{lai2017race}, and
ReCoRD~\citep{zhang2018record}.

\paragraph{Recall, retrieval, and state tracking.}
We evaluate rare-bigram associative recall (AR-hit),
multi-query associative recall (MQAR)~\citep{arora2023zoology}, SWDE and FDA
extraction~\citep{arora2024simple}, BABILong~\citep{kuratov2024babilong}
without added text (0K) and with approximately 1{,}000 tokens of distractor
prose (1K), StateBench~\citep{petty2026fine}, and
RULER~\citep{hsieh2024ruler} at 1{,}024 tokens.
Appendix~\ref{app:memory_protocols} describes each benchmark and its
protocol. The main results are in Tables~\ref{tab:main_memory}
and~\ref{tab:babilong-statebench}.

\paragraph{Length extrapolation.}
We repeat the three single-needle tasks at 2K, 4K,
and 8K tokens, beyond the 1{,}024-token pretraining context
(Table~\ref{tab:main_sniah}). We evaluate arithmetic on separately
trained models (Section~\ref{sec:synthetic_results}).

The label 1K denotes a 1{,}024-token context for RULER and single-needle
retrieval, and the approximate length of the distractor text for BABILong.
The BABILong 0K and 1K protocols also differ in answer budget and in the
handling of over-length prompts (Appendix~\ref{app:memory_protocols}). In all
tables, Pre-LN denotes the Transformer+RoPE baseline, and each language-model
result is from one checkpoint per model.

\paragraph{Controlled diagnostics.}
We train separate models on \texttt{last\_sum}, \texttt{interval\_sum}
and variable-digit addition. Only the answer suffix contributes to
the next-token loss. We report exact match for each task and also
measure teacher-forced token accuracy for addition
(Table~\ref{tab:experimental_tracks}).

\subsection{Language Modeling And Downstream Performance}
\label{sec:results}

\paragraph{Language modeling.}
GDL-2-CLI reduces LAMBADA perplexity from 24.29 for Pre-LN to 16.81
and raises final-word accuracy from 39.96\% to 44.67\%
(Table~\ref{tab:main_quality}). The best checkpoint varies across corpora.
GDL-TC-EC has the lowest WikiText-2 perplexity (22.87), and Attention
Residual (Full) has the lowest FineWeb-Edu perplexity (12.93).
At equal parameter count, DDL-2-Fixed improves on DDL-CC-EC on LAMBADA
(18.25 vs.\ 19.02) but trails it on FineWeb-Edu (13.14 vs.\ 13.06).

\paragraph{Downstream accuracy.}
Across ten tasks, DDL-2-CLI has the highest mean zero-shot accuracy
(54.56\% compared with 52.86\% for Pre-LN). GDL-TC-EC leads in the
one-shot setting (55.58\% compared with 53.45\%). Excluding
the $d_v=1$ ablation, the DDL variants span less than one percentage
point in each setting. Tables~\ref{tab:accuracy_results_medium}
and~\ref{tab:accuracy_results_oneshot_full} report individual tasks.

\begin{table}[!htbp]
\centering
\DDLReportTableStyle
\caption{Language modeling at a matched \(\approx\)49.2B-token budget. All columns are perplexity (lower is better); the second header row gives the unit each column is normalized by. Bold is best and underline is second-best, across the full checkpoint set; a second-best checkpoint that is not shown is left unmarked.}
\label{tab:main_quality}
\begin{tabular*}{\linewidth}{@{}l@{\extracolsep{\fill}}rrrrrrr@{}}
\toprule
& \multicolumn{7}{c}{\textbf{Perplexity} $\downarrow$} \\
\cmidrule(l){2-8}
\textbf{Model} & WikiText-2 & FineWeb & LAMBADA & Dolma & Subreddits & ArXiv & GitHub \\
{\scriptsize normalized per} & {\scriptsize word} & {\scriptsize token} & {\scriptsize final word} & {\scriptsize token} & {\scriptsize token} & {\scriptsize token} & {\scriptsize token} \\
\midrule
Pre-LN & 27.50 & 13.60 & 24.29 & 23.15 & 57.45 & 29.61 & 11.11 \\
\midrule
HyperConnections & 26.79 & 13.04 & 19.53 & 32.36 & 154.83 & 27.90 & 11.20 \\
mHC & 23.83 & 13.12 & 18.71 & 19.00 & 43.06 & \DDLBest{23.11} & 8.38 \\
Attention Residual (Full) & 23.26 & \DDLBest{12.93} & 20.16 & 18.86 & 43.42 & \DDLSecond{23.54} & 8.58 \\
Attention Residual (Block=8) & 23.79 & 13.38 & 24.76 & \DDLSecond{18.09} & 37.01 & 24.24 & 9.04 \\
Linear Depth Memory & 25.71 & \DDLSecond{12.97} & \DDLSecond{17.32} & 28.37 & 113.16 & 27.28 & 10.34 \\
\addlinespace[2pt]\midrule
\multicolumn{8}{@{}l}{\textit{Rank-1 DDL and GDL}} \\
DDL-CC & 23.66 & 13.14 & 18.50 & 18.54 & 42.00 & 24.89 & 8.70 \\
DDL-CC-EC & 23.82 & 13.06 & 19.02 & 19.59 & 46.46 & 25.16 & 9.02 \\
DDL-TC-EC & \DDLSecond{22.88} & 13.04 & 17.80 & 18.13 & \DDLBest{36.63} & 25.84 & 9.33 \\
GDL-CC & 23.38 & 13.13 & 18.35 & 18.36 & 41.72 & 25.17 & 8.41 \\
GDL-CC-EC & 23.32 & 13.12 & 18.15 & 18.91 & 43.59 & 23.91 & \DDLSecond{8.36} \\
GDL-TC-EC & \DDLBest{22.87} & 13.06 & 18.18 & \DDLBest{17.91} & \DDLSecond{36.95} & 25.53 & 8.76 \\
\addlinespace[2pt]\midrule
\multicolumn{8}{@{}l}{\textit{Higher-rank DDL-2 and GDL-2}} \\
DDL-2-Fixed & 23.27 & 13.14 & 18.25 & 18.67 & 42.09 & 24.75 & 8.72 \\
DDL-2-CLI & 23.28 & 13.10 & 17.87 & 18.15 & 40.94 & 23.97 & 8.46 \\
GDL-2-CLI & 23.39 & 13.08 & \DDLBest{16.81} & 18.53 & 39.86 & 25.00 & 9.03 \\
GDL-2-UniformInit & 23.51 & 13.09 & 18.94 & 18.94 & 45.43 & 23.63 & \DDLBest{8.32} \\
\bottomrule
\end{tabular*}
\DDLTableNote{Token is a GPT-2 BPE token and word is a whitespace-separated word. FineWeb is $\exp(\mathrm{validation\ loss})$ at step 100k. LAMBADA scores only the final word of each passage. Dolma, Subreddits, ArXiv, and GitHub are exponentiated average negative log-likelihood per token.}
\end{table}

\subsection{Associative Recall, Evidence Retrieval, And State Tracking}
\label{sec:memory_results}

\paragraph{Associative recall and extraction.}
GDL-2-UniformInit recalls 75.00\% of the rare bigrams in AR-hit and 69.26\%
of those separated by 65--1{,}024 tokens. It also leads on FDA extraction
and on BABILong without distractors (Table~\ref{tab:main_memory}).
When a prompt requires several answers, the strongest configuration
changes. Rank-1 GDL-CC leads on MQAR (22.57\%) and RULER multi-value
retrieval (80.65\%), and mHC leads on RULER multi-query retrieval (74.80\%).

\begin{table}[!htbp]
\centering
\DDLReportTableStyle
\caption{Associative memory, extraction, and retrieval at or within the 1{,}024-token training context (accuracy, \%). Higher is better. Bold is best and underline is second-best across the full checkpoint set; a second-best checkpoint that is not shown is left unmarked.}
\label{tab:main_memory}
\begin{tabular*}{\linewidth}{@{}l@{\extracolsep{\fill}}rrrrrrr@{}}
\toprule
& \multicolumn{3}{c}{\textbf{Associative recall}} & \multicolumn{2}{c}{\textbf{Extraction / tracking}} & \multicolumn{2}{c}{\textbf{RULER}} \\
\cmidrule(lr){2-4}\cmidrule(lr){5-6}\cmidrule(l){7-8}
\textbf{Model} & MQAR & AR-hit & Lag $\geq$65 & FDA & QA1--5 & MQ & MV \\
\midrule
Pre-LN & 10.83 & 71.05 & 65.63 & 8.98 & 46.36 & 38.20 & 52.55 \\
\midrule
HyperConnections & 10.30 & 72.11 & 66.65 & 10.80 & 42.27 & \DDLSecond{71.20} & 77.05 \\
mHC & 12.75 & 73.04 & 67.78 & 11.80 & 51.50 & \DDLBest{74.80} & \DDLSecond{79.10} \\
Attention Residual (Full) & 16.92 & 71.09 & 65.84 & 12.07 & 48.40 & 58.40 & 74.75 \\
Attention Residual (Block=8) & 15.07 & 71.24 & 66.75 & 10.44 & 43.61 & 42.05 & 46.30 \\
Linear Depth Memory & 17.82 & 72.85 & 67.68 & 13.52 & 49.32 & 67.85 & 71.70 \\
\addlinespace[2pt]\midrule
DDL-CC-EC & 12.84 & 73.20 & \DDLSecond{68.11} & 11.71 & 45.28 & 57.70 & 73.05 \\
GDL-CC & \DDLBest{22.57} & 73.18 & 67.00 & 8.44 & 44.68 & 69.90 & \DDLBest{80.65} \\
GDL-CC-EC & 19.15 & 73.58 & 67.76 & 9.17 & 45.09 & 46.10 & 62.30 \\
GDL-TC-EC & \DDLSecond{20.66} & 72.95 & 67.16 & 14.43 & 50.34 & 68.70 & 78.60 \\
\addlinespace[2pt]\midrule
DDL-2-Fixed & 15.80 & 72.40 & 67.47 & 12.34 & 45.14 & 60.80 & 75.15 \\
DDL-2-CLI & 10.59 & \DDLSecond{73.80} & 67.89 & 13.88 & 43.23 & 38.85 & 54.55 \\
GDL-2-CLI & 18.49 & 72.77 & 66.43 & 10.25 & \DDLSecond{52.72} & 71.05 & 69.25 \\
GDL-2-UniformInit & 18.85 & \DDLBest{75.00} & \DDLBest{69.26} & \DDLBest{16.61} & \DDLBest{53.78} & 60.35 & 72.35 \\
\bottomrule
\end{tabular*}
\DDLTableNote{AR-hit lag bins use token distance. FDA is an extraction benchmark; QA1--5 is the BABILong (0K) mean. MQ and MV are RULER multi-query and multi-value tasks. Full lag profiles, SWDE, QA7/QA8, and the RULER multi-key breakdown are in Appendix~\ref{app:full_experiments}.}
\end{table}
\paragraph{Evidence retrieval and state tracking.}
With 1K distractor tokens, GDL-2-UniformInit raises mean BABILong accuracy
from 33.48\% for Pre-LN to 50.94\% (Table~\ref{tab:babilong-statebench}).
It leads on QA1, QA2, and QA4. GDL-2-CLI leads on QA3 and Attention
Residual (Full) on QA5. On StateBench, which requires tracking changes
to variables, the two highest scores come from rank-1 models.
GDL-TC-EC reaches 56.58\% and DDL-TC-EC reaches 53.09\%, compared
with 41.07\% for Pre-LN.

\begin{table}[!htbp]
\centering
\DDLReportTableStyle
\caption{BABILong evidence retrieval and StateBench state tracking at the
1{,}024-token evaluation setting (accuracy, \%). Higher is better.
BABILong (1K) inserts distractor text around relevant facts; StateBench
aggregates four classes of variable-update problems.}
\label{tab:babilong-statebench}
\begin{tabular*}{\linewidth}{@{}l@{\extracolsep{\fill}}rrrrrr@{}}
\toprule
 & \multicolumn{5}{c}{\textbf{BABILong (1K)}} & \textbf{StateBench} \\
\cmidrule(lr){2-6}\cmidrule(l){7-7}
\textbf{Model} & \textbf{QA1} & \textbf{QA2} & \textbf{QA3} & \textbf{QA4} & \textbf{QA5} & \textbf{Aggregate} \\
\midrule
Pre-LN                     & 37.10 & 25.23 & 27.38 & 24.12 & 53.56 & 41.07 \\
\midrule
HyperConnections             & 41.30 & 23.82 & 32.37 & 47.65 & 61.38 & 47.89 \\
mHC                          & 46.50 & 30.23 & 35.96 & 44.14 & 72.62 & 44.52 \\
Attention Residual (Full)    & 33.20 & 27.83 & 40.49 & 44.64 & \DDLBest{72.82} & 49.06 \\
Attention Residual (Block=8) & 31.60 & 25.13 & 34.11 & 42.84 & 51.96 & 35.86 \\
Linear Depth Memory          & 22.80 & 27.83 & 37.94 & \DDLSecond{48.75} & \DDLSecond{72.72} & 43.46 \\
\addlinespace[2pt]\midrule
\multicolumn{7}{@{}l}{\textit{Rank-1 DDL and GDL}} \\
DDL-TC-EC                    & 45.60 & 28.83 & 32.60 & 40.84 & 70.71 & \DDLSecond{53.09} \\
DDL-CC-EC                    & 38.90 & 26.33 & 40.14 & 42.54 & 57.57 & 49.73 \\
GDL-TC-EC         & 46.80 & \DDLSecond{31.63} & \DDLSecond{47.80} & 38.24 & 71.72 & \DDLBest{56.58} \\
\addlinespace[2pt]\midrule
\multicolumn{7}{@{}l}{\textit{Higher-rank DDL-2 and GDL-2}} \\
DDL-2-CLI                    & \DDLSecond{46.90} & 31.23 & 32.02 & 45.15 & 67.40 & 47.92 \\
GDL-2-CLI          & 43.90 & 27.93 & \DDLBest{49.65} & 46.35 & 66.90 & 47.27 \\
GDL-2-UniformInit      & \DDLBest{50.40} & \DDLBest{36.64} & 41.88 & \DDLBest{54.35} & 71.41 & 45.52 \\
\bottomrule
\end{tabular*}
\DDLTableNote{BABILong (1K) uses two-shot greedy generation with case-insensitive
substring answer matching. Examples that exceed 1{,}024 tokens after reserving
32 answer tokens are excluded, leaving approximately 860--1{,}000 examples
per task. The StateBench aggregate covers four difficulty levels, with
18{,}000 examples per model.
Bold/underline mark the best/second-best score among the displayed models.
Pre-LN denotes the Transformer+RoPE baseline. The 0K BABILong protocol differs; see Appendix~\ref{app:memory_protocols}.}
\end{table}

\paragraph{Retrieval beyond the pretraining context.}
At 4K tokens, DDL-TC averages 15.53\% on the three S-NIAH tasks,
compared with 3.87\% for Linear Depth Memory and 0.00\% for Pre-LN
and mHC. At 8K, GDL-TC-EC leads
with 6.87\%, followed by DDL-TC and DDL-TC-EC at 6.80\% each
(Tables~\ref{tab:main_sniah} and~\ref{tab:sniah}).

\subsection{Synthetic Arithmetic Tasks}
\label{sec:synthetic_results}
\begingroup
\setlength{\intextsep}{6pt plus 1pt minus 1pt}
\captionsetup{skip=6pt}

\paragraph{One key leads early on addition.}
We train on 1--32 digits per operand and test on 33, averaging over
five seeds. At 5{,}000 steps, DDL-CC-EC leads all nine configurations
on exact match (93.95\%) and token accuracy (99.82\%). At 10{,}000
steps, two-key GDL-2-Fixed leads on both (91.54\% and 99.72\%). Its exact match beats DDL-CC-EC
by 4.77 points on average, with wins on three of five seeds.

\paragraph{One-key controls.}
GDL-2-Fixed weights all active pairs equally and GDL-2-CLI learns the weights.
With $r=1$ the only weight is one in either case.
GDL-CC-EC and GDL (window) implement the same gated rule in separate
runs. We count the shared window runs once. DDL-CC-EC
is ungated. All three have correction rank at most one
(Eq.~\eqref{eq:correction_bound}). Comparing DDL-CC-EC with two-key
GDL-2-Fixed changes both the gate and the window.

\begin{figure}[!tbp]
  \centering
  \includegraphics[width=\linewidth]{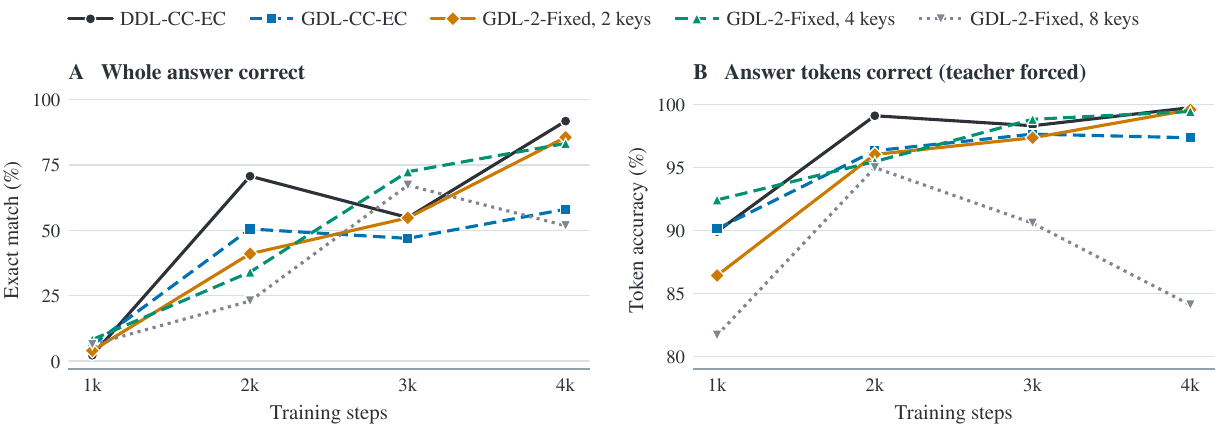}
  \caption{\textbf{One-key DDL learns 33-digit addition early.}
  At 2k steps, DDL-CC-EC reaches 70.70\% exact match and 99.09\%
  token accuracy. Two-key GDL-2-Fixed reaches 41.04\% and 96.02\%.
  We show the four probes with all five seeds, each with 1{,}024
  pairs per run. Both metrics use teacher forcing.}
  \label{fig:addition_learning}
\end{figure}

\endgroup

\paragraph{Correct tokens can still give a wrong sum.}
At 10{,}000 steps, GDL (window) with seed 47 reaches 95.88\% token
accuracy but zero exact match on 33-digit addition.
All 45 runs solve every example in
the mixed 1--32 digit split. With both operands fixed at 40 digits, DDL-CC-EC
has the highest token accuracy (70.00\%). At 48 digits,
two-key GDL-2-Fixed leads (46.24\%). Across all 45 runs, no complete
answer is correct at either length
(Appendix~\ref{app:addition_sweep}).

\paragraph{Delimiter-conditioned summation.}
We train on prefixes of length 5--32 and test on length 48.
For \texttt{interval\_sum}, the model adds only the integers between
two delimiters. With one-digit integers, rank-1 GDL-CC-EC and
DDL-CC-EC exceed Pre-LN (51.96\%) by 22.94 and 17.31 points,
respectively. With two-digit integers, GDL-2-UniformInit leads
(Table~\ref{tab:synthetic-sum-variable}). For \texttt{last\_sum}, the
model adds everything after the last delimiter. A four-key model
leads at both digit widths.

\begin{table}[!htbp]
\centering
\DDLTableStyle\fontsize{8.5}{10}\selectfont\renewcommand{\arraystretch}{.98}
\caption{Length extrapolation on delimiter-conditioned summation (\%).
}
\label{tab:synthetic-sum-variable}
\begin{tabular*}{\linewidth}{@{}l@{\extracolsep{\fill}} c l r r r r r@{}}
\toprule
\DDLBest{Task}
& {\DDLBest{Digit}}
& \DDLBest{Model}
& {\DDLBest{Step}}
& {\DDLBest{Val. acc.}}
& {\DDLBest{Acc@33}}
& {\DDLBest{Acc@40}}
& {\DDLBest{Acc@48}} \\
\midrule

\multirow{10}{*}{\texttt{last\_sum}}
& \multirow{5}{*}{$1$}
& DDL-CC-EC & {5000} & {99.77} & {96.17} & {66.97} & {33.25} \\
&  & GDL-CC-EC & {5000} & {99.62} & {96.16} & {74.03} & {45.92} \\
&  & GDL-2-Fixed & {5000} & {99.64} & {96.89} & {75.77} & {\DDLBest{49.42}} \\
&  & GDL-2-UniformInit & {5000} & {99.59} & {96.86} & {66.86} & {36.48} \\
&  & GDL-2-CLI & {5000} & {\DDLBest{99.91}} & {\DDLBest{98.03}} & {\DDLBest{80.37}} & {47.73} \\

\cmidrule(lr){2-8}

& \multirow{5}{*}{$2$}
& DDL-CC-EC & {5000} & {65.25} & {38.84} & {21.75} & {10.06} \\
&  & GDL-CC-EC & {5000} & {73.39} & {47.05} & {15.88} & {7.84} \\
&  & GDL-2-Fixed & {5000} & {74.33} & {44.48} & {24.44} & {16.05} \\
&  & GDL-2-UniformInit & {5000} & {80.55} & {50.16} & {27.62} & {15.30} \\
&  & GDL-2-CLI & {5000} & {\DDLBest{98.66}} & {\DDLBest{90.69}} & {\DDLBest{45.87}} & {\DDLBest{18.19}} \\

\addlinespace[0.35em]
\midrule
\addlinespace[0.15em]

\multirow{16}{*}{\texttt{interval\_sum}}
& \multirow{8}{*}{$1$}
& Pre-LN & {5000} & {99.70} & {96.80} & {75.54} & {51.96} \\
&  & AttnRes (Full) & {5000} & {99.64} & {97.00} & {73.77} & {46.62} \\
&  & LDM & {5000} & {99.66} & {97.53} & {76.48} & {52.40} \\
&  & DDL-CC-EC & {5000} & {99.86} & {98.23} & {87.42} & {69.27} \\
&  & GDL-CC-EC & {5000} & {99.88} & {\DDLBest{99.24}} & {\DDLBest{91.08}} & {\DDLBest{74.90}} \\
&  & GDL-2-Fixed & {5000} & {\DDLBest{99.92}} & {98.69} & {87.59} & {64.50} \\
&  & GDL-2-UniformInit & {5000} & {99.80} & {98.19} & {80.44} & {54.92} \\
&  & GDL-2-CLI & {5000} & {99.86} & {98.34} & {84.69} & {62.69} \\

\cmidrule(lr){2-8}

& \multirow{8}{*}{$2$}
& Pre-LN & {5000} & {\DDLBest{98.81}} & {\DDLBest{92.86}} & {66.46} & {35.05} \\
&  & AttnRes (Full) & {5000} & {98.27} & {91.70} & {64.70} & {32.62} \\
&  & LDM & {5000} & {98.54} & {92.82} & {\DDLBest{70.19}} & {42.70} \\
&  & DDL-CC-EC & {5000} & {96.82} & {84.45} & {62.66} & {40.16} \\
&  & GDL-CC-EC & {5000} & {88.96} & {72.85} & {51.70} & {27.39} \\
&  & GDL-2-Fixed & {5000} & {92.28} & {76.60} & {60.00} & {40.23} \\
&  & GDL-2-UniformInit & {5000} & {97.58} & {87.33} & {65.16} & {\DDLBest{47.22}} \\
&  & GDL-2-CLI & {5000} & {86.91} & {71.21} & {52.45} & {29.72} \\

\bottomrule
\end{tabular*}
\DDLTableNote{Training prefix lengths: 5--32. Val. acc. evaluates mixed lengths 5--32; held-out lengths are 33, 40, and 48. Higher is better. Each interval-sum row is the average of two seeds.}
\end{table}

\paragraph{Fixed-length summation.}
At length 64 with one-digit inputs, two-key GDL-2-CLI beats four
keys on \texttt{last\_sum} (93.61\% vs.\ 86.03\%). Four keys win
on \texttt{interval\_sum} (89.75\% vs.\ 85.75\%,
Table~\ref{tab:synthetic-sum-main}).

\subsection{Throughput And Memory}
\label{sec:throughput}

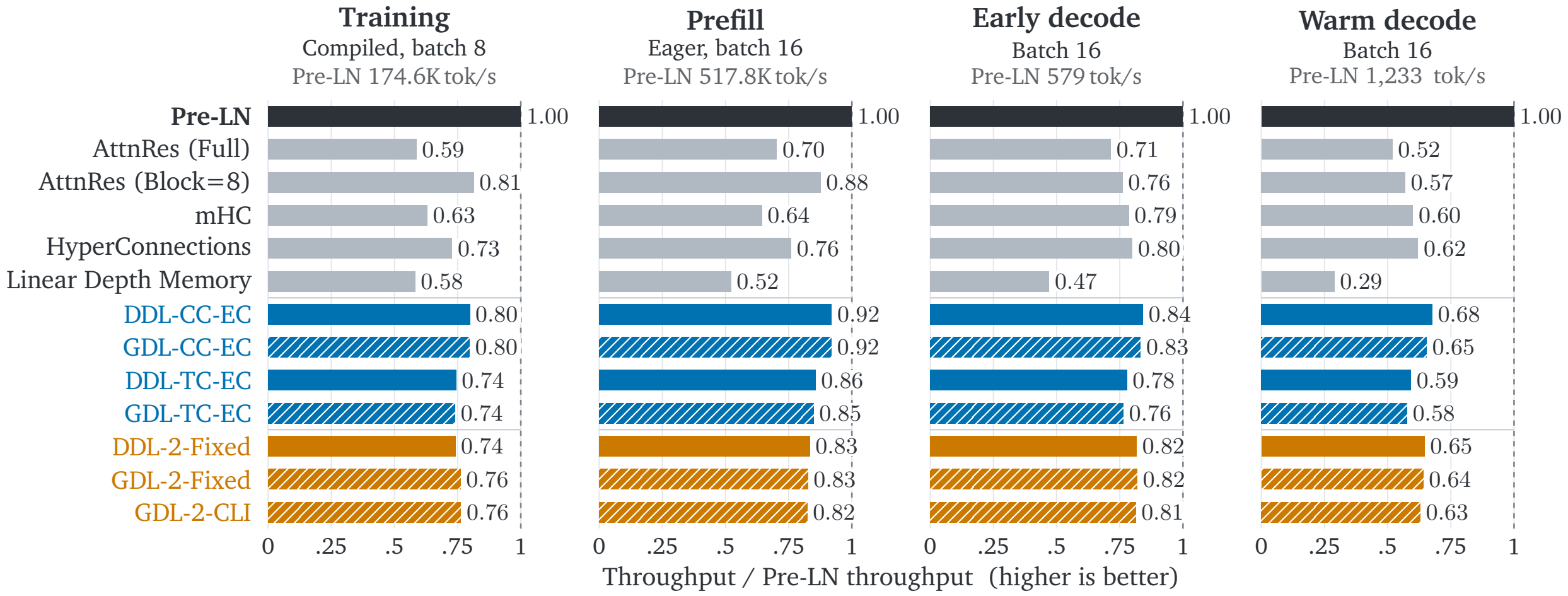
\begin{figure}[!tbp]
  \centering
  \begingroup
  \colorlet{THink}{figInk}
  \colorlet{THother}{figMute}
  \colorlet{THddl}{figKey}
  \colorlet{THddltwo}{figGate}
  \definecolor{THgrid}{HTML}{E3E6EA}

  \resizebox{0.99\linewidth}{!}{%
    \begin{tikzpicture}[x=1cm,y=1cm,text=THink,inner sep=0pt]
      \def\THscale{3.45}
      \def\THtrain{3.90}
      \def\THprefill{8.42}
      \def\THearly{12.94}
      \def\THwarm{17.46}
      \def\THstep{0.45}
      \def\THhalf{0.141}

      \foreach \panel/\heading/\setting/\baseline in {
        \THtrain/{Training}/{Compiled, batch 8}/{174.6K},
        \THprefill/{Prefill}/{Eager, batch 16}/{517.8K},
        \THearly/{Early decode}/{Batch 16}/{579},
        \THwarm/{Warm decode}/{Batch 16}/{1,233}
      }{
        \node[font=\bfseries\normalsize] at ({\panel+\THscale/2},1.10) {\heading};
        \node[font=\footnotesize] at ({\panel+\THscale/2},0.69) {\setting};
        \node[font=\footnotesize,text=THink!75]
          at ({\panel+\THscale/2},0.32) {Pre-LN \baseline\,tok/s};

        \foreach \tick/\lab in {0/{0},0.25/{.25},0.5/{.5},0.75/{.75},1/{1}} {
          \draw[THgrid,line width=0.45pt]
            ({\panel+\THscale*\tick},-5.85) -- ({\panel+\THscale*\tick},0);
          \node[font=\footnotesize] at ({\panel+\THscale*\tick},-6.09) {\lab};
        }
        \draw[figLine,dash pattern=on 2pt off 2pt,line width=0.65pt]
          ({\panel+\THscale},-5.85) -- ({\panel+\THscale},0);
        \foreach \cut in {6,10}{
          \draw[THother!75,line width=0.5pt]
            (\panel,{-\cut*\THstep}) -- ({\panel+\THscale},{-\cut*\THstep});
        }
      }

      \newcommand{\THrow}[8]{%
        \pgfmathsetmacro{\THy}{-(#1+0.5)*\THstep}%
        \colorlet{THlabel}{THink}%
        \ifnum#1>5 \colorlet{THlabel}{#7}\fi
        \node[anchor=east,font=\small,text=THlabel]
          at ({\THtrain-0.22},\THy) {\ifnum#1=0\bfseries\fi #2};
        \foreach \THx/\THval in {
          \THtrain/#3,\THprefill/#4,\THearly/#5,\THwarm/#6
        }{%
          \pgfmathsetmacro{\THend}{\THx+\THscale*\THval}%
          \fill[#7] (\THx,{\THy-\THhalf}) rectangle (\THend,{\THy+\THhalf});
          \ifnum#8=1
            \fill[pattern=north east lines,pattern color=white]
              (\THx,{\THy-\THhalf}) rectangle (\THend,{\THy+\THhalf});
          \fi
          \node[anchor=west,font=\footnotesize,fill=white,inner sep=1pt]
            at ({\THend+0.035},\THy)
            {\pgfmathprintnumber[fixed,precision=2,zerofill]{\THval}};
        }%
      }

      \THrow{0}{Pre-LN}{1.0000000}{1.0000000}{1.0000000}{1.0000000}{THink}{0}
      \THrow{1}{AttnRes (Full)}{0.5867555}{0.7032544}{0.7148369}{0.5187530}{THother}{0}
      \THrow{2}{AttnRes (Block=8)}{0.8138216}{0.8765893}{0.7612118}{0.5695262}{THother}{0}
      \THrow{3}{mHC}{0.6306980}{0.6441392}{0.7861144}{0.6003215}{THother}{0}
      \THrow{4}{HyperConnections}{0.7282151}{0.7600450}{0.8004910}{0.6206899}{THother}{0}
      \THrow{5}{Linear Depth Memory}{0.5821248}{0.5218598}{0.4708137}{0.2891261}{THother}{0}
      \THrow{6}{DDL-CC-EC}{0.7985479}{0.9206207}{0.8419426}{0.6764610}{THddl}{0}
      \THrow{7}{GDL-CC-EC}{0.7978871}{0.9192719}{0.8330424}{0.6544357}{THddl}{1}
      \THrow{8}{DDL-TC-EC}{0.7444445}{0.8559784}{0.7785898}{0.5916384}{THddl}{0}
      \THrow{9}{GDL-TC-EC}{0.7399973}{0.8485527}{0.7648085}{0.5770232}{THddl}{1}
      \THrow{10}{DDL-2-Fixed}{0.7411463}{0.8338142}{0.8168016}{0.6458260}{THddltwo}{0}
      \THrow{11}{GDL-2-Fixed}{0.7620199}{0.8262679}{0.8189638}{0.6409449}{THddltwo}{1}
      \THrow{12}{GDL-2-CLI}{0.7633469}{0.8237662}{0.8134976}{0.6298341}{THddltwo}{1}

      \node[font=\small] at ({(\THtrain+\THwarm+\THscale)/2},-6.53)
        {Throughput / Pre-LN throughput \;(higher is better)};
    \end{tikzpicture}%
  }

  \caption{\textbf{Throughput relative to Pre-LN at a context of 2{,}048 tokens.}
  Each bar uses the Pre-LN rate from the same H200 job. Subtitles
  give median Pre-LN rates across jobs. Blue and orange indicate one
  and four keys, respectively. Hatching marks gated updates. Early
  and warm decoding use timed runs 1--2 and 3--5.}
  \label{fig:throughput}
  \endgroup
\end{figure}

\paragraph{Throughput at 2{,}048 tokens.}
On one NVIDIA H200, Pre-LN is fastest in all four phases
(Figure~\ref{fig:throughput}). One-key DDL-CC-EC reaches 80\%
of its training rate, 92\% of its prefill rate and 68\% of its
warm decoding rate. Four-key GDL-2-CLI reaches 76\%, 82\% and
63\%, respectively. It trains at 135.8K tokens/s and decodes at
779 tokens/s once warm, compared with 101.6K and 354 for
Linear Depth Memory. Peak training memory is 31.1, 39.5 and
23.0~GiB for GDL-2-CLI, Linear Depth Memory and Pre-LN,
respectively (Table~\ref{tab:throughput_memory_summary}).

We normalize each rate by the Pre-LN rate from the same job.
The panel headings give median Pre-LN rates across jobs, so using
those medians as denominators can give slightly different ratios.

\begin{figure}[!tbp]
  \centering
  \includegraphics[width=\linewidth]{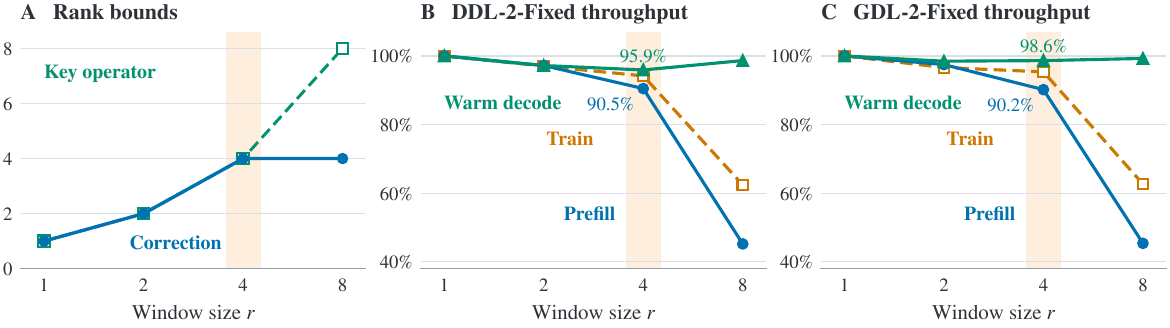}
  \caption{\textbf{Four keys suffice for a rank-4 correction.}
  (A) Maximum ranks of $\Kb_l\Pib_l\Kb_l^\top$ and $\Ub_l$ with a full
  window and $d_v=4$. (B,C) Throughput relative to each model's
  own one-key rate in the same phase. Shading marks $r=4$.
  All points use the default block size $b=\max(4,r-1)$ with batch
  size 8 for compiled training and 16 for inference.}
  \label{fig:window_cost}
\end{figure}

\paragraph{Window size and correction rank.}
In a separate H200 sweep we vary $r$ from one to eight and
normalize each model to its own one-key rate
(Figure~\ref{fig:window_cost}). Four keys give the smallest window
that permits a rank-4 correction at $d_v=4$. Relative to one key,
four retain 94.2\% of DDL-2-Fixed training throughput, 90.5\% of prefill
throughput and 95.9\% of warm cached decoding throughput.
GDL-2-Fixed retains 95.4\%, 90.2\% and 98.6\%, respectively. Moving from
four to eight keys lowers compiled training throughput to 62\% of the
one-key rate and roughly halves prefill throughput in both models.
Warm decoding at eight keys stays within 1.4\% of its one-key rate.
The gate adds little training cost. Compiled DDL-2-Fixed and GDL-2-Fixed differ
by less than 1\% at every window size.

\paragraph{Block size and state writes.}
The block size $b$ counts updates between full-state writes. It changes
the execution schedule and preserves the recurrence in exact arithmetic.
We use $b=\max(4,r-1)$, giving 12 writes for 48 updates at $r=4$.
This rule comes within 0.54\% of the highest measured DDL-2-Fixed training
rate at every tested $r$. Appendix~\ref{app:ddl2_block_sweep} compares
block sizes. Appendix~\ref{app:throughput} gives the timing protocol
and peak memory measurements.

\FloatBarrier
\subsection{Write Retention And Sensitivity To Layer Skipping}
\label{sec:depth_diagnostics}

\begin{figure}[!htbp]
  \centering
  \includegraphics[width=0.745\linewidth]{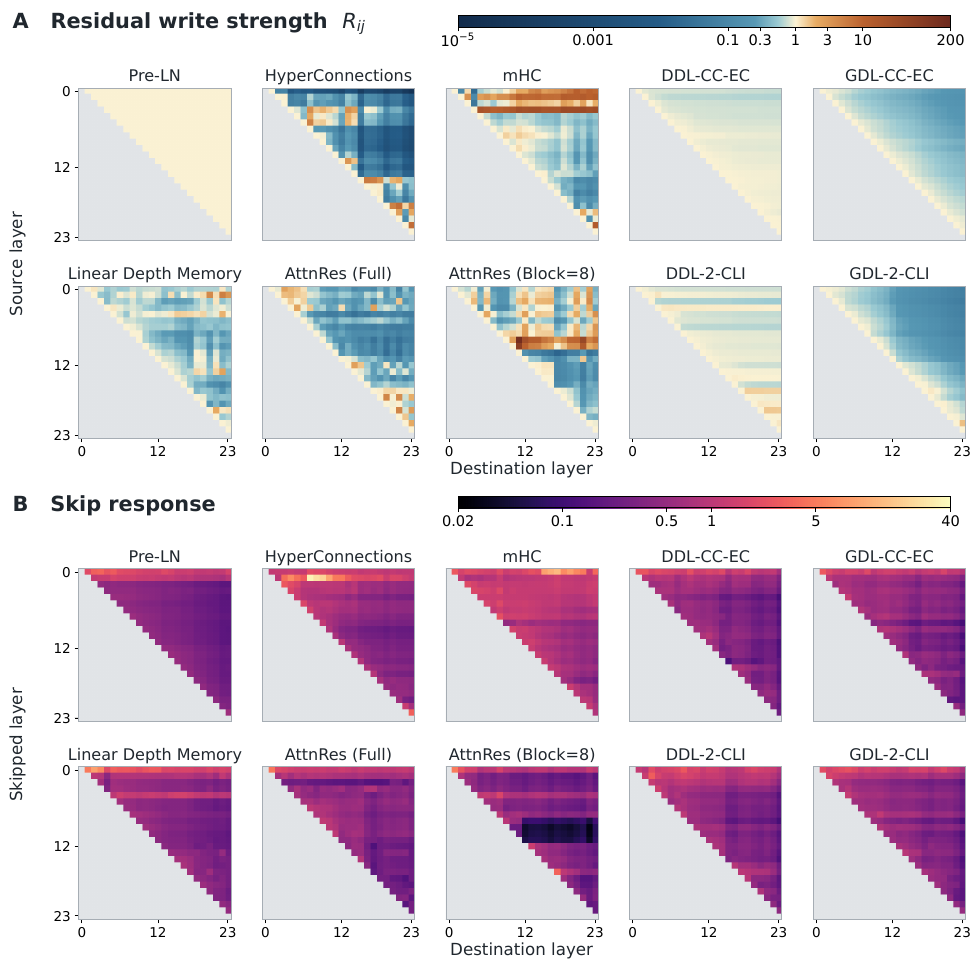}
  \caption{\textbf{A weaker write can still affect later updates.}
  Rows give sources $i$ and columns destinations $j$. (A) Contribution
  at $j$ relative to the first downstream read. (B) Fractional change
  in the update at $j$ when skipping $i$. Each panel shares a log scale
  across models. Gray marks $j\le i$.}
  \label{fig:depth_diagnostics}
\end{figure}

\paragraph{Gating shortens the lifetime of a write.}
Six layers after a write, gating reduces its retention in all 60
comparisons across five model pairs and 12 source layers
(Figure~\ref{fig:depth_diagnostics}A). Median retention falls from
85.6--91.5\% to 46.9--61.2\%. The gated model starts with a larger
write in 49 comparisons and contributes less six layers later in only 33.

\paragraph{Later updates remain sensitive to the source.}
We skip the source layer (Figure~\ref{fig:depth_diagnostics}B) and recompute later updates~\citep{wang2026depthbench}.
From DDL-2-CLI to GDL-2-CLI, six-layer retention drops from 87.4\% to
46.9\%, yet the median change in the later update rises from 48.0\% to
51.5\% of its original norm (Table~\ref{tab:persistence_dependence}).
Intervening layers can carry its influence forward.

\FloatBarrier
\subsection{Do Trained Models Use More Than One Correction Direction?}
\label{sec:correction_rank}

\paragraph{Rank-1 projection.}
Each of 24 layers updates the residual state after attention and
after the MLP, giving $24\times2=48$ corrections per token.
At each site we use all available pairs to compute $\Ub_l$, keep
its leading singular component $\Ub_l^{[1]}$ and add it to the
usual carry $\gamma_l\Xb_l$. This gives the closest rank-1
approximation to that correction. The next sublayer reads the
modified state. All model weights stay fixed.

\paragraph{Norm-matched projection.}
Removing directions also shrinks the correction. To separate these
effects, a second pass rescales the retained component at each token
and sublayer to match the original Frobenius norm,
\[
  \widehat{\Ub}_l^{[1]} =
  \frac{\|\Ub_l\|_F}{\|\Ub_l^{[1]}\|_F}\,\Ub_l^{[1]} .
\]

\begin{figure}[!tbp]
  \centering
  \includegraphics[width=\linewidth]{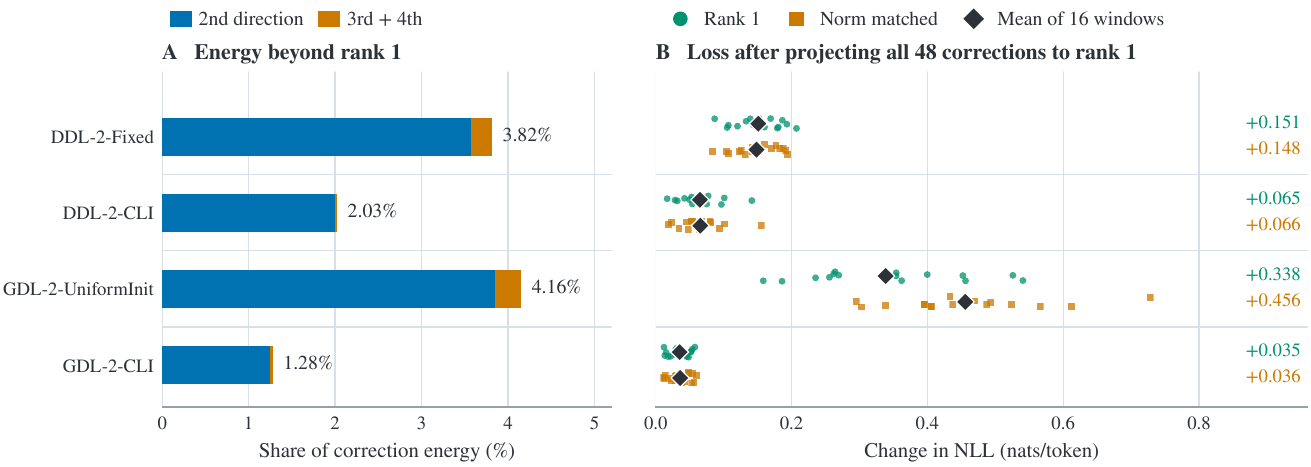}
  \caption{\textbf{Keeping only one direction raises prediction loss even
  after restoring the correction size.}
  (A) Mean fraction of squared norm removed.
  (B) Change in next-token negative log-likelihood (NLL) relative
  to each unmodified model. We intervene after attention and the MLP
  in every layer. Small markers show the 16 shared FineWeb-Edu windows
  of 512 tokens. Diamonds and numbers give the means.}
  \label{fig:rank_projection}
\end{figure}

\paragraph{Energy beyond the leading direction.}
For a nonzero correction with singular values
$\sigma_1\ge\cdots\ge\sigma_{d_v}$, the fraction of squared Frobenius
norm lost in the projection is
\begin{equation}
  E_{>1}(\Ub_l)=\frac{\sum_{i=2}^{d_v}\sigma_i^2}{\sum_{i=1}^{d_v}\sigma_i^2}.
  \label{eq:tail_energy}
\end{equation}
On average, one direction captures 95.8--98.7\% of the energy across
the four models (Figure~\ref{fig:rank_projection}A). The second accounts
for 92.6--98.8\% of the mean remainder. Together the first two capture
at least 99.69\% in each model.

\paragraph{Effect on next-token loss.}
Both tests raise loss on all 16 windows for each model.
Restoring the norm changes the penalty from 0.151 to 0.148 nats
per token for DDL-2-Fixed and from 0.338 to 0.456 for GDL-2-UniformInit.
Shrinkage alone cannot explain these losses.

\paragraph{The first MLP isolates the second direction.}
With just two keys available, projecting the first MLP removes only
the second component. In GDL-2-UniformInit, the median share of
energy removed is 1.49\% at the first MLP and 30.18\% at MLP~18.
The corresponding loss increases are 0.321 and 0.003 nats per token
(Appendix~\ref{app:correction_rank}). These interventions measure
sensitivity within a checkpoint. They do not isolate the contribution
of additional directions to differences between separately trained models.

\begin{figure}[!tbp]
  \centering
  \includegraphics[width=\linewidth]{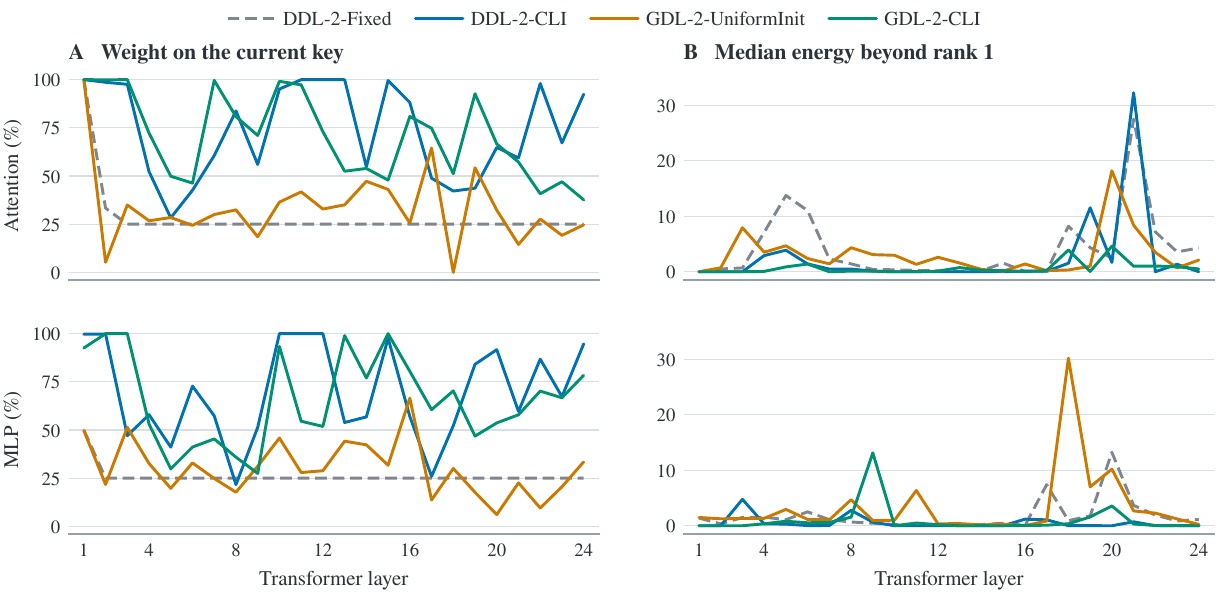}
  \caption{\textbf{Current-key weight and correction energy across depth.}
  (A) Mean weight on the current key at each attention
  (top) and MLP (bottom) sublayer. (B) Median fraction of correction
  energy outside the leading direction, $E_{>1}$, over 8{,}192 tokens.
  DDL-2-Fixed gives all available keys equal weight.
  GDL-2-UniformInit learns weights from equal initialization, and the
  CLI models from current-layer initialization. Layer 1 and the
  attention write of layer 2 have fewer than four keys.}
  \label{fig:window_use}
\end{figure}

\paragraph{Learned window weights.}
Across the 45 sublayers with all four keys available, the mean weight
on the newest key is 25.0\% in DDL-2-Fixed by construction, 30.4\% in
GDL-2-UniformInit, 70.0\% in DDL-2-CLI and 66.3\% in GDL-2-CLI
(Figure~\ref{fig:window_use}A and Table~\ref{tab:component_shares}).

\paragraph{Key weights and correction energy.}
At these sites, the Spearman correlation between current-key weight
and median $E_{>1}$ is $-0.83$ for DDL-2-CLI and $-0.87$ for GDL-2-CLI.
Where the current key receives at least 90\% of the weight (15 and 10 sites), the
median tail is essentially zero. The largest tails occur at attention
in layer 21 of DDL-2-CLI (32.25\%, current weight 59.4\%) and at MLP~9
of GDL-2-CLI (13.12\%, current weight 27.5\%). These correlations
are descriptive because the sites share a model and inputs.

\FloatBarrier
\section{Related Work}

\paragraph{Residual connections in deep networks.}
Identity paths~\citep{he2016deep,he2016identity,bachlechner2021rezero}
and the placement of layer normalization~\citep{ba2016layer,vaswani2017attention,xiong2020layer}
affect how signals propagate through depth. Initialization and rescaling
can further stabilize deep Transformers~\citep{kedia2024transformers,yang2021tuning,yang2023spectral,dey2023cerebras}.
DeepNorm~\citep{wang2024deepnet} uses network depth to set the scale
of the residual path and the initial weights of the residual branch.
In GDL, each sublayer's step size and ridge penalty determine how much
of the incoming state it retains.

\paragraph{Associative memory.}
Error correction has a long history in adaptive filtering and neural
memory~\citep{widrow1988adaptive,hinton1987using,schmidhuber1992learning}.
Fast-weight and linear attention models store key--value associations
in a matrix that evolves across tokens~\citep{ba2016using,katharopoulos2020transformers,schlag2021linear,yang2023gated,sun2023retentive,gu2023mamba,dao2024transformers,yang2024parallelizing,yang2024gated}.
DeltaProduct~\citep{siems2025deltaproduct} applies several updates per
token, each acting on the state produced by the previous update.
DDL~\citep{zhang2026deep} applies the delta rule across layers.
DDL-2 evaluates all prediction errors in the window at the same
incoming state and combines them in one weighted correction.

\paragraph{Depth memory.}
LDM~\citep{gonzalez2026depthmemory} uses recursive least squares to
update a separate associative memory and maintains an inverse covariance
alongside the residual stream. Its deferred writes group several updates
to reduce memory traffic, much like our block size $b$. Our regression
window $r$ serves a different purpose. It selects the recent predictions
whose errors we recompute at the current state.

\paragraph{State width and correction rank.}
AltUp~\citep{baykal2023alternating} runs the backbone on one block
of a wider state and broadcasts the prediction error for that block
to the others. Virtual Width Networks and Hyper-Connections~\citep{li2025virtual,zhu2024hyper,zhu2025frac}
also let a narrow backbone read from and write to a wider state.
DDL-2 stores recent keys and values so that a layer can correct
several predictions at fixed state width. The window size bounds
the correction rank, which can be smaller when keys are linearly
dependent.

\section{Conclusion}

GDL and DDL-2 follow from a common regression objective. The gate
controls how much of the incoming state a layer retains. A window
of $r$ keys lets the layer revise earlier predictions at fixed
state width.

The leading singular component captured nearly all the correction
energy on average. Keeping only that component raised next-token
loss in every windowed model we tested, even after norm matching.
Gating reduced write retention without a comparable reduction in
later layers' sensitivity to skipping the source layer.

A direction's share of correction energy can therefore understate
its importance for prediction. A write's influence may also
outlast its direct contribution if intervening layers incorporate
what they read into their own updates.

\section*{Acknowledgment}

We thank Professor Tri Dao and Howard Yen for discussions and feedback
on the benchmarks and presentation. We thank Princeton Language and
Intelligence (PLI) and Data and Intelligent Systems (DaIS) for computing
resources.

\bibliographystyle{plainnat}
\bibliography{reference}

\begin{thebibliography}{58}
\providecommand{\natexlab}[1]{#1}
\providecommand{\url}[1]{\texttt{#1}}
\expandafter\ifx\csname urlstyle\endcsname\relax
  \providecommand{\doi}[1]{doi: #1}\else
  \providecommand{\doi}{doi: \begingroup \urlstyle{rm}\Url}\fi

\bibitem[Arora et~al.(2023)Arora, Eyuboglu, Timalsina, Johnson, Poli, Zou, Rudra, and R{\'e}]{arora2023zoology}
Simran Arora, Sabri Eyuboglu, Aman Timalsina, Isys Johnson, Michael Poli, James Zou, Atri Rudra, and Christopher R{\'e}.
\newblock Zoology: Measuring and improving recall in efficient language models.
\newblock \emph{arXiv preprint arXiv:2312.04927}, 2023.

\bibitem[Arora et~al.(2024)Arora, Eyuboglu, Zhang, Timalsina, Alberti, Zinsley, Zou, Rudra, and R{\'e}]{arora2024simple}
Simran Arora, Sabri Eyuboglu, Michael Zhang, Aman Timalsina, Silas Alberti, Dylan Zinsley, James Zou, Atri Rudra, and Christopher R{\'e}.
\newblock Simple linear attention language models balance the recall-throughput tradeoff.
\newblock \emph{arXiv preprint arXiv:2402.18668}, 2024.

\bibitem[Ba et~al.(2016{\natexlab{a}})Ba, Hinton, Mnih, Leibo, and Ionescu]{ba2016using}
Jimmy Ba, Geoffrey~E Hinton, Volodymyr Mnih, Joel~Z Leibo, and Catalin Ionescu.
\newblock Using fast weights to attend to the recent past.
\newblock \emph{Advances in neural information processing systems}, 29, 2016{\natexlab{a}}.

\bibitem[Ba et~al.(2016{\natexlab{b}})Ba, Kiros, and Hinton]{ba2016layer}
Jimmy~Lei Ba, Jamie~Ryan Kiros, and Geoffrey~E Hinton.
\newblock Layer normalization.
\newblock \emph{arXiv preprint arXiv:1607.06450}, 2016{\natexlab{b}}.

\bibitem[Bachlechner et~al.(2021)Bachlechner, Majumder, Mao, Cottrell, and McAuley]{bachlechner2021rezero}
Thomas Bachlechner, Bodhisattwa~Prasad Majumder, Henry Mao, Gary Cottrell, and Julian McAuley.
\newblock Rezero is all you need: Fast convergence at large depth.
\newblock In \emph{Uncertainty in artificial intelligence}, pages 1352--1361. PMLR, 2021.

\bibitem[Baykal et~al.(2023)Baykal, Cutler, Dikkala, Ghosh, Panigrahy, and Wang]{baykal2023alternating}
Cenk Baykal, Dylan Cutler, Nishanth Dikkala, Nikhil Ghosh, Rina Panigrahy, and Xin Wang.
\newblock Alternating updates for efficient transformers.
\newblock \emph{Advances in Neural Information Processing Systems}, 36:\penalty0 76718--76736, 2023.

\bibitem[Bisk et~al.(2020)Bisk, Zellers, Le~Bras, Gao, and Choi]{bisk2020piqa}
Yonatan Bisk, Rowan Zellers, Ronan Le~Bras, Jianfeng Gao, and Yejin Choi.
\newblock {PIQA}: Reasoning about physical commonsense in natural language.
\newblock In \emph{Proceedings of the AAAI Conference on Artificial Intelligence}, volume~34, pages 7432--7439, 2020.

\bibitem[Clark et~al.(2018)Clark, Cowhey, Etzioni, Khot, Sabharwal, Schoenick, and Tafjord]{clark2018think}
Peter Clark, Isaac Cowhey, Oren Etzioni, Tushar Khot, Ashish Sabharwal, Carissa Schoenick, and Oyvind Tafjord.
\newblock Think you have solved question answering? try {ARC}, the {AI2} reasoning challenge.
\newblock \emph{arXiv preprint arXiv:1803.05457}, 2018.

\bibitem[Dao and Gu(2024)]{dao2024transformers}
Tri Dao and Albert Gu.
\newblock Transformers are ssms: Generalized models and efficient algorithms through structured state space duality.
\newblock \emph{arXiv preprint arXiv:2405.21060}, 2024.

\bibitem[Dey et~al.(2023)Dey, Gosal, Khachane, Marshall, Pathria, Tom, Hestness, et~al.]{dey2023cerebras}
Nolan Dey, Gurpreet Gosal, Hemant Khachane, William Marshall, Ribhu Pathria, Marvin Tom, Joel Hestness, et~al.
\newblock Cerebras-gpt: Open compute-optimal language models trained on the cerebras wafer-scale cluster.
\newblock \emph{arXiv preprint arXiv:2304.03208}, 2023.

\bibitem[Gao et~al.(2020)Gao, Biderman, Black, Golding, Hoppe, Foster, Phang, He, Thite, Nabeshima, et~al.]{gao2020pile}
Leo Gao, Stella Biderman, Sid Black, Laurence Golding, Travis Hoppe, Charles Foster, Jason Phang, Horace He, Anish Thite, Noa Nabeshima, et~al.
\newblock The pile: An 800gb dataset of diverse text for language modeling.
\newblock \emph{arXiv preprint arXiv:2101.00027}, 2020.

\bibitem[Gonz{\'a}lez-Mart{\'i}nez et~al.(2026)Gonz{\'a}lez-Mart{\'i}nez, Nazari, Rusch, and Liu]{gonzalez2026depthmemory}
David Gonz{\'a}lez-Mart{\'i}nez, Philipp Nazari, T.~Konstantin Rusch, and Shiwei Liu.
\newblock Depth memory, 2026.
\newblock URL \url{https://arxiv.org/abs/2610.18809v1}.

\bibitem[Gu and Dao(2023)]{gu2023mamba}
Albert Gu and Tri Dao.
\newblock Mamba: Linear-time sequence modeling with selective state spaces.
\newblock \emph{arXiv preprint arXiv:2312.00752}, 2023.

\bibitem[He et~al.(2016{\natexlab{a}})He, Zhang, Ren, and Sun]{he2016deep}
Kaiming He, Xiangyu Zhang, Shaoqing Ren, and Jian Sun.
\newblock Deep residual learning for image recognition.
\newblock In \emph{Proceedings of the IEEE conference on computer vision and pattern recognition}, pages 770--778, 2016{\natexlab{a}}.

\bibitem[He et~al.(2016{\natexlab{b}})He, Zhang, Ren, and Sun]{he2016identity}
Kaiming He, Xiangyu Zhang, Shaoqing Ren, and Jian Sun.
\newblock Identity mappings in deep residual networks.
\newblock In \emph{European conference on computer vision}, pages 630--645. Springer, 2016{\natexlab{b}}.

\bibitem[Hinton and Plaut(1987)]{hinton1987using}
Geoffrey~E Hinton and David~C Plaut.
\newblock Using fast weights to deblur old memories.
\newblock In \emph{Proceedings of the ninth annual conference of the Cognitive Science Society}, pages 177--186, 1987.

\bibitem[Hsieh et~al.(2024)Hsieh, Sun, Kriman, Acharya, Rekesh, Jia, Zhang, and Ginsburg]{hsieh2024ruler}
Cheng-Ping Hsieh, Simeng Sun, Samuel Kriman, Shantanu Acharya, Dima Rekesh, Fei Jia, Yang Zhang, and Boris Ginsburg.
\newblock Ruler: What's the real context size of your long-context language models?
\newblock \emph{arXiv preprint arXiv:2404.06654}, 2024.

\bibitem[Kaiser and Sutskever(2015)]{kaiser2015neural}
{\L}ukasz Kaiser and Ilya Sutskever.
\newblock Neural gpus learn algorithms.
\newblock \emph{arXiv preprint arXiv:1511.08228}, 2015.

\bibitem[Karpathy(2022)]{Karpathy2022}
Andrej Karpathy.
\newblock \text{NanoGPT}.
\newblock \url{https://github.com/karpathy/nanoGPT}, 2022.

\bibitem[Katharopoulos et~al.(2020)Katharopoulos, Vyas, Pappas, and Fleuret]{katharopoulos2020transformers}
Angelos Katharopoulos, Apoorv Vyas, Nikolaos Pappas, and Fran{\c{c}}ois Fleuret.
\newblock Transformers are rnns: Fast autoregressive transformers with linear attention.
\newblock In \emph{International conference on machine learning}, pages 5156--5165. PMLR, 2020.

\bibitem[Kedia et~al.(2024)Kedia, Zaidi, Khyalia, Jung, Goka, and Lee]{kedia2024transformers}
Akhil Kedia, Mohd~Abbas Zaidi, Sushil Khyalia, Jungho Jung, Harshith Goka, and Haejun Lee.
\newblock Transformers get stable: An end-to-end signal propagation theory for language models.
\newblock \emph{arXiv preprint arXiv:2403.09635}, 2024.

\bibitem[Kuratov et~al.(2024)Kuratov, Bulatov, Anokhin, Rodkin, Sorokin, Sorokin, and Burtsev]{kuratov2024babilong}
Yuri Kuratov, Aydar Bulatov, Petr Anokhin, Ivan Rodkin, Dmitry Sorokin, Artyom Sorokin, and Mikhail Burtsev.
\newblock Babilong: Testing the limits of llms with long context reasoning-in-a-haystack.
\newblock In \emph{Advances in Neural Information Processing Systems}, volume~37, pages 106519--106554, 2024.
\newblock URL \url{https://proceedings.neurips.cc/paper_files/paper/2024/file/c0d62e70dbc659cc9bd44cbcf1cb652f-Paper-Datasets_and_Benchmarks_Track.pdf}.

\bibitem[Lai et~al.(2017)Lai, Xie, Liu, Yang, and Hovy]{lai2017race}
Guokun Lai, Qizhe Xie, Hanxiao Liu, Yiming Yang, and Eduard Hovy.
\newblock {RACE}: Large-scale {ReAding} comprehension dataset from examinations.
\newblock In \emph{Proceedings of the 2017 Conference on Empirical Methods in Natural Language Processing}, pages 785--794, 2017.

\bibitem[Li et~al.(2025)Li, Wu, Ma, Xiao, Zhang, Li, Wang, Xu, Zhang, Hu, et~al.]{li2025virtual}
Baisheng Li, Banggu Wu, Bole Ma, Bowen Xiao, Chaoyi Zhang, Cheng Li, Chengyi Wang, Chengyin Xu, Chi Zhang, Chong Hu, et~al.
\newblock Virtual width networks.
\newblock \emph{arXiv preprint arXiv:2511.11238}, 2025.

\bibitem[Loshchilov and Hutter(2017)]{loshchilov2017decoupled}
Ilya Loshchilov and Frank Hutter.
\newblock Decoupled weight decay regularization.
\newblock \emph{arXiv preprint arXiv:1711.05101}, 2017.

\bibitem[Lozhkov et~al.(2024)Lozhkov, Allal, von Werra, and Wolf]{lozhkov2024fineweb}
Anton Lozhkov, Loubna~Ben Allal, Leandro von Werra, and Thomas Wolf.
\newblock Fineweb-edu: the finest collection of educational content.
\newblock \emph{arXiv preprint arXiv:2406.17557}, 2024.

\bibitem[Merity et~al.(2016)Merity, Xiong, Bradbury, and Socher]{merity2016pointer}
Stephen Merity, Caiming Xiong, James Bradbury, and Richard Socher.
\newblock Pointer sentinel mixture models.
\newblock \emph{arXiv preprint arXiv:1609.07843}, 2016.

\bibitem[Mihaylov et~al.(2018)Mihaylov, Clark, Khot, and Sabharwal]{mihaylov2018can}
Todor Mihaylov, Peter Clark, Tushar Khot, and Ashish Sabharwal.
\newblock Can a suit of armor conduct electricity? a new dataset for open book question answering.
\newblock In \emph{Proceedings of the 2018 Conference on Empirical Methods in Natural Language Processing}, pages 2381--2391, 2018.

\bibitem[Paperno et~al.(2016)Paperno, Kruszewski, Lazaridou, Pham, Bernardi, Pezzelle, Baroni, Boleda, and Fern{\'a}ndez]{paperno2016lambada}
Denis Paperno, Germ{\'a}n Kruszewski, Angeliki Lazaridou, Ngoc-Quan Pham, Raffaella Bernardi, Sandro Pezzelle, Marco Baroni, Gemma Boleda, and Raquel Fern{\'a}ndez.
\newblock The lambada dataset: Word prediction requiring a broad discourse context.
\newblock In \emph{Proceedings of the 54th annual meeting of the association for computational linguistics (volume 1: Long papers)}, pages 1525--1534, 2016.

\bibitem[Petty et~al.(2026)Petty, Merrill, and Sabharwal]{petty2026fine}
Jackson Petty, William Merrill, and Ashish Sabharwal.
\newblock A fine-grained hierarchy and benchmark for state tracking in language models.
\newblock \emph{arXiv preprint arXiv:2611.03094}, 2026.
\newblock URL \url{https://arxiv.org/abs/2611.03094}.

\bibitem[Radford et~al.(2019)Radford, Wu, Child, Luan, Amodei, Sutskever, et~al.]{radford2019language}
Alec Radford, Jeffrey Wu, Rewon Child, David Luan, Dario Amodei, Ilya Sutskever, et~al.
\newblock Language models are unsupervised multitask learners.
\newblock \emph{OpenAI blog}, 1\penalty0 (8):\penalty0 9, 2019.

\bibitem[Sakaguchi et~al.(2020)Sakaguchi, Le~Bras, Bhagavatula, and Choi]{sakaguchi2020winogrande}
Keisuke Sakaguchi, Ronan Le~Bras, Chandra Bhagavatula, and Yejin Choi.
\newblock {WinoGrande}: An adversarial {Winograd} schema challenge at scale.
\newblock In \emph{Proceedings of the AAAI Conference on Artificial Intelligence}, volume~34, pages 8732--8740, 2020.

\bibitem[Sap et~al.(2019)Sap, Rashkin, Chen, Le~Bras, and Choi]{sap2019socialiqa}
Maarten Sap, Hannah Rashkin, Derek Chen, Ronan Le~Bras, and Yejin Choi.
\newblock {SocialIQA}: Commonsense reasoning about social interactions.
\newblock In \emph{Proceedings of the 2019 Conference on Empirical Methods in Natural Language Processing and the 9th International Joint Conference on Natural Language Processing (EMNLP-IJCNLP)}, pages 4463--4473, 2019.

\bibitem[Schlag et~al.(2021)Schlag, Irie, and Schmidhuber]{schlag2021linear}
Imanol Schlag, Kazuki Irie, and J{\"u}rgen Schmidhuber.
\newblock Linear transformers are secretly fast weight programmers.
\newblock In \emph{International conference on machine learning}, pages 9355--9366. PMLR, 2021.

\bibitem[Schmidhuber(1992)]{schmidhuber1992learning}
J{\"u}rgen Schmidhuber.
\newblock Learning to control fast-weight memories: An alternative to dynamic recurrent networks.
\newblock \emph{Neural Computation}, 4\penalty0 (1):\penalty0 131--139, 1992.

\bibitem[Shazeer(2020)]{shazeer2020glu}
Noam Shazeer.
\newblock Glu variants improve transformer.
\newblock \emph{arXiv preprint arXiv:2002.05202}, 2020.

\bibitem[Siems et~al.(2025)Siems, Carstensen, Zela, Hutter, Pontil, and Grazzi]{siems2025deltaproduct}
Julien Siems, Timur Carstensen, Arber Zela, Frank Hutter, Massimiliano Pontil, and Riccardo Grazzi.
\newblock Deltaproduct: Improving state-tracking in linear rnns via householder products.
\newblock \emph{arXiv preprint arXiv:2502.10297}, 2025.

\bibitem[Soldaini et~al.(2024)Soldaini, Kinney, Bhagia, Schwenk, Atkinson, Authur, Bogin, Chandu, Dumas, Elazar, et~al.]{soldaini2024dolma}
Luca Soldaini, Rodney Kinney, Akshita Bhagia, Dustin Schwenk, David Atkinson, Russell Authur, Ben Bogin, Khyathi Chandu, Jennifer Dumas, Yanai Elazar, et~al.
\newblock Dolma: An open corpus of three trillion tokens for language model pretraining research.
\newblock In \emph{Proceedings of the 62nd Annual Meeting of the Association for Computational Linguistics (Volume 1: Long Papers)}, pages 15725--15788, 2024.

\bibitem[Su et~al.(2024)Su, Ahmed, Lu, Pan, Bo, and Liu]{su2024roformer}
Jianlin Su, Murtadha Ahmed, Yu~Lu, Shengfeng Pan, Wen Bo, and Yunfeng Liu.
\newblock Roformer: Enhanced transformer with rotary position embedding.
\newblock \emph{Neurocomputing}, 568:\penalty0 127063, 2024.

\bibitem[Sun et~al.(2023)Sun, Dong, Huang, Ma, Xia, Xue, Wang, and Wei]{sun2023retentive}
Yutao Sun, Li~Dong, Shaohan Huang, Shuming Ma, Yuqing Xia, Jilong Xue, Jianyong Wang, and Furu Wei.
\newblock Retentive network: A successor to transformer for large language models.
\newblock \emph{arXiv preprint arXiv:2307.08621}, 2023.

\bibitem[Vaswani et~al.(2017)Vaswani, Shazeer, Parmar, Uszkoreit, Jones, Gomez, Kaiser, and Polosukhin]{vaswani2017attention}
Ashish Vaswani, Noam Shazeer, Niki Parmar, Jakob Uszkoreit, Llion Jones, Aidan~N Gomez, {\L}ukasz Kaiser, and Illia Polosukhin.
\newblock Attention is all you need.
\newblock \emph{Advances in neural information processing systems}, 30, 2017.

\bibitem[Wang et~al.(2024)Wang, Ma, Dong, Huang, Zhang, and Wei]{wang2024deepnet}
Hongyu Wang, Shuming Ma, Li~Dong, Shaohan Huang, Dongdong Zhang, and Furu Wei.
\newblock Deepnet: Scaling transformers to 1,000 layers.
\newblock \emph{IEEE Transactions on Pattern Analysis and Machine Intelligence}, 46\penalty0 (10):\penalty0 6761--6774, 2024.

\bibitem[Wang et~al.(2026)Wang, Huang, Kang, Gonz{\'a}lez-Mart{\'i}nez, Liu, and Liu]{wang2026depthbench}
Keyu Wang, Yangyi Huang, Jiale Kang, David Gonz{\'a}lez-Mart{\'i}nez, Weiyang Liu, and Shiwei Liu.
\newblock {DepthBench}: Measuring how residual connections enable more computational depth.
\newblock \emph{arXiv preprint arXiv:2609.32534}, 2026.
\newblock URL \url{https://arxiv.org/abs/2609.32534}.

\bibitem[Welbl et~al.(2017)Welbl, Liu, and Gardner]{welbl2017crowdsourcing}
Johannes Welbl, Nelson~F. Liu, and Matt Gardner.
\newblock Crowdsourcing multiple choice science questions.
\newblock In \emph{Proceedings of the 3rd Workshop on Noisy User-generated Text}, pages 94--106, 2017.

\bibitem[Widrow and Hoff(1988)]{widrow1988adaptive}
Bernard Widrow and Marcian~E Hoff.
\newblock Adaptive switching circuits.
\newblock In \emph{Neurocomputing: foundations of research}, pages 123--134. MIT Press, 1988.

\bibitem[Xiong et~al.(2020)Xiong, Yang, He, Zheng, Zheng, Xing, Zhang, Lan, Wang, and Liu]{xiong2020layer}
Ruibin Xiong, Yunchang Yang, Di~He, Kai Zheng, Shuxin Zheng, Chen Xing, Huishuai Zhang, Yanyan Lan, Liwei Wang, and Tieyan Liu.
\newblock On layer normalization in the transformer architecture.
\newblock In \emph{International conference on machine learning}, pages 10524--10533. PMLR, 2020.

\bibitem[Yang et~al.(2021)Yang, Hu, Babuschkin, Sidor, Liu, Farhi, Ryder, Pachocki, Chen, and Gao]{yang2021tuning}
Ge~Yang, Edward Hu, Igor Babuschkin, Szymon Sidor, Xiaodong Liu, David Farhi, Nick Ryder, Jakub Pachocki, Weizhu Chen, and Jianfeng Gao.
\newblock Tuning large neural networks via zero-shot hyperparameter transfer.
\newblock \emph{Advances in Neural Information Processing Systems}, 34:\penalty0 17084--17097, 2021.

\bibitem[Yang et~al.(2023{\natexlab{a}})Yang, Simon, and Bernstein]{yang2023spectral}
Greg Yang, James~B Simon, and Jeremy Bernstein.
\newblock A spectral condition for feature learning.
\newblock \emph{arXiv preprint arXiv:2310.17813}, 2023{\natexlab{a}}.

\bibitem[Yang et~al.(2023{\natexlab{b}})Yang, Yu, Zhu, and Hayou]{yang2023tensor}
Greg Yang, Dingli Yu, Chen Zhu, and Soufiane Hayou.
\newblock Tensor programs vi: Feature learning in infinite-depth neural networks.
\newblock \emph{arXiv preprint arXiv:2310.02244}, 2023{\natexlab{b}}.

\bibitem[Yang et~al.(2023{\natexlab{c}})Yang, Wang, Shen, Panda, and Kim]{yang2023gated}
Songlin Yang, Bailin Wang, Yikang Shen, Rameswar Panda, and Yoon Kim.
\newblock Gated linear attention transformers with hardware-efficient training.
\newblock \emph{arXiv preprint arXiv:2312.06635}, 2023{\natexlab{c}}.

\bibitem[Yang et~al.(2024{\natexlab{a}})Yang, Kautz, and Hatamizadeh]{yang2024gated}
Songlin Yang, Jan Kautz, and Ali Hatamizadeh.
\newblock Gated delta networks: Improving mamba2 with delta rule.
\newblock \emph{arXiv preprint arXiv:2412.06464}, 2024{\natexlab{a}}.

\bibitem[Yang et~al.(2024{\natexlab{b}})Yang, Wang, Zhang, Shen, and Kim]{yang2024parallelizing}
Songlin Yang, Bailin Wang, Yu~Zhang, Yikang Shen, and Yoon Kim.
\newblock Parallelizing linear transformers with the delta rule over sequence length.
\newblock \emph{Advances in neural information processing systems}, 37:\penalty0 115491--115522, 2024{\natexlab{b}}.

\bibitem[Zellers et~al.(2019)Zellers, Holtzman, Bisk, Farhadi, and Choi]{zellers2019hellaswag}
Rowan Zellers, Ari Holtzman, Yonatan Bisk, Ali Farhadi, and Yejin Choi.
\newblock {HellaSwag}: Can a machine really finish your sentence?
\newblock In \emph{Proceedings of the 57th Annual Meeting of the Association for Computational Linguistics}, pages 4791--4800, 2019.

\bibitem[Zhang et~al.(2018)Zhang, Liu, Liu, Gao, Duh, and Van~Durme]{zhang2018record}
Sheng Zhang, Xiaodong Liu, Jingjing Liu, Jianfeng Gao, Kevin Duh, and Benjamin Van~Durme.
\newblock {ReCoRD}: Bridging the gap between human and machine commonsense reading comprehension.
\newblock \emph{arXiv preprint arXiv:1810.12885}, 2018.

\bibitem[Zhang et~al.(2026{\natexlab{a}})Zhang, Liu, Wang, and Gu]{zhang2026deep}
Yifan Zhang, Yifeng Liu, Mengdi Wang, and Quanquan Gu.
\newblock Deep delta learning.
\newblock \emph{arXiv preprint arXiv:2601.00417}, 2026{\natexlab{a}}.

\bibitem[Zhang et~al.(2026{\natexlab{b}})Zhang, Ta, Zhang, Feng, Li, Zhang, Liu, Yuan, Wang, Gu, et~al.]{zhang2026fast}
Yifan Zhang, Steve Ta, Jasper Zhang, Jichen Feng, Shuzhen Li, Yongxin Zhang, Yifeng Liu, Huizhuo Yuan, Mengdi Wang, Quanquan Gu, et~al.
\newblock Fast weight attention for continual learning.
\newblock \emph{arXiv preprint arXiv:2608.27763}, 2026{\natexlab{b}}.

\bibitem[Zhu et~al.(2024)Zhu, Huang, Huang, Zeng, Mao, Wu, Min, and Zhou]{zhu2024hyper}
Defa Zhu, Hongzhi Huang, Zihao Huang, Yutao Zeng, Yunyao Mao, Banggu Wu, Qiyang Min, and Xun Zhou.
\newblock Hyper-connections.
\newblock \emph{arXiv preprint arXiv:2409.19606}, 2024.

\bibitem[Zhu et~al.(2025)Zhu, Huang, Zhou, Huang, Zeng, Wu, Min, and Zhou]{zhu2025frac}
Defa Zhu, Hongzhi Huang, Jundong Zhou, Zihao Huang, Yutao Zeng, Banggu Wu, Qiyang Min, and Xun Zhou.
\newblock Frac-connections: Fractional extension of hyper-connections.
\newblock \emph{arXiv preprint arXiv:2503.14125}, 2025.

\end{thebibliography}

\clearpage
\appendix

\renewcommand{\appendixpagename}{\centering \huge Appendix}
\appendixpage
\counterwithin{theorem}{section}

\startcontents[section]
{\small\setstretch{0.87}\printcontents[section]{l}{1}{\setcounter{tocdepth}{2}}\par}
\clearpage

\section{Expanded-State Operators}
\label{app:conv_operators}

Section~\ref{sec:convolutional_interface} uses two alternative compressors,
CC and TC, and an optional input expansion, EC. Here $t$ indexes tokens,
$i\in\{1,\ldots,d\}$ indexes hidden features, and $j\in\{1,\ldots,d_v\}$
indexes value channels. The sublayer input is
$\xb_{l,t}^{\mathrm{in}}=\mathcal{C}_l(\Xb_l)_t\in\mathbb{R}^d$.

\paragraph{Channel-axis convolution (CC).}
CC compresses the value-channel axis at the \emph{same token}, using an
independent learned channel-mixing kernel for each hidden feature:
\begin{equation}
\label{eq:cc_compressor}
x_{l,t,i}^{\mathrm{in,CC}}
=\sum_{j=1}^{d_v}w_{l,i,j}\,X_{l,t,i,j}.
\end{equation}
The coefficients $w_{l,i,j}$ denote the effective weights of the channel-axis
convolution; they may equivalently absorb a subsequent learned channel readout
when the implementation uses padded convolution followed by pooling.  A
one-shot depthwise \texttt{Conv1d} with input shape $(BT,d,d_v)$ and kernel
length $d_v$ produces $(BT,d,1)$ and realizes Eq.~\eqref{eq:cc_compressor}
directly.  CC never mixes different token positions; its local compression
cost per token is $O(dd_v)$, with no additional token-history cache.

\paragraph{Token-axis convolution (TC).}
TC first applies a depthwise \emph{causal} short convolution independently
for each feature and value channel, then reads out the value channels with
a learned vector $\bm{r}_l\in\mathbb{R}^{d_v}$:
\begin{align}
\label{eq:tc_compressor}
\widetilde X_{l,t,i,j}
&=\sum_{s=0}^{k_t-1}c_{l,i,j,s}\,X_{l,t-s,i,j},\\
x_{l,t,i}^{\mathrm{in,TC}}
&=\sum_{j=1}^{d_v}r_{l,j}\,\widetilde X_{l,t,i,j}.
\end{align}
Out-of-range inputs $X_{l,t-s,i,j}$ for $t-s<0$ are treated as zero.
The look-back is confined to $s\geq0$, so the compressor cannot access
future tokens.  It costs $O(k_tdd_v)$ operations per token and requires the
previous $k_t-1$ expanded states at each streaming compressor input.  Unlike
CC, TC explicitly introduces a local temporal mixing prior.

\paragraph{Embedding convolution (EC).}
EC is applied to the initial token embeddings
$\xb_{\mathrm{emb}}\in\mathbb{R}^{B\times T\times d}$, \emph{before} the first
residual update.  It creates $d_v$ value channels per hidden feature through
a causal depthwise convolution:
\begin{equation}
\label{eq:ec_expansion}
X_{0,t,i,j}
=\sum_{s=0}^{k_e-1}e_{i,j,s}\,x_{\mathrm{emb},t-s,i}.
\end{equation}
We use zero padding for positions before the start of the sequence.
Identity initialization $e_{i,j,0}=1$ and $e_{i,j,s}=0$ for $s>0$ makes
$X_{0,t,i,j}=x_{\mathrm{emb},t,i}$ initially.  Thus EC begins with exactly
the repeated-embedding state
$\Xb_0=\xb_{\mathrm{emb}}\mathbf{1}_{d_v}^{\top}$,
but can learn distinct token-local inputs for the value channels.  Without
EC, this repetition is used directly.  EC costs $O(k_edd_v)$ operations per
input token and requires $k_e-1$ embedding tokens for streaming inference.
EC is independent of the CC/TC choice.

\paragraph{Combination with DDL and DDL-2.}
Every attention or MLP sublayer first compresses its current expanded state,
normalizes the resulting width-$d$ vector, and applies the conventional
sublayer $\Fb_l$:
\begin{equation}
\label{eq:compress_process}
\xb_{l,t}^{\mathrm{in}}=\mathcal{C}_l(\Xb_l)_t,
\qquad
\hb_{l,t}=\Fb_l\!\left(\operatorname{RMSNorm}
 (\xb_{l,t}^{\mathrm{in}})\right).
\end{equation}
In the reference DDL parameterization, the sublayer output $\hb_{l,t}$
supplies the unnormalized edit direction, while lightweight branches of the
compressed sublayer input produce the write target and gate
\citep{zhang2026deep}.  These signals enter the rank-1 residual rewrite in
Eq.~\eqref{eq:ddl_background_update}, or its causal higher-rank analogue in
Eq.~\eqref{eq:rankr_gradient_update} (and weighted form,
Eq.~\eqref{eq:weighted_rankr_gradient_update}); the CC/TC/EC operators
themselves do not alter those update equations.
A distinct readout compressor is used before the final normalization and
language-modeling head.

\section{Derivations and Proofs}
\label{app:derivations}

\subsection{Weight Parameterization And Initialization}

The uniform average in Eq.~\eqref{eq:rankr_ridge_objective} can be replaced by
learned causal nonnegative weights. Let
\[
\omega_{l,i}\ge 0,\quad i\in\mathcal{I}_l,
\qquad
Z_l:=\sum_{i\in\mathcal{I}_l}\omega_{l,i}>0,
\qquad
\pi_{l,i}:=\frac{\omega_{l,i}}{Z_l},
\]
and define the diagonal normalized weight matrix, in the same ordering as
$\Kb_l$ and $\Vb_l$, by
\[
\Pib_l
:=
\Diag\bigl(
\pi_{l,l-s_l+1},\ldots,\pi_{l,l}
\bigr)
\in\mathbb{R}^{s_l\times s_l}.
\]
By default, $\pi_l$ is a learned simplex vector, independent of the current
activations, keys, values, and state. One convenient parameterization is
\[
\pi_{l,l-s_l+j}
=
\frac{\exp(\alpha_{l,j})}
{\sum_{m=1}^{s_l}\exp(\alpha_{l,m})},
\qquad
j=1,\ldots,s_l,
\]
where $\alpha_{l,1},\ldots,\alpha_{l,s_l}$ are trainable logits.

We use two initialization strategies for the weighted window. The first is the
\emph{uniform initialization},
\[
\alpha_{l,1}^{(0)}
=
\cdots
=
\alpha_{l,s_l}^{(0)},
\qquad
\pi_{l,i}^{(0)}
=
\frac{1}{s_l},
\quad
i\in\mathcal{I}_l .
\]
Then $\Pib_l^{(0)}=s_l^{-1}\Ib_{s_l}$, so the weighted update initially
coincides with the unweighted $r$-key update in
Eq.~\eqref{eq:rankr_gradient_update}.

The second is the \emph{rank-1 current-layer initialization} (CLI),
\[
\pi_{l,i}^{(0)}
=
\begin{cases}
1, & i=l,\\
0, & i\in\mathcal{I}_l,\ i<l,
\end{cases}
\qquad
\text{equivalently}
\qquad
\Pib_l^{(0)}
=
e_{s_l}e_{s_l}^\top ,
\]
where $e_{s_l}$ is the last standard basis vector in the causal-window ordering
$[\kb_{l-s_l+1},\ldots,\kb_l]$. Hence, at initialization,
\[
\Kb_l\Pib_l^{(0)}\Kb_l^\top
=
\kb_l\kb_l^\top,
\qquad
\Kb_l\Pib_l^{(0)}\Vb_l
=
\kb_l\vb_l^\top .
\]
With one-hot weights, only the most recent pair $(\kb_l,\vb_l)$ contributes,
so the update reduces exactly to rank-1 DDL without the gate or rank-1 GDL
with it, under the same step-size convention. The one-hot vector can be
set directly in $\pi_l$ or approximated with finite softmax logits satisfying
$\alpha_{l,s_l}^{(0)}\gg \alpha_{l,j}^{(0)}$ for $j<s_l$.
For the local gradient interpretation below, $\Pib_l$ is held fixed
while differentiating with respect
to $\Xb$.

\subsection{Gradients, Operator Forms, And Special Cases}

The gradient of the unweighted objective in
Eq.~\eqref{eq:rankr_ridge_objective} is
\[
\nabla_{\Xb}\mathcal{L}^{(r)}_l(\Xb)
=
\frac{1}{s_l}\Kb_l(\Kb_l^\top\Xb-\Vb_l)+\lambda_l\Xb,
\]
so a step of size $\eta_l$ gives Eq.~\eqref{eq:rankr_gradient_update},
equivalently
\[
\Xb_{l+1}
=
\left(\gamma_l\Ib_d-\frac{\eta_l}{s_l}\Kb_l\Kb_l^\top\right)\Xb_l
+
\frac{\eta_l}{s_l}\Kb_l\Vb_l .
\]
The weighted objective in Eq.~\eqref{eq:weighted_rankr_ridge_objective} can
be written as
$\frac12\bigl\|\Pib_l^{1/2}(\Kb_l^\top\Xb-\Vb_l)\bigr\|_F^2+\frac{\lambda_l}{2}\|\Xb\|_F^2$.
Its gradient is
\[
\nabla_{\Xb}\mathcal{L}^{(r,\pi)}_l(\Xb)
=
\Kb_l\Pib_l\bigl(\Kb_l^\top\Xb-\Vb_l\bigr)+\lambda_l\Xb ,
\]
so one gradient step with step size $\eta_l$ gives
Eq.~\eqref{eq:weighted_rankr_gradient_update}, equivalently
\[
\Xb_{l+1}
=
\left(\gamma_l\Ib_d-\eta_l\Kb_l\Pib_l\Kb_l^\top\right)\Xb_l
+
\eta_l\Kb_l\Pib_l\Vb_l .
\]

If the learned logits are all equal, equivalently
$\omega_{l,i}\equiv 1$, then $\Pib_l=s_l^{-1}\Ib_{s_l}$, and
Eq.~\eqref{eq:weighted_rankr_gradient_update} reduces to
Eq.~\eqref{eq:rankr_gradient_update}. If
$\Pib_l=e_{s_l}e_{s_l}^\top$, then the update uses only the current key-value
pair and reduces to DDL or GDL, depending on the gate. In particular,
when $s_l=1$ and $\omega_{l,l}>0$,
we have $\Pib_l=[1]$, and the same reduction holds automatically. In general,
the state correction has column space contained in
$\operatorname{range}(\Kb_l\Pib_l^{1/2})$ and hence rank at most
$\operatorname{rank}(\Kb_l\Pib_l^{1/2})$, which is at most the number of
positive weights and at most $s_l$.

\subsection{Proofs Of The Propositions}
\label{app:proofs}

Throughout, $\langle \Ab,\Bb\rangle=\operatorname{tr}(\Ab^\top\Bb)$ is the
Frobenius inner product, and $\Pib_l$ is held fixed.

\begin{proof}[Proof of Proposition~\ref{prop:descent}]
Write $\Hb_l:=\Kb_l\Pib_l\Kb_l^\top+\lambda_l\Ib_d$. The objective
$\mathcal{L}^{(r,\pi)}_l$ is quadratic in $\Xb$, with gradient
$\Db(\Xb):=\nabla_{\Xb}\mathcal{L}^{(r,\pi)}_l(\Xb)
=\Kb_l\Pib_l(\Kb_l^\top\Xb-\Vb_l)+\lambda_l\Xb$,
and $\Hb_l$ is its Hessian acting on each value coordinate, that is, on each
column of $\Xb$.

\emph{Gradient step.} A step of size $\eta_l$ from $\Xb_l$ gives
\[
\Xb_l^+
:=
\Xb_l-\eta_l\Db(\Xb_l)
=
(1-\eta_l\lambda_l)\Xb_l
+
\eta_l\Kb_l\Pib_l\bigl(\Vb_l-\Kb_l^\top\Xb_l\bigr),
\]
which is Eq.~\eqref{eq:weighted_rankr_gradient_update} with
$\gamma_l=1-\eta_l\lambda_l$.

\emph{Smoothness.} The matrix $\Hb_l$ is symmetric positive semidefinite, and
its largest eigenvalue is
$\lambda_{\max}(\Kb_l\Pib_l\Kb_l^\top)+\lambda_l
=\|\Kb_l\Pib_l^{1/2}\|_2^2+\lambda_l=L_l^{(r,\pi)}$.
Since $\Db(\Xb)-\Db(\Yb)=\Hb_l(\Xb-\Yb)$, the gradient is
$L_l^{(r,\pi)}$-Lipschitz in the Frobenius norm.

\emph{Descent.} Because the objective is quadratic, its second-order
expansion around $\Xb_l$ is exact. With $\Db=\Db(\Xb_l)$,
\[
\mathcal{L}^{(r,\pi)}_l(\Xb_l^+)
=
\mathcal{L}^{(r,\pi)}_l(\Xb_l)
-\eta_l\|\Db\|_F^2
+\frac{\eta_l^2}{2}\langle \Db,\Hb_l\Db\rangle ,
\]
and $\langle \Db,\Hb_l\Db\rangle\le L_l^{(r,\pi)}\|\Db\|_F^2$. Hence
\begin{equation}
\mathcal{L}^{(r,\pi)}_l(\Xb_l^+)
\le
\mathcal{L}^{(r,\pi)}_l(\Xb_l)
-
\frac{\eta_l(2-\eta_l L_l^{(r,\pi)})}{2}
\|\nabla_{\Xb}\mathcal{L}^{(r,\pi)}_l(\Xb_l)\|_F^2 ,
\label{eq:weighted_rankr_descent}
\end{equation}
and the coefficient of the squared gradient norm is positive exactly when
$\eta_l\in(0,2/L_l^{(r,\pi)})$.

\emph{Normalized step.} Let
$\eta_l=\beta_l/(\|\Kb_l\Pib_l^{1/2}\|_2^2+\lambda_l+\varepsilon)$ with
$\beta_l\in(0,2)$ and $\varepsilon\ge 0$. If $L_l^{(r,\pi)}>0$, then
$0<\eta_l\le\beta_l/L_l^{(r,\pi)}<2/L_l^{(r,\pi)}$, so the step is a valid
descent step. If
$L_l^{(r,\pi)}=0$, then $\Kb_l\Pib_l^{1/2}=0$ and $\lambda_l=0$, so the
gradient term vanishes.

\emph{Unweighted case.} For $\Pib_l=s_l^{-1}\Ib_{s_l}$ the objective is
$\mathcal{L}^{(r)}_l$ in Eq.~\eqref{eq:rankr_ridge_objective}, the update is
Eq.~\eqref{eq:rankr_gradient_update}, the Hessian acting on each value
coordinate is $\frac{1}{s_l}\Kb_l\Kb_l^\top+\lambda_l\Ib_d$, and
$L_l^{(r)}=\frac{1}{s_l}\|\Kb_l\|_2^2+\lambda_l$. If
$\eta_l\in(0,2/L_l^{(r)})$, then
\begin{equation}
\mathcal{L}^{(r)}_l(\Xb_l^+)
\le
\mathcal{L}^{(r)}_l(\Xb_l)
-
\frac{\eta_l(2-\eta_l L_l^{(r)})}{2}
\|\nabla_{\Xb}\mathcal{L}^{(r)}_l(\Xb_l)\|_F^2 ,
\label{eq:rankr_descent}
\end{equation}
and the normalized choice
$\eta_l=\beta_l/(\|\Kb_l\|_2^2/s_l+\lambda_l+\varepsilon)$ with
$\beta_l\in(0,2)$ is a valid descent step whenever $L_l^{(r)}>0$.

\emph{GDL.} For $s_l=1$ we have $\Kb_l=\kb_l$, $\Vb_l=\vb_l^\top$, and
$\Pib_l=[1]$, so the objective is the rank-1 local objective
\begin{equation}
\mathcal{L}^{(1)}_l(\Xb)
=
\frac12\|\Xb^\top\kb_l-\vb_l\|_2^2
+
\frac{\lambda_l}{2}\|\Xb\|_F^2 ,
\label{eq:rank1_ridge_objective}
\end{equation}
with gradient
$\kb_l(\Xb^\top\kb_l-\vb_l)^\top+\lambda_l\Xb$ and smoothness constant
$L_l^{(1)}=\|\kb_l\|_2^2+\lambda_l$. The gradient step is
$\Xb_l^+=(1-\eta_l\lambda_l)\Xb_l+\eta_l\kb_l(\vb_l^\top-\kb_l^\top\Xb_l)$,
which is exactly Eq.~\eqref{eq:gddl_update}. If
$\eta_l\in(0,2/L_l^{(1)})$, then
\begin{equation}
\mathcal{L}^{(1)}_l(\Xb_l^+)
\le
\mathcal{L}^{(1)}_l(\Xb_l)
-
\frac{\eta_l(2-\eta_l L_l^{(1)})}{2}
\|\nabla_{\Xb}\mathcal{L}^{(1)}_l(\Xb_l)\|_F^2 .
\label{eq:gddl_descent}
\end{equation}
With $\eta_l=\beta_l/(\|\kb_l\|_2^2+\lambda_l+\varepsilon)$ and
$\beta_l\in(0,2)$, this descent condition holds whenever $L_l^{(1)}>0$. For
$\varepsilon=0$, the decrease in Eq.~\eqref{eq:gddl_descent} is
$\frac{\beta_l(2-\beta_l)}{2L_l^{(1)}}
\|\nabla_{\Xb}\mathcal{L}^{(1)}_l(\Xb_l)\|_F^2$.
\end{proof}

\begin{proof}[Proof of Proposition~\ref{prop:spectrum}]
Let
$\Kb_l\Pib_l^{1/2}=\sum_{j=1}^{\tilde q_l}\tau_j\,\ub_j\wb_j^\top$ be a
compact singular value decomposition, with orthonormal
$\ub_1,\ldots,\ub_{\tilde q_l}\in\mathbb{R}^{d}$. Then
\[
\Kb_l\Pib_l\Kb_l^\top
=
\bigl(\Kb_l\Pib_l^{1/2}\bigr)\bigl(\Kb_l\Pib_l^{1/2}\bigr)^\top
=
\sum_{j=1}^{\tilde q_l}\tau_j^2\,\ub_j\ub_j^\top .
\]
So $\Kb_l\Pib_l\Kb_l^\top\ub_j=\tau_j^2\ub_j$, and
$\Kb_l\Pib_l\Kb_l^\top\xb=0$ for every
$\xb\in\operatorname{null}\bigl((\Kb_l\Pib_l^{1/2})^\top\bigr)$, which is the
orthogonal complement of
$\operatorname{range}(\Kb_l\Pib_l^{1/2})=\operatorname{span}\{\ub_j\}$. These
two subspaces span $\mathbb{R}^{d}$. The operator
$\Mb_l^{(r,\pi)}=(1-\eta_l\lambda_l)\Ib_d-\eta_l\Kb_l\Pib_l\Kb_l^\top$
therefore has the same eigenvectors, with eigenvalues
$1-\eta_l(\lambda_l+\tau_j^2)$, $j=1,\ldots,\tilde q_l$, on
$\operatorname{range}(\Kb_l\Pib_l^{1/2})$ and $1-\eta_l\lambda_l$ on
$\operatorname{null}\bigl((\Kb_l\Pib_l^{1/2})^\top\bigr)$.

\emph{Unweighted case.} Let $\sigma_1,\ldots,\sigma_{q_l}$ be the nonzero
singular values of $\Kb_l$, where $q_l=\operatorname{rank}(\Kb_l)$. For
$\Pib_l=s_l^{-1}\Ib_{s_l}$ we have
$\Kb_l\Pib_l^{1/2}=s_l^{-1/2}\Kb_l$, so $\tau_j^2=\sigma_j^2/s_l$. The
homogeneous operator in Eq.~\eqref{eq:rankr_gradient_update} is
$\Mb_l^{(r)}=(1-\eta_l\lambda_l)\Ib_d-\frac{\eta_l}{s_l}\Kb_l\Kb_l^\top$,
with eigenvalues
$1-\eta_l\bigl(\lambda_l+\sigma_j^2/s_l\bigr)$, $j=1,\ldots,q_l$,
on $\operatorname{range}(\Kb_l)$ and $1-\eta_l\lambda_l$ on
$\operatorname{null}(\Kb_l^\top)$.

\emph{GDL.} For $s_l=1$ and $\kb_l\neq 0$, the only nonzero singular value is
$\tau_1=\|\kb_l\|_2$, which gives the eigenvalue
$1-\eta_l(\lambda_l+\|\kb_l\|_2^2)=\gamma_l-\eta_l\|\kb_l\|_2^2$ on
$\operatorname{span}(\kb_l)$ and $\gamma_l$ on $\kb_l^\perp$. Under the
rank-1 current-layer initialization
$\Pib_l^{(0)}=e_{s_l}e_{s_l}^\top$, we have
$\Kb_l\Pib_l^{(0)}\Kb_l^\top=\kb_l\kb_l^\top$, so the weighted spectrum
initially reduces to this rank-1 GDL spectrum.
\end{proof}

\paragraph{Sharpness of the correction rank bound.}
Fix $s_l$ and let $m=\min\{d,d_v,s_l\}$. Choose the first $m$ keys
to be distinct coordinate vectors in $\RR^d$ and the first $m$ rows
of $\Delta_l$ to be the corresponding coordinate rows in $\RR^{d_v}$.
Choose any remaining keys with unit norm and set their error rows to
zero. These errors are realized by $\Vb_l=\Kb_l^\top\Xb_l+\Delta_l$.
With $\Pib_l=\Ib_{s_l}/s_l$ and $\eta_l\ne0$, the leading $m\times m$
block of $\Ub_l$ is $(\eta_l/s_l)\Ib_m$ and all remaining entries
vanish. Thus Eq.~\eqref{eq:correction_bound} is sharp for a local step.
The operator $\Kb_l\Pib_l\Kb_l^\top$ in Proposition~\ref{prop:spectrum}
can have rank greater than $d_v$ because it acts on the $d$ rows of
the state. Its rank and the rank of a particular correction answer
different questions.

\section{Benchmark Results}
\label{app:full_experiments}

Each language-model row reports one checkpoint. We train separate
models for the synthetic tasks. Within each task and input setting,
\textbf{bold} marks the best score and \underline{underlining} the
second distinct score. Ties share the same mark.

\subsection{Language Modeling And Downstream Benchmarks}

\begin{table}[!htbp]
\centering
\DDLTableStyle\fontsize{8.5}{10}\selectfont\renewcommand{\arraystretch}{.97}
\caption{Language-model perplexity and LAMBADA accuracy.}
\label{tab:perplexity_results_medium}
\begin{tabular}{@{}p{110pt}*{5}{>{\raggedleft\arraybackslash}p{\dimexpr(\linewidth-110pt-10\tabcolsep)/5\relax}}@{}}
\toprule
\multirow{2}{*}{{\bfseries Model}} & \multicolumn{4}{c}{{\bfseries Perplexity} $\downarrow$} & {\bfseries Acc.} $\uparrow$ \\
\cmidrule(lr){2-5}\cmidrule(lr){6-6}
& WikiText-2 & LAMBADA & FineWeb-Edu & AR-hit & LAMBADA \\
\midrule
Pre-LN & 27.50 & 24.29 & 13.60 & 6.81 & 39.96 \\
\addlinespace[1pt]\midrule
HyperConnections & 26.79 & 19.53 & 13.04 & 5.71 & 40.48 \\
mHC & 23.83 & 18.71 & 13.12 & 5.50 & 42.32 \\
AttnRes (Full) & 23.26 & 20.16 & \DDLBest{12.93} & 6.10 & 40.07 \\
AttnRes (Block=8) & 23.79 & 24.76 & 13.38 & 6.29 & 37.51 \\
Linear Depth Memory & 25.71 & \DDLSecond{17.32} & \DDLSecond{12.97} & 5.59 & 42.79 \\
\addlinespace[1pt]\midrule
DDL-TC ($d_v=1$) & 24.25 & 24.23 & 13.44 & 6.46 & 37.55 \\
DDL-CC & 23.66 & 18.50 & 13.14 & 5.80 & 42.89 \\
DDL-TC & 23.33 & 19.83 & 13.13 & 5.44 & 40.64 \\
DDL-CC-EC & 23.82 & 19.02 & 13.06 & 5.78 & 41.78 \\
DDL-TC-EC & \DDLSecond{22.88} & 17.80 & 13.04 & \DDLSecond{4.91} & 42.23 \\
\addlinespace[1pt]\midrule
\multicolumn{6}{@{}l}{\textit{Ours}} \\
\addlinespace[1pt]
\rowcolor{DDLOursRow}
{\bfseries GDL-CC} & 23.38 & 18.35 & 13.13 & 5.58 & 43.20 \\
\rowcolor{DDLOursRow}
{\bfseries GDL-TC} & 23.59 & 19.52 & 13.13 & 5.71 & 41.20 \\
\rowcolor{DDLOursRow}
{\bfseries GDL-CC-EC} & 23.32 & 18.15 & 13.12 & 5.22 & 43.00 \\
\rowcolor{DDLOursRow}
{\bfseries GDL-TC-EC} & \DDLBest{22.87} & 18.18 & 13.06 & 5.23 & 43.10 \\
\rowcolor{DDLOursRow}
{\bfseries DDL-2-Fixed} & 23.27 & 18.25 & 13.14 & 5.46 & 42.81 \\
\rowcolor{DDLOursRow}
{\bfseries DDL-2-CLI} & 23.28 & 17.87 & 13.10 & 5.05 & \DDLSecond{43.33} \\
\rowcolor{DDLOursRow}
{\bfseries GDL-2-CLI} & 23.39 & \DDLBest{16.81} & 13.08 & 5.67 & \DDLBest{44.67} \\
\rowcolor{DDLOursRow}
{\bfseries DDL-2-UniformInit} & 23.66 & 19.63 & 13.20 & 5.86 & 41.34 \\
\rowcolor{DDLOursRow}
{\bfseries GDL-2-UniformInit} & 23.51 & 18.94 & 13.09 & \DDLBest{4.80} & 43.26 \\
\bottomrule
\end{tabular}
\DDLTableNote{All models train for 100,000 steps on 49.2B tokens. WikiText-2 uses word perplexity.
FineWeb-Edu reports $\exp(\mathrm{validation\ loss})$. AR-hit tests rare repeated bigrams.
Pre-LN and AttnRes have about 353M parameters, the DDL and GDL families 354M,
LDM 357M and mHC 358M. Bold and underline mark the two best distinct scores.}
\end{table}

\begin{table}[!htbp]
\centering
\DDLCompactTableStyle\renewcommand{\arraystretch}{.96}
\caption{Complete zero-shot downstream task accuracy (\%).}
\label{tab:accuracy_results_medium}
\begin{tabular}{@{}p{114pt}*{11}{>{\raggedleft\arraybackslash}p{\dimexpr(\linewidth-114pt-22\tabcolsep)/11\relax}}@{}}
\toprule
\textbf{Model} & PIQA & Hella.$^*$ & Wino. & ARC-e & ARC-c$^*$ & OBQA$^*$ & SIQA & SciQ & RACE & Rec. & Avg. \\
\midrule
\addlinespace[1pt]
Pre-LN & 69.70 & 46.81 & 52.57 & 64.90 & 30.89 & 35.00 & 39.76 & 85.50 & 32.34 & 71.10 & 52.86 \\
\addlinespace[1pt]\midrule
HyperConnections & \DDLBest{71.11} & 48.69 & 54.62 & 66.08 & 32.51 & 37.20 & 40.28 & 86.60 & 32.44 & 72.64 & 54.22 \\
mHC & 69.80 & 49.33 & 55.01 & 66.62 & 32.00 & 35.20 & 38.69 & \DDLBest{89.10} & 33.49 & 73.32 & 54.26 \\
AttnRes (Full) & 70.62 & 48.92 & 53.99 & \DDLBest{67.38} & 32.59 & \DDLSecond{38.40} & 39.71 & 87.00 & 33.21 & 72.92 & 54.47 \\
AttnRes (Block=8) & 69.31 & 47.26 & 54.78 & 65.03 & 30.20 & 34.80 & 40.58 & 87.00 & 33.40 & 71.92 & 53.43 \\
Linear Depth Memory & 69.70 & 49.40 & 55.01 & 66.20 & \DDLSecond{33.11} & 36.80 & 39.05 & 87.70 & 33.40 & 73.06 & 54.34 \\
\addlinespace[1pt]\midrule
DDL-TC ($d_v=1$) & 69.37 & 47.51 & 55.33 & 64.94 & 29.95 & 34.60 & 39.71 & 85.90 & 32.82 & 71.51 & 53.16 \\
DDL-CC & 69.97 & 49.11 & \DDLSecond{56.27} & 64.90 & 32.08 & 35.80 & 39.51 & 87.00 & 32.82 & 73.15 & 54.06 \\
DDL-TC & 70.02 & 49.05 & 53.67 & 66.58 & 32.85 & 36.40 & 39.87 & 86.10 & 34.07 & 73.00 & 54.16 \\
DDL-CC-EC & 70.29 & \DDLBest{49.77} & 53.59 & 65.70 & \DDLSecond{33.11} & \DDLSecond{38.40} & 40.79 & 85.60 & 32.92 & 72.76 & 54.29 \\
DDL-TC-EC & 69.26 & 49.16 & 52.88 & \DDLSecond{66.88} & \DDLBest{33.19} & 37.60 & 40.07 & 86.40 & 33.59 & 73.41 & 54.24 \\
\addlinespace[1pt]\midrule
\multicolumn{12}{@{}l}{\textit{Ours}} \\
\addlinespace[1pt]
\rowcolor{DDLOursRow}
{\bfseries GDL-CC} & 70.40 & 49.37 & 54.22 & 66.25 & 32.25 & 37.00 & 40.38 & 86.60 & 34.07 & 72.43 & 54.30 \\
\rowcolor{DDLOursRow}
{\bfseries GDL-TC} & 70.18 & 49.13 & 53.12 & 65.66 & 31.83 & 36.60 & \DDLSecond{40.89} & 87.00 & 32.82 & 72.71 & 53.99 \\
\rowcolor{DDLOursRow}
{\bfseries GDL-CC-EC} & 69.04 & 49.01 & 55.17 & 65.07 & 31.31 & \DDLBest{38.60} & 39.51 & \DDLSecond{88.60} & 32.25 & 73.45 & 54.20 \\
\rowcolor{DDLOursRow}
{\bfseries GDL-TC-EC} & 69.75 & \DDLSecond{49.44} & 54.85 & 66.62 & 32.17 & 37.80 & \DDLBest{41.25} & 86.10 & 33.88 & 73.20 & \DDLSecond{54.51} \\
\rowcolor{DDLOursRow}
{\bfseries DDL-2-Fixed} & 70.18 & 48.65 & 55.56 & 66.46 & 29.78 & 36.80 & 40.48 & 88.10 & 32.25 & 73.23 & 54.15 \\
\rowcolor{DDLOursRow}
{\bfseries DDL-2-CLI} & \DDLSecond{70.78} & \DDLSecond{49.44} & \DDLBest{56.59} & 66.08 & 32.17 & 36.20 & 39.76 & 86.80 & \DDLBest{34.45} & 73.37 & \DDLBest{54.56} \\
\rowcolor{DDLOursRow}
{\bfseries GDL-2-CLI} & 68.82 & 49.21 & 55.25 & \DDLSecond{66.88} & 30.97 & 36.40 & 40.28 & 87.80 & \DDLSecond{34.16} & \DDLBest{73.53} & 54.33 \\
\rowcolor{DDLOursRow}
{\bfseries DDL-2-UniformInit} & 70.29 & 48.77 & 55.09 & 66.58 & 32.85 & 35.60 & 40.17 & 88.30 & 32.54 & 73.03 & 54.32 \\
\rowcolor{DDLOursRow}
{\bfseries GDL-2-UniformInit} & 69.53 & 48.92 & 54.85 & 65.28 & 31.66 & 36.00 & 40.17 & 86.60 & 33.40 & \DDLSecond{73.48} & 53.99 \\
\bottomrule
\end{tabular}
\DDLTableNote{$^*$ denotes \texttt{acc\_norm}; other tasks use \texttt{acc}. Rec. denotes ReCoRD (exact match). Avg. is the unweighted ten-task mean. Bold is best and underlining is second-best within each shot setting.}
\end{table}

\begin{table}[!htbp]
\centering
\DDLCompactTableStyle\renewcommand{\arraystretch}{.96}
\caption{Complete one-shot downstream task accuracy (\%).}
\label{tab:accuracy_results_oneshot_full}
\begin{tabular}{@{}p{114pt}*{11}{>{\raggedleft\arraybackslash}p{\dimexpr(\linewidth-114pt-22\tabcolsep)/11\relax}}@{}}
\toprule
\textbf{Model} & PIQA & Hella.$^*$ & Wino. & ARC-e & ARC-c$^*$ & OBQA$^*$ & SIQA & SciQ & RACE & Rec. & Avg. \\
\midrule
\addlinespace[1pt]
Pre-LN & 70.24 & 46.75 & 52.64 & 65.32 & 32.76 & 34.40 & 40.33 & 88.50 & 32.63 & 70.91 & 53.45 \\
\addlinespace[1pt]\midrule
HyperConnections & \DDLBest{70.62} & 48.73 & 54.54 & \DDLBest{68.98} & 33.87 & 34.80 & 40.99 & 89.70 & 32.92 & 72.23 & 54.74 \\
mHC & 69.42 & 48.81 & 56.20 & 66.84 & 34.98 & 35.60 & 40.58 & 90.30 & 33.40 & 72.78 & 54.89 \\
AttnRes (Full) & 70.08 & 49.09 & 55.41 & 68.35 & 34.56 & 36.40 & 41.10 & 90.90 & \DDLSecond{34.07} & 72.69 & 55.27 \\
AttnRes (Block=8) & 69.53 & 47.29 & 56.59 & 65.03 & 33.19 & 33.40 & 40.63 & 89.50 & 33.40 & 71.79 & 54.04 \\
Linear Depth Memory & 69.70 & \DDLBest{49.40} & 56.67 & 66.96 & 33.53 & 36.40 & 40.63 & 89.80 & 33.59 & \DDLSecond{73.06} & 54.97 \\
\addlinespace[1pt]\midrule
DDL-TC ($d_v=1$) & 69.10 & 47.64 & 55.80 & 66.37 & 32.42 & 35.40 & 40.79 & 89.10 & 32.44 & 71.09 & 54.02 \\
DDL-CC & 70.18 & 48.85 & 56.27 & 67.97 & \DDLBest{35.24} & \DDLSecond{37.80} & \DDLSecond{41.97} & 90.60 & 32.82 & 72.79 & \DDLSecond{55.45} \\
DDL-TC & 69.97 & 48.89 & 55.01 & 67.76 & 34.81 & 36.00 & 41.71 & 90.00 & 33.88 & 72.46 & 55.05 \\
DDL-CC-EC & 69.91 & \DDLBest{49.40} & 55.33 & 67.34 & \DDLSecond{35.07} & \DDLBest{38.20} & 40.94 & 90.20 & 33.21 & 72.23 & 55.18 \\
DDL-TC-EC & 69.26 & 49.20 & 55.09 & \DDLSecond{68.64} & 34.13 & 36.60 & 41.45 & 89.80 & 32.73 & 72.77 & 54.97 \\
\addlinespace[1pt]\midrule
\multicolumn{12}{@{}l}{\textit{Ours}} \\
\addlinespace[1pt]
\rowcolor{DDLOursRow}
{\bfseries GDL-CC} & 70.08 & 49.02 & 55.25 & 68.27 & 33.62 & 35.60 & 40.99 & \DDLSecond{91.60} & 33.78 & 72.28 & 55.05 \\
\rowcolor{DDLOursRow}
{\bfseries GDL-TC} & \DDLBest{70.62} & 48.83 & 56.83 & 66.37 & 33.70 & 36.20 & 41.50 & 89.50 & 33.30 & 72.76 & 54.96 \\
\rowcolor{DDLOursRow}
{\bfseries GDL-CC-EC} & 69.70 & 48.99 & 57.14 & 67.55 & 34.64 & 35.80 & 41.04 & \DDLBest{91.80} & 32.73 & 72.58 & 55.20 \\
\rowcolor{DDLOursRow}
{\bfseries GDL-TC-EC} & 69.64 & \DDLSecond{49.38} & \DDLSecond{58.01} & 68.10 & 34.98 & 36.20 & \DDLBest{42.22} & 89.80 & \DDLBest{34.16} & \DDLBest{73.32} & \DDLBest{55.58} \\
\rowcolor{DDLOursRow}
{\bfseries DDL-2-Fixed} & 69.97 & 48.83 & 56.35 & 68.27 & 32.94 & 34.60 & 40.74 & 90.60 & 33.11 & 73.00 & 54.84 \\
\rowcolor{DDLOursRow}
{\bfseries DDL-2-CLI} & \DDLSecond{70.35} & 49.12 & 56.43 & 68.22 & 34.30 & 34.60 & 40.89 & 90.10 & 33.40 & 73.04 & 55.05 \\
\rowcolor{DDLOursRow}
{\bfseries GDL-2-CLI} & 69.37 & 49.23 & 56.04 & 67.34 & 33.62 & 35.60 & 40.99 & 90.10 & 32.92 & 73.05 & 54.83 \\
\rowcolor{DDLOursRow}
{\bfseries DDL-2-UniformInit} & 68.93 & 48.41 & 56.99 & 67.80 & 34.64 & 35.00 & 41.30 & 91.20 & 32.34 & 72.50 & 54.91 \\
\rowcolor{DDLOursRow}
{\bfseries GDL-2-UniformInit} & 68.88 & 49.31 & \DDLBest{58.80} & 67.76 & 34.22 & 34.60 & 41.35 & 90.00 & 33.11 & 72.91 & 55.09 \\
\bottomrule
\end{tabular}
\DDLTableNote{$^*$ denotes \texttt{acc\_norm}; other tasks use \texttt{acc}. Rec. denotes ReCoRD (exact match). Avg. is the unweighted ten-task mean. Bold is best and underlining is second-best within each shot setting.}
\end{table}

\FloatBarrier
\subsection{Recall And Retrieval Benchmark Details}

\begin{table}[!htbp]
\centering
\DDLTableStyle
\caption{Associative recall and rare-bigram accuracy by token lag (\%).}
\label{tab:ar_lag}
\begin{tabular}{@{}p{110pt}*{7}{>{\raggedleft\arraybackslash}p{\dimexpr(\linewidth-110pt-14\tabcolsep)/7\relax}}@{}}
\toprule
\multirow{2}{*}{{\bfseries Model}} & \multicolumn{2}{c}{\bfseries Recall} & \multicolumn{5}{c}{\bfseries AR-hit accuracy by token lag} \\
\cmidrule(lr){2-3}\cmidrule(lr){4-8}
& MQAR & AR-hit & 1 & 2--4 & 5--16 & 17--64 & 65--1024 \\
\midrule
Pre-LN & 10.83 & 71.05 & 68.63 & 60.31 & 77.05 & 74.81 & 65.63 \\
\addlinespace[1pt]\midrule
HyperConnections & 10.30 & 72.11 & 90.47 & 58.76 & 77.14 & 75.92 & 66.65 \\
mHC & 12.75 & 73.04 & 84.84 & 62.31 & \DDLSecond{78.33} & 76.61 & 67.78 \\
AttnRes (Full) & 16.92 & 71.09 & 86.19 & 60.21 & 77.05 & 74.33 & 65.84 \\
AttnRes (Block=8) & 15.07 & 71.24 & 81.12 & 59.71 & 75.83 & 74.35 & 66.75 \\
Linear Depth Memory & 17.82 & 72.85 & 87.84 & 61.19 & 77.84 & 76.39 & 67.68 \\
\addlinespace[1pt]\midrule
DDL-TC ($d_v=1$) & 5.87 & 71.21 & 80.58 & 59.76 & 77.39 & 74.58 & 65.90 \\
DDL-CC & 11.45 & 72.30 & 76.78 & 61.02 & 77.74 & 75.58 & 67.44 \\
DDL-TC & 15.71 & 72.47 & \DDLBest{93.38} & 60.25 & 77.55 & 75.37 & 67.80 \\
DDL-CC-EC & 12.84 & 73.20 & 88.33 & 61.76 & 77.97 & 76.73 & \DDLSecond{68.11} \\
DDL-TC-EC & 13.22 & 72.94 & 69.59 & 60.34 & 77.58 & 77.50 & 67.30 \\
\addlinespace[1pt]\midrule
\multicolumn{8}{@{}l}{\textit{Ours}} \\
\addlinespace[1pt]
\rowcolor{DDLOursRow}
{\bfseries GDL-CC} & \DDLBest{22.57} & 73.18 & 80.22 & 60.90 & 78.20 & 77.92 & 67.00 \\
\rowcolor{DDLOursRow}
{\bfseries GDL-TC} & 17.97 & 72.38 & \DDLSecond{91.13} & 59.35 & 76.96 & 75.67 & 67.58 \\
\rowcolor{DDLOursRow}
{\bfseries GDL-CC-EC} & 19.15 & 73.58 & 85.94 & 60.09 & 77.85 & 78.15 & 67.76 \\
\rowcolor{DDLOursRow}
{\bfseries GDL-TC-EC} & \DDLSecond{20.66} & 72.95 & 84.74 & 60.36 & 78.21 & 77.11 & 67.16 \\
\rowcolor{DDLOursRow}
{\bfseries DDL-2-Fixed} & 15.80 & 72.40 & 89.53 & \DDLSecond{62.77} & 77.51 & 75.56 & 67.47 \\
\rowcolor{DDLOursRow}
{\bfseries DDL-2-CLI} & 10.59 & \DDLSecond{73.80} & 84.63 & 60.99 & 78.31 & \DDLSecond{78.39} & 67.89 \\
\rowcolor{DDLOursRow}
{\bfseries GDL-2-CLI} & 18.49 & 72.77 & 86.83 & 61.09 & 78.15 & 77.38 & 66.43 \\
\rowcolor{DDLOursRow}
{\bfseries DDL-2-UniformInit} & 14.96 & 72.52 & 81.53 & 61.44 & 77.32 & 76.62 & 66.98 \\
\rowcolor{DDLOursRow}
{\bfseries GDL-2-UniformInit} & 18.85 & \DDLBest{75.00} & 77.96 & \DDLBest{63.26} & \DDLBest{79.11} & \DDLBest{79.68} & \DDLBest{69.26} \\
\bottomrule
\end{tabular}
\DDLTableNote{Lag is the token distance to the previous occurrence of a rare bigram. Transformer: 353M parameters; all DDL, GDL, DDL-2, and GDL-2 variants: 354M. Bold marks the best score and underline the second-best distinct score, including ties.}
\end{table}

\begin{table}[!htbp]
\centering
\DDLTableStyle
\caption{Extraction and BABILong state-tracking accuracy (\%).}
\label{tab:babilong_retrieval}
\begin{tabular}{@{}p{110pt}*{5}{>{\raggedleft\arraybackslash}p{\dimexpr(\linewidth-110pt-10\tabcolsep)/5\relax}}@{}}
\toprule
\multirow{2}{*}{{\bfseries Model}} & \multicolumn{2}{c}{\bfseries Extraction} & \multicolumn{3}{c}{\bfseries BABILong (0K)} \\
\cmidrule(lr){2-3}\cmidrule(lr){4-6}
& SWDE & FDA & QA1--5 & QA7 & QA8 \\
\midrule
Pre-LN & 44.28 & 8.98 & 46.36 & 84.40 & 57.30 \\
\addlinespace[1pt]\midrule
HyperConnections & 48.51 & 10.80 & 42.27 & 95.40 & 60.50 \\
mHC & 50.50 & 11.80 & 51.50 & 65.60 & 59.20 \\
AttnRes (Full) & 47.07 & 12.07 & 48.40 & 86.10 & 53.90 \\
AttnRes (Block=8) & 45.72 & 10.44 & 43.61 & 94.30 & 38.60 \\
Linear Depth Memory & 49.95 & 13.52 & 49.32 & 59.90 & 54.50 \\
\addlinespace[1pt]\midrule
DDL-TC ($d_v=1$) & 45.72 & 8.80 & 43.19 & \DDLSecond{95.50} & 51.90 \\
DDL-CC & 47.97 & 11.71 & 47.02 & \DDLBest{95.60} & 50.80 \\
DDL-TC & \DDLBest{51.22} & 14.16 & 48.78 & 49.30 & 59.10 \\
DDL-CC-EC & 47.79 & 11.71 & 45.28 & 91.30 & 59.50 \\
DDL-TC-EC & 48.33 & 14.07 & 47.72 & \DDLBest{95.60} & 53.40 \\
\addlinespace[1pt]\midrule
\multicolumn{6}{@{}l}{\textit{Ours}} \\
\addlinespace[1pt]
\rowcolor{DDLOursRow}
{\bfseries GDL-CC} & 48.24 & 8.44 & 44.68 & 54.60 & 56.50 \\
\rowcolor{DDLOursRow}
{\bfseries GDL-TC} & 47.07 & \DDLSecond{15.25} & 50.34 & 94.60 & \DDLBest{65.70} \\
\rowcolor{DDLOursRow}
{\bfseries GDL-CC-EC} & 46.80 & 9.17 & 45.09 & 74.80 & 52.10 \\
\rowcolor{DDLOursRow}
{\bfseries GDL-TC-EC} & \DDLSecond{50.68} & 14.43 & 50.34 & 56.90 & 54.00 \\
\rowcolor{DDLOursRow}
{\bfseries DDL-2-Fixed} & 47.52 & 12.34 & 45.14 & 87.40 & 53.30 \\
\rowcolor{DDLOursRow}
{\bfseries DDL-2-CLI} & 47.07 & 13.88 & 43.23 & 89.20 & \DDLSecond{62.90} \\
\rowcolor{DDLOursRow}
{\bfseries GDL-2-CLI} & 50.05 & 10.25 & \DDLSecond{52.72} & 76.70 & 56.20 \\
\rowcolor{DDLOursRow}
{\bfseries DDL-2-UniformInit} & 48.42 & 12.89 & 48.32 & 57.60 & 35.60 \\
\rowcolor{DDLOursRow}
{\bfseries GDL-2-UniformInit} & 49.95 & \DDLBest{16.61} & \DDLBest{53.78} & \DDLBest{95.60} & 61.00 \\
\bottomrule
\end{tabular}
\DDLTableNote{SWDE/FDA retain the last 976 prompt tokens. QA1--5 is the five-task mean: one, two, and three supporting facts, plus two and three argument relations. QA7 is counting; QA8 is lists. Transformer: 353M parameters; all DDL, GDL, DDL-2, and GDL-2 variants: 354M. Bold marks the best score and underline the second-best distinct score, including ties.}
\end{table}

\begin{table}[!htbp]
\centering
\DDLReportTableStyle
\caption{Single-needle retrieval as context length increases (mean accuracy, \%). Each entry is the arithmetic mean of the pass-key, number, and UUID S-NIAH tasks (500 examples per task and length). Bold is best and underline is second-best across all checkpoints; a leading checkpoint that is not shown is left unmarked.}
\label{tab:main_sniah}
\begin{tabular*}{\linewidth}{@{}l@{\extracolsep{\fill}}rrrr@{}}
\toprule
\textbf{Model} & \textbf{1K} & \textbf{2K} & \textbf{4K} & \textbf{8K} \\
\midrule
Pre-LN & \DDLSecond{99.13} & \DDLSecond{42.00} & 0.00 & 0.00 \\
mHC & 97.87 & 16.73 & 0.00 & 0.00 \\
Linear Depth Memory & 94.80 & 17.87 & 3.87 & 0.00 \\
DDL-TC & 97.13 & 39.27 & \DDLBest{15.53} & \DDLSecond{6.80} \\
GDL-TC-EC & 96.47 & 41.53 & 10.20 & \DDLBest{6.87} \\
DDL-2-Fixed & 85.13 & 40.13 & 8.80 & 0.00 \\
GDL-2-CLI & 90.53 & 32.27 & 5.93 & 0.07 \\
GDL-2-UniformInit & 95.60 & 32.00 & 9.47 & 0.07 \\
\bottomrule
\end{tabular*}
\DDLTableNote{1K is the pretraining context length. Table~\ref{tab:sniah} reports each of the three task families for all models.}
\end{table}

\begin{table}[!htbp]
\centering
\DDLCompactTableStyle
\caption{Zero-shot single-needle retrieval by context length (\%).}
\label{tab:sniah}
\begin{tabular}{@{}p{110pt}*{12}{>{\raggedleft\arraybackslash}p{\dimexpr(\linewidth-110pt-24\tabcolsep)/12\relax}}@{}}
\toprule
\multirow{3}{*}{{\bfseries Model}} & \multicolumn{4}{c}{\bfseries S-NIAH-1} & \multicolumn{4}{c}{\bfseries S-NIAH-2} & \multicolumn{4}{c}{\bfseries S-NIAH-3} \\
& \multicolumn{4}{c}{(pass-key retrieval)} & \multicolumn{4}{c}{(number in haystack)} & \multicolumn{4}{c}{(UUID in haystack)} \\
\cmidrule(lr){2-5}\cmidrule(lr){6-9}\cmidrule(lr){10-13}
& 1K & 2K & 4K & 8K & 1K & 2K & 4K & 8K & 1K & 2K & 4K & 8K \\
\midrule
Pre-LN & \DDLBest{100.00} & 51.60 & 0.00 & 0.00 & \DDLSecond{99.80} & 14.20 & 0.00 & 0.00 & 97.60 & 60.20 & 0.00 & 0.00 \\
\addlinespace[1pt]\midrule
HyperConnections & \DDLBest{100.00} & 29.20 & 0.00 & 0.00 & \DDLBest{100.00} & 4.40 & 0.00 & 0.00 & \DDLBest{98.40} & 52.00 & 0.00 & 0.00 \\
mHC & 99.60 & 2.20 & 0.00 & 0.00 & 99.60 & 0.20 & 0.00 & 0.00 & 94.40 & 47.80 & 0.00 & 0.00 \\
AttnRes (Full) & 96.20 & 7.80 & 0.00 & 0.00 & \DDLBest{100.00} & 11.00 & 0.00 & 0.00 & \DDLSecond{97.80} & 50.80 & 0.00 & 0.00 \\
AttnRes (Block=8) & \DDLBest{100.00} & 11.80 & 0.00 & 0.00 & \DDLBest{100.00} & 6.40 & 1.80 & 0.00 & 97.20 & 31.40 & 0.00 & 0.00 \\
Linear Depth Memory & 88.20 & 13.60 & 0.60 & 0.00 & 99.60 & 11.40 & 8.80 & 0.00 & 96.60 & 28.60 & 2.20 & 0.00 \\
\addlinespace[1pt]\midrule
DDL-TC ($d_v=1$) & \DDLBest{100.00} & \DDLBest{56.40} & \DDLSecond{19.60} & 0.00 & \DDLBest{100.00} & \DDLBest{27.40} & 2.20 & 0.20 & 90.80 & 51.00 & 0.20 & 0.00 \\
DDL-CC & \DDLSecond{99.80} & 33.00 & 14.40 & 1.40 & \DDLBest{100.00} & 10.40 & 7.60 & 0.00 & 89.80 & 46.40 & 2.80 & 0.00 \\
DDL-TC & 98.00 & 42.40 & 18.20 & \DDLSecond{7.60} & \DDLSecond{99.80} & 13.20 & \DDLBest{16.80} & 8.40 & 93.60 & 62.20 & \DDLSecond{11.60} & \DDLSecond{4.40} \\
DDL-CC-EC & 98.80 & 44.40 & 9.40 & 0.00 & \DDLBest{100.00} & 19.40 & 4.80 & 0.00 & 93.60 & 60.40 & 2.40 & 0.00 \\
DDL-TC-EC & \DDLBest{100.00} & 27.40 & \DDLBest{20.80} & 7.40 & \DDLBest{100.00} & 13.60 & \DDLSecond{15.80} & \DDLSecond{8.60} & 94.00 & 44.80 & 8.80 & \DDLSecond{4.40} \\
\addlinespace[1pt]\midrule
\multicolumn{13}{@{}l}{\textit{Ours}} \\
\addlinespace[1pt]
\rowcolor{DDLOursRow}
{\bfseries GDL-CC} & 99.60 & 36.40 & 6.20 & 0.00 & \DDLBest{100.00} & 10.80 & 3.60 & 0.00 & 78.20 & 57.20 & 1.60 & 0.00 \\
\rowcolor{DDLOursRow}
{\bfseries GDL-TC} & \DDLSecond{99.80} & 48.80 & 11.20 & \DDLBest{9.00} & \DDLBest{100.00} & 10.20 & 13.60 & \DDLBest{10.20} & 49.00 & \DDLSecond{62.80} & 6.40 & 1.00 \\
\rowcolor{DDLOursRow}
{\bfseries GDL-CC-EC} & 99.60 & 23.60 & 9.80 & 0.20 & \DDLBest{100.00} & 8.80 & 3.40 & 0.00 & 92.40 & 54.80 & 2.40 & 0.00 \\
\rowcolor{DDLOursRow}
{\bfseries GDL-TC-EC} & 93.60 & 42.80 & 12.40 & 5.60 & \DDLSecond{99.80} & 12.20 & 5.60 & 8.40 & 96.00 & \DDLBest{69.60} & \DDLBest{12.60} & \DDLBest{6.60} \\
\rowcolor{DDLOursRow}
{\bfseries DDL-2-Fixed} & \DDLBest{100.00} & \DDLSecond{53.20} & 19.40 & 0.00 & \DDLBest{100.00} & \DDLSecond{21.40} & 6.80 & 0.00 & 55.40 & 45.80 & 0.20 & 0.00 \\
\rowcolor{DDLOursRow}
{\bfseries DDL-2-CLI} & 99.20 & 34.00 & 12.00 & 2.20 & \DDLSecond{99.80} & 7.40 & 3.80 & 0.60 & 94.60 & 24.40 & 1.00 & 0.00 \\
\rowcolor{DDLOursRow}
{\bfseries GDL-2-CLI} & \DDLBest{100.00} & 36.80 & 4.20 & 0.20 & \DDLBest{100.00} & 13.80 & 10.60 & 0.00 & 71.60 & 46.20 & 3.00 & 0.00 \\
\rowcolor{DDLOursRow}
{\bfseries DDL-2-UniformInit} & 99.40 & 27.40 & 8.00 & 0.00 & \DDLBest{100.00} & 10.00 & 8.20 & 0.00 & 88.00 & 46.20 & 2.80 & 0.00 \\
\rowcolor{DDLOursRow}
{\bfseries GDL-2-UniformInit} & \DDLBest{100.00} & 36.20 & 13.80 & 0.20 & 99.60 & 17.20 & 11.60 & 0.00 & 87.20 & 42.60 & 3.00 & 0.00 \\
\bottomrule
\end{tabular}
\DDLTableNote{500 samples per length. S-NIAH-1 uses a repeated haystack; S-NIAH-2/3 use essay context. 1K/2K/4K/8K denote 1024/2048/4096/8192 tokens. Lengths above 1K exceed the training context. `--` marks a model or length that has not been scored. Transformer: 353M parameters; all DDL, GDL, DDL-2, and GDL-2 variants: 354M. Bold marks the best score and underline the second-best distinct score, including ties.}
\end{table}

\begin{table}[!htbp]
\centering
\DDLTableStyle
\caption{RULER retrieval accuracy at 1024 tokens (\%).}
\label{tab:ruler1024}
\begin{tabular}{@{}p{110pt}*{8}{>{\raggedleft\arraybackslash}p{\dimexpr(\linewidth-110pt-16\tabcolsep)/8\relax}}@{}}
\toprule
\multirow{2}{*}{{\bfseries Model}} & \multicolumn{3}{c}{\bfseries Single needle} & \multicolumn{3}{c}{\bfseries Multi-key} & {\bfseries Multi-query} & {\bfseries Multi-value} \\
\cmidrule(lr){2-4}\cmidrule(lr){5-7}\cmidrule(lr){8-8}\cmidrule(lr){9-9}
& S1 & S2 & S3 & MK1 & MK2 & MK3 & MQ & MV \\
\midrule
Pre-LN & \DDLBest{100.00} & \DDLSecond{99.80} & 97.60 & 56.80 & 10.80 & 17.60 & 38.20 & 52.55 \\
\addlinespace[1pt]\midrule
HyperConnections & \DDLBest{100.00} & \DDLBest{100.00} & \DDLBest{98.40} & 79.00 & 17.20 & 15.60 & \DDLSecond{71.20} & 77.05 \\
mHC & 99.60 & 99.60 & 94.40 & 64.60 & 9.00 & 11.00 & \DDLBest{74.80} & \DDLSecond{79.10} \\
AttnRes (Full) & 96.20 & \DDLBest{100.00} & \DDLSecond{97.80} & 81.60 & 15.20 & 22.00 & 58.40 & 74.75 \\
AttnRes (Block=8) & \DDLBest{100.00} & \DDLBest{100.00} & 97.20 & 59.60 & 9.80 & 2.60 & 42.05 & 46.30 \\
Linear Depth Memory & 88.20 & 99.60 & 96.60 & 70.20 & \DDLSecond{19.20} & 18.40 & 67.85 & 71.70 \\
\addlinespace[1pt]\midrule
DDL-TC ($d_v=1$) & \DDLBest{100.00} & \DDLBest{100.00} & 90.20 & 76.40 & 8.40 & 20.80 & 56.60 & 61.10 \\
DDL-CC & \DDLSecond{99.80} & \DDLBest{100.00} & 89.80 & 82.40 & 14.80 & 17.00 & 38.80 & 59.35 \\
DDL-TC & 98.00 & \DDLSecond{99.80} & 93.60 & 77.00 & \DDLBest{22.00} & 19.20 & 49.05 & 68.70 \\
DDL-CC-EC & 98.80 & \DDLBest{100.00} & 93.60 & \DDLBest{89.20} & 13.40 & \DDLBest{23.60} & 57.70 & 73.05 \\
DDL-TC-EC & \DDLBest{100.00} & \DDLBest{100.00} & 94.00 & 75.20 & 14.20 & 5.00 & 60.70 & 58.90 \\
\addlinespace[1pt]\midrule
\multicolumn{9}{@{}l}{\textit{Ours}} \\
\addlinespace[1pt]
\rowcolor{DDLOursRow}
{\bfseries GDL-CC} & 99.60 & \DDLBest{100.00} & 78.20 & 84.60 & 13.60 & 14.80 & 69.90 & \DDLBest{80.65} \\
\rowcolor{DDLOursRow}
{\bfseries GDL-TC} & \DDLSecond{99.80} & \DDLBest{100.00} & 48.40 & 65.80 & 12.00 & 11.40 & 54.40 & 59.75 \\
\rowcolor{DDLOursRow}
{\bfseries GDL-CC-EC} & 99.60 & \DDLBest{100.00} & 92.40 & 71.20 & 13.80 & 17.40 & 46.10 & 62.30 \\
\rowcolor{DDLOursRow}
{\bfseries GDL-TC-EC} & 93.60 & \DDLSecond{99.80} & 96.00 & \DDLSecond{88.60} & 15.60 & 22.80 & 68.70 & 78.60 \\
\rowcolor{DDLOursRow}
{\bfseries DDL-2-Fixed} & \DDLBest{100.00} & \DDLBest{100.00} & 55.40 & 73.00 & 13.80 & \DDLSecond{23.40} & 60.80 & 75.15 \\
\rowcolor{DDLOursRow}
{\bfseries DDL-2-CLI} & 99.20 & \DDLSecond{99.80} & 94.60 & 74.60 & 10.60 & 3.20 & 38.85 & 54.55 \\
\rowcolor{DDLOursRow}
{\bfseries GDL-2-CLI} & \DDLBest{100.00} & \DDLBest{100.00} & 71.60 & 71.40 & 7.80 & 15.80 & 71.05 & 69.25 \\
\rowcolor{DDLOursRow}
{\bfseries DDL-2-UniformInit} & 99.40 & \DDLBest{100.00} & 88.00 & 77.20 & 10.60 & 6.20 & 47.80 & 64.00 \\
\rowcolor{DDLOursRow}
{\bfseries GDL-2-UniformInit} & \DDLBest{100.00} & 99.60 & 87.20 & 70.60 & 12.00 & 14.60 & 60.35 & 72.35 \\
\bottomrule
\end{tabular}
\DDLTableNote{500 samples per task. S1/S2/S3 correspond to pass-key, number, and UUID. MQ is multi-query; MV is multi-value. Transformer: 353M parameters; all DDL, GDL, DDL-2, and GDL-2 variants: 354M. Bold marks the best score and underline the second-best distinct score, including ties.}
\end{table}

\subsection{Recall, Retrieval, And State-Tracking Protocols}
\label{app:memory_protocols}
\paragraph{Benchmarks.}
AR-hit~\citep{arora2023zoology} scores the
prediction of a rare bigram that has already occurred earlier in the
context, binned by the token distance (lag) to its previous occurrence; we
report accuracy (Table~\ref{tab:ar_lag}) and perplexity
(Table~\ref{tab:perplexity_results_medium}) on these tokens.
MQAR~\citep{arora2023zoology} presents key--value pairs and then queries
several of the keys. We evaluate zero-shot next-token accuracy on synthetic sequences: a query is correct when the argmax over those 8192 logits equals the
paired value, and we report the unweighted mean over eight settings (lengths
128, 256, 512, and 1024, with 8 to 128 pairs; 1000 sequences each).
SWDE and FDA~\citep{arora2024simple} require extracting a requested
attribute from a long document; prompts retain their last 976 tokens.
BABILong~\citep{kuratov2024babilong} asks questions whose answer depends on
one, two, or three supporting facts (QA1--QA3) or on two- and three-argument
relations (QA4--QA5). We evaluate the original stories without added text
(0K) and the same question types embedded in approximately 1{,}000 tokens of
distractor prose (1K), which makes evidence selection part of the task.
StateBench~\citep{petty2026fine} asks for the current value of a variable
after a sequence of assignments, at four levels: immutable assignments
(\emph{r-trivial}), mutable overwrites (\emph{aperiodic}), self-referential
updates (\emph{soluble}), and updates that reference other variables, including
permutations (\emph{general finite}). We report the aggregate over 18{,}000 examples per
model at the 1{,}024-token evaluation setting. RULER~\citep{hsieh2024ruler}
at 1{,}024 tokens covers single-needle (pass-key, number, and UUID),
multi-key, multi-query, and multi-value retrieval, with 500 examples per
task.

\paragraph{BABILong (0K).}
The original bAbI-style fact sequence is followed by its question, without
additional distractor prose. The 0K evaluation uses two-shot greedy
decoding and case-insensitive substring accuracy with a 16-token answer
budget. When a prompt exceeds the available 1{,}008 input tokens, the input
is clipped consistently across models. The reported 0K aggregate covers
QA1--QA5, while QA7 (counting) and QA8 (lists) are reported separately;
QA6 is not included in these results.

\paragraph{BABILong (1K).}
The same five question types are embedded in approximately 1{,}000 tokens
of unrelated narrative. The 1K label here denotes the approximate
distractor-context length; the original test collection independently
contains approximately 1{,}000 examples per task.
The 1K evaluation uses two-shot greedy decoding and case-insensitive
substring accuracy, with 32 reserved output tokens. An example is
\emph{excluded rather than clipped} if its complete prompt plus reserved
answer budget exceeds 1{,}024 tokens. This produces between roughly
860 and 1{,}000 scored examples per question type. The 0K and 1K protocols
differ in answer budget and overlength-example handling in addition to the
presence of distractor text.

\FloatBarrier
\subsection{Delimiter-Conditioned Summation}

We compare models trained at a fixed length
(Table~\ref{tab:synthetic-sum-main}) and on a mixture of shorter lengths
(Table~\ref{tab:synthetic-sum-variable}). Here length counts the
input sequence positions. In the addition experiment below it counts
the digits of each operand.

\begin{table}[!htbp]
\centering
\DDLTableStyle\fontsize{8.5}{10}\selectfont\renewcommand{\arraystretch}{.98}
\caption{Fixed-length delimiter-conditioned summation: exact-match accuracy (\%).
}
\label{tab:synthetic-sum-main}
\begin{tabular*}{\linewidth}{@{}l@{\extracolsep{\fill}} c l r r r@{}}
\toprule
\DDLBest{Task}
& \DDLBest{Length $L$}
& \DDLBest{Model}
& {\DDLBest{$d=1$}}
& {\DDLBest{$d=2$}}
& {\DDLBest{$d=4$}} \\
\midrule

\multirow{9}{*}{\texttt{last\_sum}}
& \multirow{4}{*}{32}
& DDL-CC-EC
& {\DDLBest{54.21}} & {9.77} & {13.97} \\
&
& GDL-CC-EC
& {53.64} & {10.07} & {13.20} \\
&
& GDL-2-Fixed
& {53.40} & {\DDLBest{13.34}} & {\DDLBest{15.09}} \\
&
& GDL-2-CLI
& {53.73} & {10.54} & {13.19} \\

\cmidrule(lr){2-6}

& \multirow{5}{*}{64}
& DDL-CC-EC
& {86.34} & {8.78} & {\DDLSecond{9.06}} \\
&
& GDL-CC-EC
& {88.03} & {9.17} & {\DDLBest{9.11}} \\
&
& GDL-2-Fixed
& {\DDLSecond{89.16}} & {10.05} & {9.02} \\
&
& GDL-2-CLI, $r{=}2$
& {\DDLBest{93.61}} & {\DDLBest{12.16}} & {2.95} \\
&
& GDL-2-CLI, $r{=}4$
& {86.03} & {\DDLSecond{11.59}} & {8.98} \\

\addlinespace[0.35em]
\midrule
\addlinespace[0.15em]

\multirow{9}{*}{\texttt{interval\_sum}}
& \multirow{4}{*}{32}
& DDL-CC-EC
& {\DDLBest{54.21}} & {12.63} & {23.74} \\
&
& GDL-CC-EC
& {51.55} & {16.53} & {24.54} \\
&
& GDL-2-Fixed
& {52.19} & {\DDLBest{20.04}} & {27.02} \\
&
& GDL-2-CLI
& {53.88} & {13.16} & {\DDLBest{28.61}} \\

\cmidrule(lr){2-6}

& \multirow{5}{*}{64}
& DDL-CC-EC
& {\DDLSecond{88.08}} & {11.03} & {\DDLSecond{16.48}} \\
&
& GDL-CC-EC
& {87.73} & {\DDLBest{21.00}} & {16.45} \\
&
& GDL-2-Fixed
& {81.69} & {15.89} & {\DDLBest{16.52}} \\
&
& GDL-2-CLI, $r{=}2$
& {85.75} & {10.77} & {3.20} \\
&
& GDL-2-CLI,  $r{=}4$
& {\DDLBest{89.75}} & {\DDLSecond{20.09}} & {\DDLBest{16.52}} \\

\bottomrule
\end{tabular*}
\DDLTableNote{Training: 2000 steps, scored at that step. $d$ denotes integer digit width. Higher is better.}
\end{table}

\FloatBarrier
\subsection{Addition With Fixed Operand Lengths}
\label{app:addition_sweep}

We train nine configurations with seeds 43--47. DDL-CC-EC and
GDL-CC-EC use the native implementations. At $r=1$ the only window
weight is one, so Fixed and CLI share a single control, GDL (window).
The two gated one-key implementations use the same gate scale of 0.05
and separate training runs. At $r=2,4,8$ we compare fixed averaging
with learned weights initialized to favor the newest pair (CLI).
Appendix~\ref{sec:deepnet_criteria_test} describes training and scoring.

\begin{table}[!htbp]
\centering
\DDLReportTableStyle
\caption{Exact match (\%) on two 33-digit operands. We report the
mean at step 5{,}000, then all five seeds, their mean and sample
standard deviation (SD) at step 10{,}000. Each evaluation uses
10{,}000 pairs.}
\label{tab:fixed_addition}
\begin{tabular*}{\linewidth}{@{}l@{\extracolsep{\fill}}rrrrrrrrr@{}}
\toprule
& & 5k & \multicolumn{5}{c}{10k by training seed} & \multicolumn{2}{c}{10k summary}\\
\cmidrule(lr){3-3}\cmidrule(lr){4-8}\cmidrule(l){9-10}
Model & $r$ & Mean & 43 & 44 & 45 & 46 & 47 & Mean & SD\\
\midrule
DDL-CC-EC & 1 & 93.95 & 63.67 & 99.84 & 89.24 & 85.23 & 95.85 & 86.77 & 14.10 \\
GDL-CC-EC & 1 & 60.22 & 11.64 & 77.48 & 4.30 & 95.74 & 99.83 & 57.80 & 46.33 \\
\midrule
GDL (window) & 1 & 51.45 & 95.05 & 0.05 & 30.87 & 99.28 & 0.00 & 45.05 & 49.24 \\
GDL-2-Fixed & 2 & 80.61 & 81.69 & 89.15 & 96.75 & 98.14 & 91.95 & \DDLBest{91.54} & \DDLBest{6.59} \\
GDL-2-Fixed & 4 & 77.04 & 85.46 & 99.23 & 34.37 & 54.81 & 88.72 & 72.52 & 26.98 \\
GDL-2-Fixed & 8 & 67.21 & 0.00 & 100.00 & 64.57 & 99.86 & 88.71 & 70.63 & 42.04 \\
\midrule
GDL-2-CLI & 2 & 58.75 & 68.17 & 4.27 & 16.61 & 98.09 & 85.57 & 54.54 & 41.87 \\
GDL-2-CLI & 4 & 75.22 & 95.52 & 94.73 & 25.47 & 17.70 & 89.21 & 64.53 & 39.37 \\
GDL-2-CLI & 8 & 58.64 & 42.00 & 0.00 & 88.11 & 99.81 & 99.97 & 65.98 & 43.93 \\
\bottomrule
\end{tabular*}
\DDLTableNote{GDL-2-Fixed weights all keys equally. CLI uses learned weights with initial sharpness 8.
All nine configurations score 100\% on mixed lengths 1 to 32 at
10k, and 0\% on fixed lengths 40 and 48 at both checkpoints.}
\end{table}

\paragraph{Seed and checkpoint variation.}
At 10{,}000 steps the two-key fixed window has the highest mean
exact match even when we omit any one seed across configurations.
The four-key CLI model scores 95.52\% and 94.73\% on seeds 43 and 44
but falls below 30\% on seeds 45 and 46.

\begin{table}[H]
\centering
\DDLReportTableStyle
\caption{Teacher-forced token accuracy (\%) on addition. For 33 digits
we give the five-seed mean at 5k, then each seed and the mean at 10k.
The last two columns give five-seed means at 10k.}
\label{tab:addition_tokens}
\begin{tabular*}{\linewidth}{@{}l@{\extracolsep{\fill}}rrrrrrrrrr@{}}
\toprule
& & 33 at 5k & \multicolumn{6}{c}{33 digits at 10k} & \multicolumn{2}{c}{Longer at 10k}\\
\cmidrule(lr){3-3}\cmidrule(lr){4-9}\cmidrule(l){10-11}
Model & $r$ & Mean & 43 & 44 & 45 & 46 & 47 & Mean & 40 & 48\\
\midrule
DDL-CC-EC & 1 & \DDLBest{99.82} & 98.76 & \DDLSecond{99.99} & \DDLSecond{99.69} & 99.53 & \DDLSecond{99.89} & \DDLSecond{99.57} & \DDLBest{70.00} & 37.27 \\
GDL-CC-EC & 1 & 98.62 & 95.69 & 99.28 & 91.57 & 99.87 & \DDLBest{100.00} & 97.28 & 54.66 & 40.87 \\
GDL (window) & 1 & 97.63 & \DDLSecond{99.86} & 93.04 & 97.34 & 99.98 & 95.88 & 97.22 & 49.56 & 38.65 \\
\midrule
GDL-2-Fixed & 2 & 99.19 & 99.35 & 99.66 & \DDLBest{99.91} & 99.95 & 99.74 & \DDLBest{99.72} & 56.15 & \DDLBest{46.24} \\
GDL-2-Fixed & 4 & \DDLSecond{99.32} & 99.60 & 99.98 & 97.02 & 98.27 & 99.69 & 98.91 & 50.61 & 39.17 \\
GDL-2-Fixed & 8 & 87.80 & 32.23 & \DDLBest{100.00} & 98.85 & \DDLBest{100.00} & 99.67 & 86.15 & 40.25 & 30.38 \\
\midrule
GDL-2-CLI & 2 & 98.31 & 99.15 & 94.97 & 93.07 & 99.95 & 99.58 & 97.34 & 55.09 & 42.38 \\
GDL-2-CLI & 4 & 99.17 & \DDLBest{99.88} & 99.84 & 96.45 & 96.76 & 99.67 & 98.52 & \DDLSecond{61.81} & \DDLSecond{42.59} \\
GDL-2-CLI & 8 & 97.97 & 97.73 & 94.41 & 99.66 & \DDLSecond{99.99} & \DDLBest{100.00} & 98.36 & 54.01 & 42.40 \\
\bottomrule
\end{tabular*}
\DDLTableNote{Both operands have the indicated number of digits.
We rank the displayed percentages. A rounded 100.00 can still include
token errors. Table~\ref{tab:fixed_addition} uses the same 33-digit examples.}
\end{table}

\FloatBarrier

\section{Synthetic Task Definitions and Protocols}

\begin{table}[!htbp]
\centering
\DDLReportTableStyle
\caption{Evaluation and training protocols. We train separate
models for the synthetic tasks.}
\label{tab:experimental_tracks}
\begin{tabular*}{\linewidth}{@{}p{98pt}@{\extracolsep{\fill}}p{126pt}p{176pt}@{}}
\toprule
\textbf{Track} & \textbf{Training regime} & \textbf{Primary evaluation} \\
\midrule
Language modeling & 100k steps; 1{,}024-token context; \(\approx\)49.2B tokens & Validation perplexity; ten-task zero-/one-shot averages; retrieval \\
Fixed-length sums & 2k steps; lengths 32 and 64 & Exact match at the training length; digit widths \(d\in\{1,2,4\}\) \\
Length-generalizing sums & 5k steps; prefix length \(5\)--\(32\) & Exact match at held-out lengths 33, 40, and 48 \\
Addition by window & 10k steps, 24 layers, 5 seeds, 1 to 32 digits & Exact match with both operands fixed at 33, 40 or 48 digits \\
\bottomrule
\end{tabular*}
\end{table}

\subsection{Long-Horizon Synthetic Sum Tasks}
\label{sec:task_synthetic_sum}

We use delimiter-conditioned summation tasks as controlled diagnostics for long-horizon state
control. Both tasks share the same format: a prefix of positive integer tokens and delimiter tokens is
followed by a query token, an equality token, and an answer suffix. The model is trained
autoregressively with masked next-token log-likelihood on the answer suffix only, so the prefix
serves as context.

In \texttt{last\_sum}, the model must sum all integers strictly
after the final delimiter \texttt{R}. If
\[
r^\star = \max\{i : x_i=\texttt{R}\},
\]
then the target is
\[
y=\sum_{\substack{i>r^\star \\ x_i\in\mathbb{N}}} x_i .
\]
This task tests whether the model can learn a reset-and-accumulate rule: numbers before the final
delimiter should be forgotten, while numbers after it should be retained until the query.

In \texttt{interval\_sum}, the prefix contains exactly two delimiter tokens, and the model must sum
only the integers strictly between them. If
\[
r_1 < r_2,
\qquad
x_{r_1}=x_{r_2}=\texttt{R},
\]
then the target is
\[
y=\sum_{\substack{r_1<i<r_2 \\ x_i\in\mathbb{N}}} x_i .
\]
This task is more selective: the model must open a write gate after the first delimiter, close it
after the second delimiter, and ignore all tokens outside the interval.

\subsection{Variable Long-Horizon Synthetic Sum Tasks}
\label{sec:task_variable_synthetic_sum}

We further test length extrapolation using the same synthetic sum family. Models
are trained on randomized prefix lengths sampled uniformly from $\{5,\dots,32\}$ and evaluated
at the held-out lengths 33, 40, and 48.

We keep the same masked next-token objective on the answer suffix and report sequence-level
exact-match accuracy at each held-out length (Table~\ref{tab:synthetic-sum-variable}).

\subsection{Variable-Digit Addition}
\label{sec:deepnet_criteria_test}

\paragraph{Task.}
Following the use of arithmetic for sequence generalization
by \citet{kaiser2015neural}, we sample the lengths of two operands
independently from 1 to 32 digits during training. The prompt
contains the operands separated by \texttt{+} and ends with
\texttt{=}. The target gives the sum least significant digit first.
We apply next-token loss only to the answer suffix. A fixed split
uses the same specified digit count for both operands.

\paragraph{Teacher-forced evaluation.}
At answer position $t$, the model sees the prompt and the correct
answer tokens before $t$, even if its earlier predictions were wrong.
For pair $i$ let $m_i$ be the number of scored suffix tokens and
$c_{it}$ indicate whether the highest-scoring token is correct. We use
\[
 \mathrm{Exact\ match}=\frac{100}{N}\sum_{i=1}^{N}
 \prod_{t=1}^{m_i}c_{it},\qquad
 \mathrm{Token\ accuracy}=100\,
 \frac{\sum_{i=1}^N\sum_{t=1}^{m_i}c_{it}}{\sum_{i=1}^N m_i}.
\]
Both include answer formatting and the end-of-sequence token.
One mistake makes the entire pair fail exact match but costs only
one token in the second metric. For each full evaluation we use
$N=10{,}000$ pairs per split and average the resulting percentages
over five training seeds. At 33 digits these pairs contain 376{,}030
scored tokens. The two metrics differ from greedy completion, where
the model conditions on its own preceding predictions.

\paragraph{Online probes.}
We also evaluate on 1{,}024 pairs during training. All 45 runs have
online results at steps 1{,}000 through 4{,}000 at intervals of 1{,}000.
The fixed two-key run with seed 43 lacks online probes at steps
5{,}000 through 9{,}000. We therefore end the curves in
Figure~\ref{fig:addition_learning} at step 4{,}000. All 45 runs
have full evaluations at steps 5{,}000 and 10{,}000.

\paragraph{Window sweep.}
The models have 24 layers, width 1{,}024, eight attention heads and a
context of 110 tokens. We train in BF16 with the Triton backend.
Two microbatches of 256 examples give a global batch of 512.
AdamW uses $(\beta_1,\beta_2)=(0.9,0.95)$, weight decay 0.1 and
gradient clipping at 1. We warm up for 1{,}000 steps and use cosine
decay from $10^{-4}$ to $5\times10^{-6}$. The eight-key runs use
an H200 and the other runs use an H100. We evaluate after 5{,}000
and 10{,}000 updates.

\section{Optimization, Numerical Precision, and Initialization}

\begin{table}[!htbp]
\centering
\DDLReportTableStyle
\caption{Base architecture configurations used in the DDL family of experiments
\citep{zhang2026deep}. Parameter counts are for the reference backbone;
expanded-state and gated variants add a small number of parameters.}
\label{tab:model_sizes}
\begin{tabular*}{\linewidth}{@{}l@{\extracolsep{\fill}}rrrrr@{}}
\toprule
\textbf{Model} & \textbf{Parameters} & \textbf{Layers} & \textbf{Heads} &
\textbf{Head dim.} & \textbf{Hidden size} \\
\midrule
Small-size  & 123.6M & 12 & 6 & 128 & 768 \\
Medium-size & 353.5M & 24 & 8 & 128 & 1024 \\
\bottomrule
\end{tabular*}
\end{table}

\subsection{Precision, Normalization, \& Optimizer}
\label{sec:precision-norm-optim}

We train with BF16 mixed precision under \texttt{torch.autocast}, which keeps master weights, gradients, and optimizer states in FP32.  We enable TF32 for matrix multiplications on supported hardware. For numerical stability, some components run in full FP32 precision, including the statistics computation within RMSNorm layers, the final cross-entropy loss, and the internal accumulation steps of the fused DDL Triton kernel.

All normalization is RMSNorm. The models are pre-norm: an RMSNorm layer precedes each attention and MLP sublayer in the Transformer blocks, and a final RMSNorm precedes the output projection. Inside attention, an additional learnable RMSNorm is applied to the query and key tensors after the rotary embeddings \citep{su2024roformer} (QK-RMSNorm), and the MLPs use SwiGLU activations \citep{shazeer2020glu}. All RMSNorm layers use an epsilon of $10^{-5}$, a learnable element-wise affine gain, and no bias. The DDL update rule also RMS-normalizes its key direction, which makes the update invariant to the scale of the key.

For the controlled synthetic tasks in Section~\ref{sec:synthetic_results}, we use the AdamW optimizer~\citep{loshchilov2017decoupled} with a weight decay of 0.1, $\beta_1=0.9$, $\beta_2=0.95$, and gradient clipping at a norm of 1.0. The learning rate follows a cosine decay schedule with a linear warmup phase.

\subsection{Spectral Initialization And \textmu P-Style Scaling}
\label{sec:init-mup}

To improve stability across both depth and width, we combine a spectral initialization scheme
with a simplified Maximal Update Parametrization (\textmu P) learning-rate scaling
\citep{yang2021tuning,yang2023tensor}. All biases are initialized to zero.

\paragraph{Embeddings.}
Token embeddings, tied with the language-modeling head, are initialized from
\(\mathcal{N}(0,\sigma_{\mathrm{emb}}^2)\), where \(\sigma_{\mathrm{emb}}\) is kept small
and independent of model width. This prevents token identity information from dominating
the residual stream at initialization.

\paragraph{Hidden linear layers.}
For each non-embedding matrix weight
\(\mathbf{W}\in\mathbb{R}^{n_{\mathrm{out}}\times n_{\mathrm{in}}}\), we sample
\(\mathbf{W}_{ij}\sim\mathcal{N}(0,\sigma^2)\) with
\begin{equation}
    \sigma
    =
    \frac{\alpha_{\mathrm{hidden}}}{\sqrt{n_{\mathrm{in}}}}
    \min\!\left(1,\sqrt{\frac{n_{\mathrm{out}}}{n_{\mathrm{in}}}}\right),
\end{equation}
where \(\alpha_{\mathrm{hidden}}\in(0,1]\) is a global shrinkage factor. For square or
expansive layers, this reduces to the usual fan-in scaling
\(\sigma\propto n_{\mathrm{in}}^{-1/2}\). For compressive layers
\((n_{\mathrm{out}}<n_{\mathrm{in}})\), the additional factor
\(\sqrt{n_{\mathrm{out}}/n_{\mathrm{in}}}\) makes the map more contractive, improving
operator-norm control at initialization.

\paragraph{Residual output projections.}
We apply an additional depth-dependent scale to the output projections of residual
branches, namely the attention output projection and the second MLP projection. Let \(L\)
denote the number of Transformer blocks and let \(\sigma\) be the base spectral standard
deviation above. We initialize these residual output matrices with
\begin{equation}
    \sigma_{\mathrm{res\text{-}out}}
    =
    s_L \sigma.
\end{equation}
A standard GPT-style choice is \(s_L=(2L)^{-1/2}\) , which scales the variance of each
residual branch by \(1/(2L)\) \citep{radford2019language}. Under the approximation
\[
    x_{l+1}=x_l+F_l(x_l),
    \qquad
    \mathrm{Var}(x_L)
    \approx
    \mathrm{Var}(x_0)+\sum_{l<L}\mathrm{Var}(F_l(x_l)),
\]
this keeps the cumulative residual contribution \(O(1)\) as depth increases.

For our configurations, we instead use the more conservative choice
\begin{equation}
    s_L = \frac{1}{L}.
\end{equation}
This scales each residual-branch variance by \(1/L^2\), so the total residual contribution
at initialization is \(O(1/L)\). The resulting network is therefore initialized closer to
the identity map, which reduces the chance that early residual branches dominate the hidden
state in very deep models. Related depth-aware
initialization schemes, such as DeepNorm/DeepNet, pursue the same stability goal through
different residual and weight-scaling rules \citep{wang2024deepnet}.

\section{Implementation Details}

\subsection{Convolutional Compressors And Expansion}
\label{app:conv_impl}
\paragraph{Expanded tensor layout.}
The persistent state has shape $(B,T,d,d_v)$, with $d_v=4$ by default.
EC applies a causal convolution to each embedding feature, mapping
$(B,T,d)$ to $(B,T,d d_v)$, and reshapes the output to $(B,T,d,d_v)$.
The temporal kernel has width $k_e=4$ and starts at the identity.
Without EC, we replicate the embedding along the last dimension.

\paragraph{Compression.}
TC treats the $d d_v$ coordinates as independent temporal channels.
It applies a causal depthwise convolution of width $k_t=4$, restores
the shape $(B,T,d,d_v)$, and pools over the last axis with a learned
read vector. CC reshapes the state to $(BT,d,d_v)$ and mixes the $d_v$
channels of each feature. A single depthwise convolution of length $d_v$
can implement this mixing. Both compressors return a $(B,T,d)$ tensor
before each attention or MLP sublayer and before the output head.

\paragraph{Complexity and causality.}
For fixed $d_v$ and kernel widths, the extra compression cost is
$O(dd_v)$ per token for CC and $O(k_tdd_v)$ for TC, while the one-time EC
expansion is $O(k_edd_v)$ per token.  With streaming decoding,
EC stores $k_e-1$ past input embeddings; TC stores $k_t-1$ past expanded
states per active compressor; CC needs no extra token-axis history.  DDL-2's
layer-causal window needs key--value history across layers at the current
token and is orthogonal to these token-history requirements.
Appendix~\ref{app:conv_operators} gives the operators as equations.

\paragraph{Normalized and clamped scalar GDL in the GPT implementation.}
The implementation in \texttt{DDL-gpt-mha-rope-CC-EC-lambda.py} uses a
normalized key and an effective ridge coefficient rather than the raw
parameterization above. Let
\[
\hat{\kb}_l
:=
\frac{\operatorname{RMSNorm}_{\varepsilon_k}(\kb_l)}{\sqrt{d}},
\qquad
\beta_l
:=
2\,\sigma(b_{\beta,l}),
\qquad
\bar{\lambda}_l
:=
\lambda_{\mathrm{scale}}\sigma(b_{\lambda,l}),
\]
and define
\[
\lambda_{\mathrm{eff},l}
:=
\bar{\lambda}_l\|\hat{\kb}_l\|_2^2,
\qquad
\eta_l
:=
\frac{\beta_l}
{\|\hat{\kb}_l\|_2^2+\lambda_{\mathrm{eff},l}+\varepsilon},
\]
\[
\gamma_l
:=
1-\operatorname{clamp}\bigl(
\eta_l\lambda_{\mathrm{eff},l},\,0,\,1-\varepsilon_\gamma
\bigr).
\]
The implemented update is therefore
\begin{equation}
\Xb_{l+1}
=
\gamma_l\Xb_l
+
\eta_l\hat{\kb}_l
\bigl(\vb_l^\top-\hat{\kb}_l^\top\Xb_l\bigr).
\label{eq:gddl_impl_update}
\end{equation}
Equivalently, the code returns the numerically identical form
\[
\Xb_{l+1}
=
\gamma_l\Bigl(
\Xb_l
+
\hat{\eta}_l\hat{\kb}_l
\bigl(\vb_l^\top-\hat{\kb}_l^\top\Xb_l\bigr)
\Bigr),
\qquad
\hat{\eta}_l:=\eta_l/\gamma_l .
\]
When the clamp is inactive, Eq.~\eqref{eq:gddl_impl_update} is the usual
rank-1 GDL update with $\hat{\kb}_l$ in place of $\kb_l$ and
$\lambda_{\mathrm{eff},l}$ in place of $\lambda_l$. When the clamp is active,
the update enforces a positive carry gate directly.

\paragraph{Spectral-norm computation in the higher-rank DDL-2 GPT implementation.}
The step size of the weighted $r$-key update in
Eq.~\eqref{eq:weighted_rankr_descent},
\[
\eta_l
:=
\frac{\beta_l}{\|\Kb_l\Pib_l^{1/2}\|_2^2+\lambda_l+\varepsilon},
\]
contains the unweighted step size of Eq.~\eqref{eq:rankr_descent} as the case
$\Pib_l=s_l^{-1}\Ib_{s_l}$. The implementation computes the spectral norm in
this denominator exactly rather than approximating it, because the descent
guarantee requires $\eta_l$ to stay below $2/L_l^{(r,\pi)}$. An estimate that
underestimates $\|\Kb_l\Pib_l^{1/2}\|_2^2$, such as a truncated power
iteration, whose Rayleigh quotients never exceed the largest eigenvalue,
would enlarge $\eta_l$ beyond the analyzed range. Since $s_l\le r$ is small,
the code works with the small weighted Gram matrix
\[
\mathbf{G}_l
:=
\Pib_l^{1/2}\Kb_l^\top\Kb_l\Pib_l^{1/2}
\in\mathbb{R}^{s_l\times s_l},
\qquad
\|\Kb_l\Pib_l^{1/2}\|_2^2=\lambda_{\max}(\mathbf{G}_l),
\]
whose entries cost $O(d\,s_l^2)$ to form, against $O(d\,d_v\,s_l)$ for the
update itself, so the $s_l\times s_l$ eigenproblem is a negligible part of
the work.

The PyTorch reference implementation \texttt{DDL2-gpt-mha-rope-CC-EC-lambda.py}
forms the unweighted Gram matrix $\Kb_l^\top\Kb_l$ in FP32, symmetrizes it,
takes the largest eigenvalue from \texttt{torch.\allowbreak linalg.\allowbreak eigvalsh}, clamped at
zero against rounding, and divides it by $s_l$. The throughput measurements in Section~\ref{sec:throughput} use CuTe depth blocks, listed in
Table~\ref{tab:throughput_kernels}. The accelerated Triton backend described here replaces
this path with a fused kernel that forms $\mathbf{G}_l$, computes
$\lambda_{\max}(\mathbf{G}_l)$, and applies the $r$-key update in a single pass per token. Inside the kernel, the Gram matrix
is accumulated in FP32 and diagonalized by cyclic Jacobi rotations. For
$s_l=2$ a single rotation is exact; for $s_l\in\{3,4\}$ the matrix entries
and rotations are held as scalars in registers; and for $5\le s_l\le 16$ the
window is padded to a power-of-two tile and each round applies disjoint
rotations in round-robin order. The sweeps stop once the off-diagonal
Frobenius norm falls below FP32 rounding of the matrix, after which, by
Weyl's inequality, the diagonal equals the eigenvalues to FP32 accuracy, so
the kernel computes the same exact quantity as the reference rather than an
approximation to it. Jacobi rotations are backward stable and also return the
unit eigenvector $\mathbf{u}_l$ of $\lambda_{\max}(\mathbf{G}_l)$, which the
fused backward pass uses through
\[
\mathrm{d}\lambda_{\max}(\mathbf{G}_l)
=
\mathbf{u}_l^\top\,\mathrm{d}\mathbf{G}_l\,\mathbf{u}_l ,
\]
valid whenever the largest eigenvalue is simple. The kernel uses one program
per token, fixed launch configurations, and no atomic operations, so its
forward and backward passes are deterministic.

\paragraph{Learning-rate and $\lambda$-rescaling for deep layers.}
Following \citet{yang2023spectral}, we scale the optimizer learning rate as
\[
\rho_{\mathrm{new}}
=
\rho_{\mathrm{base}}
\sqrt{\frac{L_{\mathrm{base}}}{L_{\mathrm{new}}}},
\]
where \(\rho_{\mathrm{base}}\) and \(L_{\mathrm{base}}\) denote the optimizer learning rate and depth of the base configuration, respectively. The base model is the small GPT-style model of \citet{Karpathy2022}, with \texttt{n\_layer = 12}, \texttt{head\_dim = 128}, \texttt{num\_head = 6} and \texttt{n\_embd = 768}.

For a fixed initial forgetting budget across depth, the gate scale
decreases with the number of layers as
\[
s_\lambda
=
O\!\left(\frac{1}{L}\right).
\]
We calibrate the budget \(c\) on the small model using its initial
step multiplier \(\beta_{\mathrm{init}}\), sigmoid output \(p_\lambda\),
and gate scale \(s_\lambda\). We hold \(c\) fixed as depth increases.

\section{Depth-Block Algorithms}
\label{app:depth_blocks}

Each attention or MLP sublayer performs one update of the expanded state. Our
CuTe kernels group $b$ consecutive updates into a \emph{depth block} and write the
full state only once per block. Within a block, they store a small table of
coefficients instead. Grouping does not change the model. The sublayers still run
in order, and in exact arithmetic each one reads the same state as without blocks.

\subsection{State Within A Block}
\label{app:block_state}

We use the notation of Section~\ref{sec:rankr_method} for a single token. The key
$\kb_l$ is the output of sublayer $l$, written $\hb_{l,t}$ in
Eq.~\eqref{eq:compress_process}, and $\hat{\kb}_l$ is its normalized form from
Appendix~\ref{app:conv_impl}. As in Eq.~\eqref{eq:gddl_impl_update}, the kernels use
$\hat{\kb}_l$ in place of $\kb_l$, so the columns of $\Kb_l$ in this section are
$\hat{\kb}_i$ for $i\in\mathcal{I}_l$.

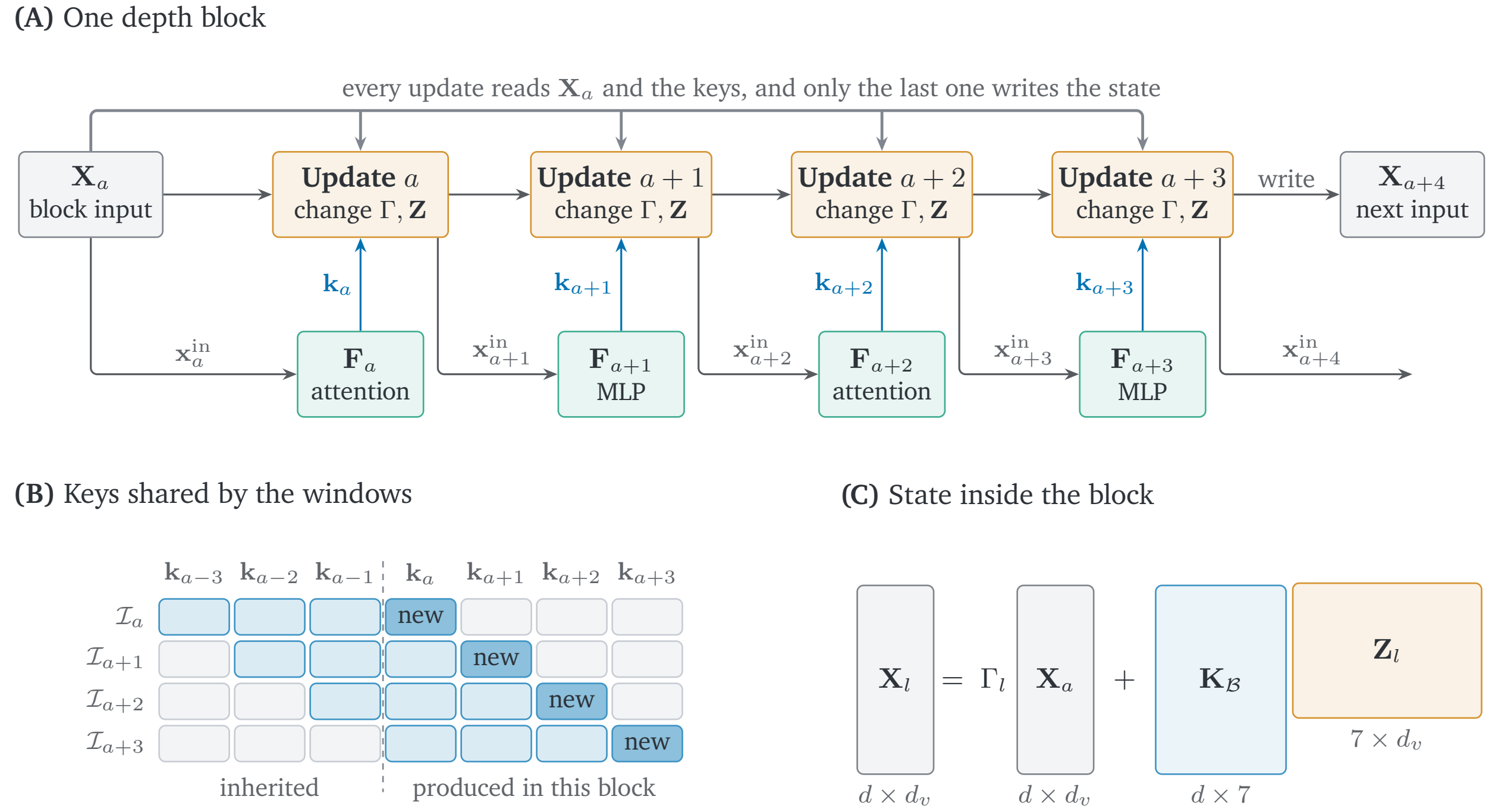
\begin{figure}[H]
    \centering
\begin{adjustbox}{max width=\linewidth}
\begin{tikzpicture}[x=1cm,y=1cm,
    bx/.style={minimum width=1.95cm, minimum height=0.95cm, inner sep=2pt},
    cell/.style={minimum width=0.78cm, minimum height=0.40cm, inner sep=0pt, font=\scriptsize}]

    \node[anchor=west, font=\footnotesize, text=figInk] at (-1.0,1.95) {\textbf{(A)} One depth block};
    \node[figstate, bx, minimum width=1.6cm] (xa) at (0,0) {$\Xb_a$\\[-1pt] {\scriptsize block input}};
    \foreach \i/\sub/\kind/\x in {0/a/attention/3.0, 1/a+1/MLP/5.9, 2/a+2/attention/8.8, 3/a+3/MLP/11.7} {
        \node[figgate, bx] (u\i) at (\x,0) {\textbf{Update} $\sub$\\[-1pt] {\scriptsize change $\Gamma,\Zb$}};
        \node[figval,  bx, minimum width=1.4cm] (f\i) at (\x,-2.0) {$\Fb_{\sub}$\\[-1pt] {\scriptsize \kind}};
        \draw[figarrow, draw=figKey] (f\i.north) -- node[fignote, text=figKey, left=1pt] {$\kb_{\sub}$} (u\i.south);
    }
    \node[figstate, bx, minimum width=1.6cm] (xb) at (14.7,0) {$\Xb_{a+4}$\\[-1pt] {\scriptsize next input}};
    \draw[figarrow] (xa) -- (u0);
    \draw[figarrow] (u0) -- (u1);
    \draw[figarrow] (u1) -- (u2);
    \draw[figarrow] (u2) -- (u3);
    \draw[figarrow] (u3) -- node[fignote, above=1pt] {write} (xb);
    \draw[figarrow] (xa.south) |- node[fignote, pos=0.75, above=1pt] {$\xb_{a}^{\mathrm{in}}$} (f0.west);
    \foreach \i/\j/\sub in {0/1/a+1, 1/2/a+2, 2/3/a+3} {
        \draw[figarrow] ([xshift=0.86cm]u\i.south) |- node[fignote, pos=0.77, above=1pt] {$\xb_{\sub}^{\mathrm{in}}$} (f\j.west);
    }
    \draw[figarrow] ([xshift=0.86cm]u3.south) |- node[fignote, pos=0.74, above=1pt] {$\xb_{a+4}^{\mathrm{in}}$} (14.7,-2.0);
    \draw[figcarry] (xa.north) -- ++(0,0.45) -| (u3.north);
    \foreach \i in {0,1,2} { \draw[figcarry] ([yshift=0.45cm]u\i.north) -- (u\i.north); }
    \node[fignote, anchor=south] at (7.35,0.99) {every update reads $\Xb_a$ and the keys, and only the last one writes the state};

    \begin{scope}[shift={(1.15,-4.70)}]
        \node[anchor=west, font=\footnotesize, text=figInk] at (-2.15,1.35) {\textbf{(B)} Keys shared by the windows};
        \foreach \c/\sub in {0/a-3, 1/a-2, 2/a-1, 3/a, 4/a+1, 5/a+2, 6/a+3} {
            \node[fignote] at (\c*0.84,0.48) {$\kb_{\sub}$};
        }
        \foreach \r/\sub in {0/a, 1/a+1, 2/a+2, 3/a+3} {
            \node[fignote, anchor=east] at (-0.50,-\r*0.47) {$\mathcal{I}_{\sub}$};
            \foreach \c in {0,...,6} {
                \pgfmathtruncatemacro{\d}{\c-\r}
                \ifnum\d=3 \node[figkey, cell, fill=figKey!45] at (\c*0.84,-\r*0.47) {new};
                \else\ifnum\d<0 \node[figstate, cell, draw=figMute!70] at (\c*0.84,-\r*0.47) {};
                \else\ifnum\d>3 \node[figstate, cell, draw=figMute!70] at (\c*0.84,-\r*0.47) {};
                \else \node[figkey, cell, fill=figKey!14] at (\c*0.84,-\r*0.47) {};
                \fi\fi\fi
            }
        }
        \draw[figLine, line width=0.5pt, dash pattern=on 2pt off 2pt] (2.10,0.62) -- (2.10,-1.95);
        \node[fignote, anchor=north] at (0.84,-1.74) {inherited};
        \node[fignote, anchor=north] at (3.78,-1.74) {produced in this block};
    \end{scope}

    \begin{scope}[shift={(8.95,-5.40)}]
        \node[anchor=west, font=\footnotesize, text=figInk] at (-0.75,2.05) {\textbf{(C)} State inside the block};
        \node[figstate, minimum width=0.85cm, minimum height=2.1cm, inner sep=1pt] (cx) at (0,0) {$\Xb_l$};
        \node[text=figInk, font=\footnotesize] at (0.88,0) {$=\;\Gamma_l$};
        \node[figstate, minimum width=0.85cm, minimum height=2.1cm, inner sep=1pt] (ca) at (1.78,0) {$\Xb_a$};

        \node[text=figInk, font=\footnotesize] at (2.55,0) {$+$};
        \node[figkey,  minimum width=1.45cm, minimum height=2.1cm, inner sep=1pt] (ck) at (3.62,0) {$\Kb_{\mathcal{B}}$};
        \node[figgate, minimum width=2.1cm, minimum height=1.5cm, inner sep=1pt] (cz) at (5.47,0.325) {$\Zb_l$};

        \node[fignote, anchor=north] at ([yshift=-2pt]cx.south) {$d\times d_v$};
        \node[fignote, anchor=north] at ([yshift=-2pt]ca.south) {$d\times d_v$};
        \node[fignote, anchor=north] at ([yshift=-2pt]ck.south) {$d\times 7$};
        \node[fignote, anchor=north] at ([yshift=-2pt]cz.south) {$7\times d_v$};

    \end{scope}
\end{tikzpicture}
\end{adjustbox}
    \caption{\textbf{Forward pass through one depth block} ($r=4$, $b=4$). (A) Sublayer $l$ reads $\xb_l^{\mathrm{in}}$ and returns the key $\kb_l$. Each update changes only $\Gamma$ and $\Zb$, then computes the input of the next sublayer. The full state is written once, at the end of the block. (B) The four windows use seven distinct keys. Dark cells mark the key added by the update. (C) Every state inside the block follows from the block input, the keys, and one small table.}
    \label{fig:depth_block_forward}
\end{figure}

Consider a block of updates $a,\ldots,a+b-1$ that starts from the state $\Xb_a$. The
windows of these updates overlap. Let $\mathcal{B}$ contain the layers in all of
them, and let $\Kb_{\mathcal{B}}$ collect the keys $\hat{\kb}_i$ for
$i\in\mathcal{B}$. These are the $b$ keys produced in the block and up to $r-1$ keys
inherited from the block before it. By Eq.~\eqref{eq:weighted_rankr_gradient_update},
each update scales the state by $\gamma_l$ and adds a combination of the keys in its
window. Every state in the block therefore has the form
\begin{equation}
\Xb_l=\Gamma_l\Xb_a+\Kb_{\mathcal{B}}\Zb_l,
\qquad
\Gamma_l:=\prod_{j=a}^{l-1}\gamma_j .
\label{eq:block_state}
\end{equation}
The table $\Zb_l\in\mathbb{R}^{|\mathcal{B}|\times d_v}$ has one row of coefficients
per key. At the start of the block, $\Gamma_a=1$ and $\Zb_a=\mathbf{0}$.
Figure~\ref{fig:depth_block_forward} shows a block with $r=4$ and $b=4$.

An update needs the state only through the predictions $\Kb_l^\top\Xb_l$. We keep two
more tables, $\Sbb:=\Kb_{\mathcal{B}}^\top\Kb_{\mathcal{B}}$ and
$\Pb:=\Kb_{\mathcal{B}}^\top\Xb_a$. A subscript $\mathcal{I}_l$ selects the rows of
the window, and two subscripts select rows and columns.
Eq.~\eqref{eq:block_state} then gives
\begin{equation}
\Kb_l^\top\Xb_l=\Gamma_l\Pb_{\mathcal{I}_l}+\Sbb_{\mathcal{I}_l}\Zb_l,
\qquad
\mathbf{G}_l=\Pib_l^{1/2}\,\Sbb_{\mathcal{I}_l\mathcal{I}_l}\,\Pib_l^{1/2},
\label{eq:block_prediction}
\end{equation}
where $\mathbf{G}_l$ is the weighted Gram matrix of Appendix~\ref{app:conv_impl}. Both
right sides use only the small tables.

\subsection{Forward Pass}

Algorithm~\ref{alg:block-forward} gives the forward pass for one token. As in
Figure~\ref{fig:ddl_transformer_structure}, $\Delta_l$ denotes the prediction error, now with one
row per key in the window. At a block boundary at most $r-1$ earlier
keys are still active. Choosing $b\ge r-1$ places all of them in the
preceding block. The floor of four in $b=\max(4,r-1)$ is empirical
(Appendix~\ref{app:ddl2_block_sweep}). At $r=4$, a block holds at
most seven keys, so $\Sbb$ is $7\times7$ and $\Pb$ and $\Zb_l$ are $7\times d_v$. A
24-layer model has 48 updates and writes the full state 12 times instead of 48.

\paragraph{All four models.}
Algorithm~\ref{alg:block-forward} is written for GDL-2. The other models change only the
window and the two gains (Table~\ref{tab:depth_block_rules}). For the rank-1 models, the
window holds one key, so $\lambda_{\max}(\mathbf{G}_l)=\|\hat{\kb}_l\|_2^2$ and no
eigensolver is needed. GDL uses the penalty
$\lambda_{\mathrm{eff},l}=\bar\lambda_l\|\hat{\kb}_l\|_2^2$ of
Appendix~\ref{app:conv_impl} in place of $\lambda_l$.

\begin{table}[H]
\centering
\DDLReportTableStyle
\caption{Window, step size, and gate of each model in Algorithm~\ref{alg:block-forward}.}
\label{tab:depth_block_rules}
\begin{tabular*}{\linewidth}{@{}l@{\extracolsep{\fill}}cll@{}}
\toprule
\textbf{Model} & \textbf{Window} & \textbf{Step size} $\eta_l$ & \textbf{Gate} $\gamma_l$ \\
\midrule
DDL   & $1$ & $\beta_l$ & $1$ \\
GDL   & $1$ & $\beta_l/(\|\hat{\kb}_l\|_2^2+\lambda_{\mathrm{eff},l}+\varepsilon)$ & $1-\operatorname{clamp}(\eta_l\lambda_{\mathrm{eff},l},0,1-\varepsilon_\gamma)$ \\
DDL-2 & $r$ & $\beta_l/(\lambda_{\max}(\mathbf{G}_l)+\varepsilon)$ & $1$ \\
GDL-2 & $r$ & $\beta_l/(\lambda_{\max}(\mathbf{G}_l)+\lambda_l+\varepsilon)$ & $1-\operatorname{clamp}(\eta_l\lambda_l,0,1-\varepsilon_\gamma)$ \\
\bottomrule
\end{tabular*}
\end{table}

\begin{algorithm}[H]
\caption{GDL-2 with Depth Blocks (Forward)}
\label{alg:block-forward}
\begin{algorithmic}[1]
\Require Initial state $\Xb_0\in\mathbb{R}^{d\times d_v}$, sublayers $\Fb_l$ for $l=0,\ldots,2L-1$, compressors $\mathcal{C}_l$ for $l=0,\ldots,2L$ ($\mathcal{C}_{2L}$ is the readout), window size $r$, block size $b\ge r-1$, window weights $\Pib_l$.
\Ensure Final state $\Xb_{2L}$ and its readout $\xb_{2L}^{\mathrm{in}}$.
\State $a\gets 0$, \ $\Gamma_0\gets 1$, \ $\Zb_0\gets\mathbf{0}$, \ $\xb_0^{\mathrm{in}}\gets\mathcal{C}_0(\Xb_0)$
\For{$l=0$ \textbf{to} $2L-1$}
\State \Comment{\textbf{Phase 1: Run the sublayer}}
\State $\kb_l\gets\Fb_l(\operatorname{RMSNorm}(\xb_l^{\mathrm{in}}))$, \ $\hat{\kb}_l\gets\operatorname{RMSNorm}_{\varepsilon_k}(\kb_l)/\sqrt{d}$ \Comment{Attention or MLP}
\State Compute $\vb_l$, $\beta_l$, and $\lambda_l$ from $\xb_l^{\mathrm{in}}$ \Comment{$\lambda_l=0$ for DDL-2}
\State \Comment{\textbf{Phase 2: Extend the tables}}
\State Append $\hat{\kb}_l$ to $\Kb_{\mathcal{B}}$ and a zero row to $\Zb_l$
\State Add the row and column of $\hat{\kb}_l$ to $\Sbb$, and its row to $\Pb$ \Comment{All rows if $l=a$}
\State \Comment{\textbf{Phase 3: Update the coefficients}}
\State $\mathbf{G}_l\gets\Pib_l^{1/2}\,\Sbb_{\mathcal{I}_l\mathcal{I}_l}\,\Pib_l^{1/2}$ \Comment{$s_l\times s_l$}
\State $\eta_l\gets\beta_l/(\lambda_{\max}(\mathbf{G}_l)+\lambda_l+\varepsilon)$ \Comment{Also store the eigenvector $\mathbf{u}_l$}
\State $\gamma_l\gets 1-\operatorname{clamp}(\eta_l\lambda_l,\,0,\,1-\varepsilon_\gamma)$
\State $\Delta_l\gets\Vb_l-\Gamma_l\Pb_{\mathcal{I}_l}-\Sbb_{\mathcal{I}_l}\Zb_l$ \Comment{$\Vb_l-\Kb_l^\top\Xb_l$, by Eq.~\eqref{eq:block_prediction}}
\State $\Gamma_{l+1}\gets\gamma_l\Gamma_l$, \ $\Zb_{l+1}\gets\gamma_l\Zb_l$
\State $(\Zb_{l+1})_{\mathcal{I}_l}\gets(\Zb_{l+1})_{\mathcal{I}_l}+\eta_l\Pib_l\Delta_l$ \Comment{Only the window rows}
\State \Comment{\textbf{Phase 4: Read the new state}}
\State $\xb_{l+1}^{\mathrm{in}}\gets\mathcal{C}_{l+1}(\Gamma_{l+1}\Xb_a+\Kb_{\mathcal{B}}\Zb_{l+1})$ \Comment{State formed row by row, not stored}
\If{$l$ ends a block}
\State $\Xb_{l+1}\gets\Gamma_{l+1}\Xb_a+\Kb_{\mathcal{B}}\Zb_{l+1}$ \Comment{The only full-state write}
\State Start the next block: $a\gets l+1$, \ $\Gamma_a\gets 1$, \ $\Zb_a\gets\mathbf{0}$, and keep the last $r-1$ keys
\EndIf
\EndFor
\State \Return $\Xb_{2L}$, $\xb_{2L}^{\mathrm{in}}$
\end{algorithmic}
\end{algorithm}

\FloatBarrier

\section{Throughput and Memory Measurements}
\label{app:throughput}

We run all jobs with PyTorch 2.14.1 on one NVIDIA H200. We compare
block sizes at fixed model and window, and architectures at fixed
workload. Models have 24 layers, width 1{,}024,
8 heads of dimension 128, and a vocabulary of 50{,}304, for 353M to 358M parameters. Inputs
are random tokens, weights are FP32, and all phases run under BF16 autocast. We time with CUDA
events, take the median elapsed time, and derive tokens per second. Peak memory is the maximum
allocated over the timed calls. It includes the live model, optimizer state and activations in
training, and the key/value (KV) cache in decode.

A training update is a forward pass, a backward pass, gradient-norm clipping at 1.0, and a
fused AdamW step. Each update covers 16{,}384 tokens. We test three separate (context, batch)
settings, $(1024, 16)$, $(2048, 8)$, and $(4096, 4)$, each in compiled and eager modes. We
time the first update separately, run two more warmups, and time 10 updates. We compile with
\texttt{torch.compile} and enable \texttt{emulate\_\allowbreak precision\_\allowbreak casts} for all compiled models
except Pre-LN.

Inference runs in eager mode at batch sizes 1, 16, and 64. Each prefill of a
2{,}048-token prompt returns the last-token logits and the KV cache. Prefill is timed
over five calls after two warmup calls. Decode begins with eight untimed single-token
steps, followed by five timed runs. Each run performs a fresh prefill of the same prompt,
whose time is excluded from that run's decode timing, and then 128 cached single-token
steps with a fixed random continuation. We compute the mean step time of each run and
report its median across runs separately for runs 1--2 (early) and runs 3--5 (warm).
Batch size divided by step time in seconds gives aggregate tokens/s.

\paragraph{Cross-model comparisons.}
For model $m$ and workload $s$ (phase, batch and context), we
normalize its throughput $T_{m,s}$ by the Pre-LN rate in the same
job $j(m,s)$,
\begin{equation}
  \rho_{m,s}=T_{m,s}/T^{(j(m,s))}_{\text{Pre-LN},s}.
  \label{eq:throughput_normalized}
\end{equation}

We take the median Pre-LN rate across five jobs for compiled
training, three jobs for eager training, and four jobs each for the prefill, early-decode, and
warm-decode measurements. Every ratio uses the unrounded Pre-LN value from the same job, as in
Eq.~\eqref{eq:throughput_normalized}. Higher throughput ratios and lower memory ratios are
preferable. Each remaining model has one measurement per shape
in the cross-model comparison. The window and block sweeps below
are separate experiments with repeated defaults.

\paragraph{Parameter counts and rates.}
DDL-2-Fixed and DDL-CC-EC each have 353{,}873{,}236 parameters. GDL-2-Fixed and
GDL-CC-EC each have 353{,}922{,}436. Learning four logits at each of
48 sublayers adds 192 parameters. Comparing the absolute
rates across our H200 jobs, GDL-2-CLI reaches $1.34\times$ the
training, $1.56\times$ the prefill and $2.20\times$ the warm decode
rate of our LDM implementation at context 2{,}048. These ratios use
batch 8 for compiled training and 16 for inference. LDM has lower
FineWeb-Edu perplexity (12.97 versus 13.08), while GDL-2-CLI has lower
LAMBADA perplexity (16.81 versus 17.32).

\begin{table}[!htbp]
\centering
\DDLReportTableStyle
\caption{Peak memory at context 2{,}048 for compiled training ($B=8$) and eager prefill
($B=16$).}
\label{tab:throughput_memory_summary}
\begin{tabular*}{\linewidth}{@{}l@{\extracolsep{\fill}}cc@{}}
\toprule
\textbf{Model} & \shortstack{\textbf{Training peak}\\GiB (relative)} & \shortstack{\textbf{Prefill peak}\\GiB (relative)} \\
\midrule
Pre-LN & 23.0 (1.00$\times$) & 8.5 (1.00$\times$) \\
\midrule
AttnRes (Full) & 44.7 (1.95$\times$) & 12.7 (1.49$\times$) \\
AttnRes (Block=8) & 29.1 (1.27$\times$) & 9.2 (1.07$\times$) \\
mHC & 41.0 (1.78$\times$) & 9.9 (1.16$\times$) \\
HyperConnections & 40.6 (1.77$\times$) & 9.9 (1.16$\times$) \\
Linear Depth Memory & 39.5 (1.72$\times$) & 21.9 (2.57$\times$) \\
\midrule
\textbf{DDL-CC-EC} & 31.0 (1.35$\times$) & 9.9 (1.16$\times$) \\
\textbf{GDL-CC-EC} & 31.0 (1.35$\times$) & 9.9 (1.16$\times$) \\
\textbf{DDL-TC-EC} & 31.0 (1.35$\times$) & 10.0 (1.17$\times$) \\
\textbf{GDL-TC-EC} & 31.0 (1.35$\times$) & 10.0 (1.17$\times$) \\
\midrule
\textbf{DDL-2-Fixed} & 31.1 (1.35$\times$) & 10.1 (1.18$\times$) \\
\textbf{GDL-2-Fixed} & 31.1 (1.35$\times$) & 10.1 (1.18$\times$) \\
\textbf{GDL-2-CLI} & 31.1 (1.35$\times$) & 10.1 (1.18$\times$) \\
\bottomrule
\end{tabular*}
\DDLTableNote{Entries are peak allocated GiB with the ratio to same-job Pre-LN in parentheses.
Lower ratios are preferable. Pre-LN entries are medians across jobs.}
\end{table}

\begin{table}[!htbp]
\centering
\DDLTableStyle
\caption{Backends used in the throughput and memory measurements.}
\label{tab:throughput_kernels}
\begin{tabular*}{\linewidth}{@{}l@{\extracolsep{\fill}}l@{}}
\toprule
Model & Backend \\
\midrule
Pre-LN Transformer & PyTorch SDPA \\
AttnRes (Full) & Triton \\
AttnRes (Block=8) & Triton \\
HyperConnections & CuTe, four streams \\
mHC & CuTe, four streams \\
Linear Depth Memory & CuTe, FP32 state \\
DDL-CC-EC, GDL-CC-EC & CuTe depth blocks, all phases \\
DDL-TC-EC, GDL-TC-EC & CuTe depth blocks, all phases \\
DDL-2-Fixed, GDL-2-Fixed, GDL-2-CLI & CuTe depth blocks, all phases \\
\bottomrule
\end{tabular*}
\DDLTableNote{\textbf{Notes.} All models use PyTorch scaled dot-product attention (SDPA),
whose kernel PyTorch selects. In untimed warmups, we observed 48 forward and 48 backward CuTe
depth-block calls per monitored training step for each DDL and GDL variant, and 48 forward
calls per prefill or cached token. Linear Depth Memory uses default schedules when tuned
shapes are unavailable. Shared operations may use PyTorch or Triton, and cached DDL
normalization and gates use Triton. GDL variants use a $\lambda$ scale of 0.05. DDL-2-Fixed, GDL-2-Fixed,
and GDL-2-CLI each use a four-key window. CLI initializes the window at the current layer
with sharpness 8.0.}
\end{table}

\FloatBarrier

\subsection{Window And Block Size Sweeps}
\label{app:ddl2_block_sweep}

The window size $r$ bounds the number of key--value pairs in one
correction. The block size $b$ counts consecutive updates between
full-state writes. A 24-layer model makes 48 updates and writes
the full state $\lceil 48/b\rceil$ times. Each block uses at most
$b+r-1$ keys. Increasing $b$ saves writes but enlarges the tables
that the kernel maintains within the block.

\begin{figure}[H]
  \centering
  \includegraphics[width=\linewidth]{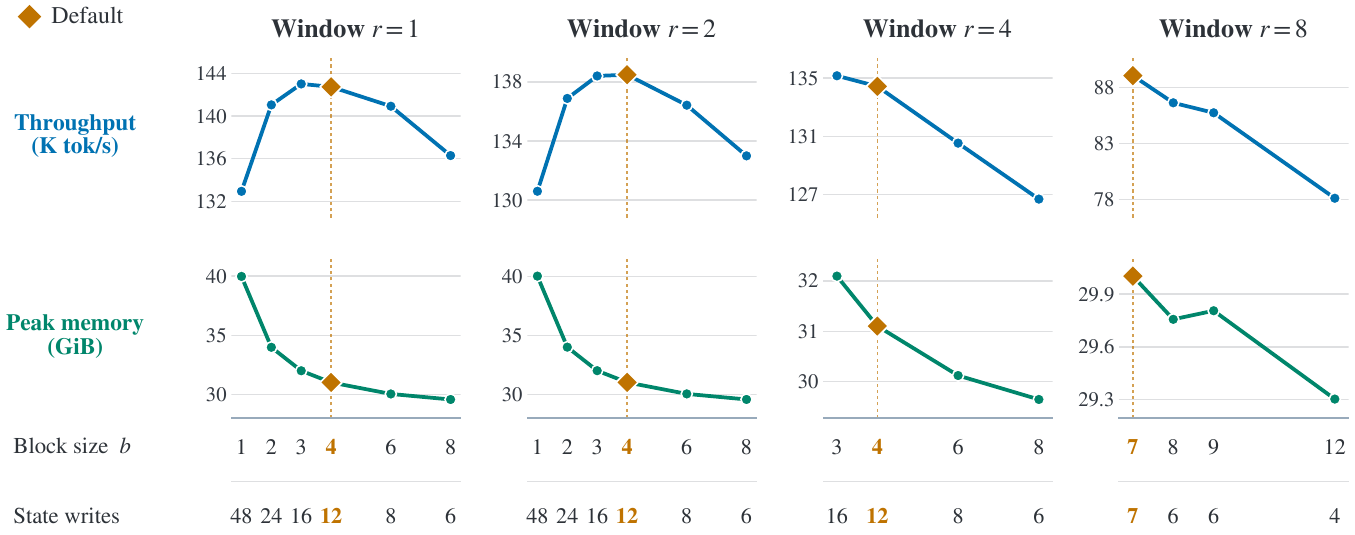}
  \caption{\textbf{Block size controls the cost of writing the state.}
  Each column fixes $r$ for DDL-2-Fixed with CuTe kernels on one H200, with batch
  size 8 and context 2{,}048. The top row divides 16{,}384 tokens by
  the median time for a compiled step over 10 steps after three
  warmups. The bottom row shows peak allocated memory. All points
  satisfy $b\ge r-1$. Diamonds
  mark the default $b=\max(4,r-1)$, averaged over two runs. Other
  points are single runs. Vertical scales differ across columns.}
  \label{fig:ddl2_block_sweep}
\end{figure}

\paragraph{Default block size.}
For DDL-2-Fixed at $r=1$, moving from $b=1$ to $b=4$ increases compiled
throughput by 7.4\% and reduces peak allocation by 22.4\%.
At $r=4$, $b=3$ is 0.54\% faster than $b=4$ but uses 16 state writes
instead of 12 and 0.99~GiB more memory. The default gives the
highest observed rate at $r=2$ and $r=8$. At $r=8$, increasing $b$
from 7 to 12 saves 0.70~GiB and lowers throughput by 12.3\%
(Figure~\ref{fig:ddl2_block_sweep}).

The floor of four is empirical. The constraint $b\ge r-1$ lets one
preceding block supply the entire history. The sweep has only one or
two runs per setting, so small timing differences are uncertain.

\paragraph{Numerical checks.}
Under controlled attention dispatch, the CuTe policy and separate
Triton normalization and gate pass agree exactly on prefill logits,
one cached step and the live cache in all 48 checks. These are
comparisons within each setting. Timed calls use normal dispatch.
In separate DDL-2-Fixed stress tests, all 20 cases at width 1{,}024 meet
the read and gradient tolerances. At width 16, 13 of 20 exceed a
tolerance.

\FloatBarrier

\section{Depth Diagnostics}
\label{app:depth_diagnostics}

We measure how much of a write reaches a later layer, how far the state
moves in the intervening layers, and how later updates and predictions
change when we skip the source. We combine residual-path tracing with
five probes adapted from DepthBench~\citep{wang2026depthbench}.

\subsection{Evaluation Protocol And Residual-Path Tracing}

\paragraph{Checkpoints and evaluation data.}
We evaluate one checkpoint per configuration at step $100{,}000$.
All 19 models have 24 layers, each with one attention update and one MLP
update. We use the same 16 FineWeb-Edu validation windows of 512 tokens
for every checkpoint. Let $T$ contain all token positions and $P$ the
positions with a next token in the same window. We write
\[
  |T|=16\cdot512=8{,}192,\qquad |P|=16\cdot511=8{,}176,\qquad
  \langle f\rangle_U=\frac{1}{|U|}\sum_{t\in U}f(t).
\]
Residual-path tracing runs in FP32; the five DepthBench probes use
BF16 with FP32 reductions. Throughout, Pre-LN refers to the Transformer
with RoPE.

\paragraph{Transport of an individual write.}
We trace the contribution of each sublayer write to subsequent residual
states, conditioning on the quantities realized in the original forward
pass. For the rank-1 DDL update~\citep[Eq.~2.1]{zhang2026deep}, let $k_s$
be a unit key, $v_s$ a target value, and $\beta_s$ the update step. Then
\[
  A_s=I-\beta_s k_s k_s^\top,\qquad
  W_s=\beta_s k_s v_s^\top,\qquad
  X_{s+1}=A_s X_s+W_s.
\]
The contribution of the write at sublayer $a$ to the input of a later
sublayer $b>a$ is
\[
  w_{a\to b}=A_{b-1}\cdots A_{a+1}W_a,\qquad
  w_{a\to a+1}=W_a.
\]
For other architectures, we use the corresponding transport operators and
destination readout to obtain $w_{a\to b}$. We propagate the embedding
contribution separately; when DDL-2 reuses a value within a window, we
attribute it to the sublayer that first wrote that value.

\paragraph{Layer-level aggregation and reconstruction.}
Layer $i$ produces attention and MLP writes at sublayers $2i$ and $2i+1$.
Both contributions are measured at the input to layer $j$'s attention
(sublayer $2j$):
\[
 c^{\rm layer}_{ij}(t)=
 \underbrace{w_{2i\to2j}(t)}_{\text{attention write}}+
 \underbrace{w_{2i+1\to2j}(t)}_{\text{MLP write}},\qquad
 c^{\rm sub}_{ab}(t)=w_{a\to b}(t).
\]
We compute the root-mean-square (RMS) magnitude \emph{after} summing the
attention and MLP contributions, which retains cancellation and
reinforcement between the two writes. As a numerical check, the maximum
relative RMS reconstruction error across Pre-LN and the ten matched
DDL-family checkpoints is below $2.4\times10^{-6}$.

\subsection{Definitions Of The Depth Diagnostics}

\paragraph{Write persistence and long-range contribution.}
For a layer- or sublayer-level path, flatten $c_{ij}(t)$ over its $D$
entries. We define its token-mean RMS magnitude $C_{ij}$, its strength
$R_{ij}$ relative to the first downstream read, and the percentage $S_g$
of total contribution magnitude carried across gaps of at least $g$:
\begin{equation}\label{eq:depth_path_scores}
\begin{aligned}
 C_{ij}&=\left\langle\frac{\|c_{ij}(t)\|_2}{\sqrt D}\right\rangle_T,
 & R_{ij}&=\frac{C_{ij}}{C_{i,i+1}},\\
 S_g&=100\,\frac{\sum_{i<j:\,j-i\ge g}C_{ij}}{\sum_{i<j}C_{ij}},
 & (n,g)&=\begin{cases}(24,6)&\text{layers},\\(48,12)&\text{sublayers}.\end{cases}
\end{aligned}
\end{equation}
Indices range from $0$ to $n-1$. Figure~\ref{fig:depth_diagnostics}A
visualizes $R_{ij}$; Table~\ref{tab:depth_inventory} reports $S_g$ at
both resolutions. Because Pre-LN transports each write unchanged,
$R_{ij}=1$ for all $i<j$ in that architecture.

\paragraph{Angular distance across depth.}
In the state plots, layer $b$ denotes the state $h_b(t)$ after $b$
complete layers. Layer 0 is the input and layer 12 is halfway through
the network. For interventions we index the operations from zero, so
skipping source $i$ bypasses the update from $h_i$ to $h_{i+1}$.

We flatten each state to $z_b(t)=\operatorname{vec}h_b(t)$. For DDL
and GDL we include all value channels and exclude the key--value history.
For HyperConnections and mHC we include all residual streams. AttnRes
uses the depth-attention read. Linear Depth Memory uses the residual
stream, including its final read at layer 24, and excludes the memory
and covariance. Each angle compares states within one checkpoint. Cross-model
comparisons depend on these choices of representation.

For $0\le b<c\le24$, we compute the angle separately at each token
and average over all 8{,}192 positions in $T$. For a gap $g$, we average the $25-g$ pairs separated
by $g$ layers.
\begin{equation}\label{eq:depth_angle_score}
\begin{aligned}
  \widehat z_b(t)&=\frac{z_b(t)}{\max(\|z_b(t)\|_2,10^{-12})},\\
  \theta_{b,c}&=\frac{1}{\pi}\left\langle
  \arccos\!\left(\operatorname{clip}_{[-1,1]}
  \bigl(\widehat z_b(t)^\top\widehat z_c(t)\bigr)\right)\right\rangle_T,\\
  \bar\theta_g&=\frac{1}{25-g}\sum_{b=0}^{24-g}\theta_{b,b+g},
  \qquad \mathrm{Angle}=\bar\theta_1 .
\end{aligned}
\end{equation}
For a single pair of nonzero vectors, $0$ denotes alignment, $0.5$
orthogonality, and $1$ opposite directions. The distance ignores
changes in norm.

\paragraph{Sensitivity of later updates to an earlier skip.}
To measure functional dependence at a fixed layer gap, we rerun the model
with both sublayers of source layer $i$ bypassed, denoting rerun
quantities by the superscript $(-i)$. All later updates are recomputed.
For $I=\{0,\ldots,11\}$, define
\begin{equation}\label{eq:depth_skip_score}
\begin{aligned}
 \delta_j&=z_{j+1}-z_j,
 & \delta_j^{(-i)}&=z_{j+1}^{(-i)}-z_j^{(-i)},\\
 Q_{ij}&=\left\langle
   \frac{\|\delta_j^{(-i)}(t)-\delta_j(t)\|_2}
        {\max(\|\delta_j(t)\|_2,10^{-8})}\right\rangle_T,
 & \mathrm{Skip}&=\operatorname{median}_{i\in I}Q_{i,i+6}.
\end{aligned}
\end{equation}
A value $Q_{ij}=0.5$ means that skipping layer $i$ changes layer
$j$'s update by half its original norm on average
(Figure~\ref{fig:depth_diagnostics}B). The skip follows each
architecture's state semantics: DDL retains its incoming state and DDL-2
also retains its key--value history; HyperConnections and mHC bypass both
routers; Linear Depth Memory retains its memory; AttnRes (Full) omits both
skipped outputs from later reads; and AttnRes (Block=8) inserts zero into the
corresponding group.

\paragraph{Loss-based pruning and layer-order sensitivity.}
Let $y_t$ be the observed next token, $p_{24}$ the intact model's
predictive distribution, and $L=\mathcal L(p_{24})$ its next-token
negative log-likelihood. We compare $L$ with the loss $L_{-i}$ after
skipping layer $i$ and with $L_{i\leftrightarrow i+1}$ after swapping
adjacent layers:
\begin{equation}\label{eq:depth_loss_scores}
\begin{aligned}
 \mathcal L(p)&=-\langle\log p(y_t\mid t)\rangle_P,\\
 \Delta L_i &= L_{-i}-L,
 &\mathrm{Pruning}&=\operatorname{median}_{i\in I}\Delta L_i,\\
 s_i&=\frac{|L_{i\leftrightarrow i+1}-L|}{L},
 &\mathrm{Swap}\,(\%)&=100\,\operatorname{median}_{0\le i<23}s_i .
\end{aligned}
\end{equation}
Pruning is a signed increase in negative log-likelihood, measured in
nats per token. The swap exchanges both layer parameters and persistent
buffers; for Linear Depth Memory, the memory read and write sites remain at their
original depths.

\paragraph{Predictive agreement across depth (logit lens).}
We apply the checkpoint's final readout $r$ to each state $h_b$,
including its usual compression or stream aggregation, normalization,
and vocabulary projection. Let $p_b$ be the resulting distribution and
$F_b$ its five highest-probability tokens:
\[
 p_b(\cdot\mid t)=\operatorname{softmax}\!\big(r(h_b(t))\big),\qquad
 F_b(t)=\operatorname{Top}_5\!\big(p_b(\cdot\mid t)\big).
\]
We evaluate intermediate predictions using next-token cross-entropy,
KL divergence from the final distribution, and top-five overlap:
\begin{equation}\label{eq:depth_lens_scores}
\begin{aligned}
 \mathrm{CE}_b&=\mathcal L(p_b),\qquad \mathrm{CE}_{24}=L,\\
 K_b&=\left\langle\sum_v p_{24}(v\mid t)
       \log\frac{p_{24}(v\mid t)}{p_b(v\mid t)}\right\rangle_P,\\
 O_b&=100\left\langle\frac{|F_b(t)\cap F_{24}(t)|}{5}\right\rangle_P .
\end{aligned}
\end{equation}
Here $v$ ranges over vocabulary tokens. Table~\ref{tab:depth_inventory}
reports $O_{12}$. For reference, a $20\%$ overlap corresponds to one
shared token between the two top-five sets on average.

\subsection{Matched Analysis Of Gated And Ungated DDL Variants}

\paragraph{Pairing and comparison sets.}
We compare each ungated checkpoint ($U$) with its gated counterpart
($G$) in five configurations (Table~\ref{tab:persistence_dependence}).
The rank-1 comparisons use $s_\lambda=0.05$ for CC, CC-EC, and TC-EC,
and $s_\lambda=0.10$ for TC. The fifth comparison pairs DDL-2-CLI
with GDL-2-CLI. For write strength and skip response at gaps
$g=1,\ldots,12$, we use the same 12 sources $i\in I=\{0,\ldots,11\}$ at every gap.
For long-range comparisons we use
\[
 \mathcal F=\{(i,j):0\le i<j<24,\ j-i\ge6\},\qquad
 |\mathcal F|=\sum_{g=6}^{23}(24-g)=171.
\]
Across the five pairs, this yields $5\cdot171=855$ matched
source--destination cells.

\begin{table}[!htbp]
\centering
\DDLReportTableStyle
\caption{\textbf{Effect of gating in five matched configurations.}
Medians over source layers 0--11 for one checkpoint per configuration,
without the gate (plain) and with it ($+\lambda$).}
\label{tab:persistence_dependence}
\begin{tabular*}{\linewidth}{@{}l@{\extracolsep{\fill}}cccccc@{}}
\toprule
 & \multicolumn{2}{c}{\textbf{Write strength}}
 & \multicolumn{2}{c}{\textbf{Skip response}}
 & \multicolumn{2}{c}{\textbf{Loss increase}} \\
\cmidrule(lr){2-3}\cmidrule(lr){4-5}\cmidrule(lr){6-7}
\textbf{Configuration} & plain & $+\lambda$ & plain & $+\lambda$ & plain & $+\lambda$ \\
\midrule
DDL-CC    & 0.881 & 0.548 & 0.496 & 0.492 & 0.272 & 0.190 \\
DDL-TC    & 0.915 & 0.469 & 0.390 & 0.403 & 0.261 & 0.172 \\
DDL-CC-EC & 0.856 & 0.612 & 0.474 & 0.546 & 0.175 & 0.234 \\
DDL-TC-EC & 0.881 & 0.561 & 0.405 & 0.432 & 0.210 & 0.213 \\
DDL-2-CLI  & 0.874 & 0.469 & 0.480 & 0.515 & 0.192 & 0.213 \\
\bottomrule
\end{tabular*}
\DDLTableNote{Write strength and skip response are measured six layers downstream.
Loss increase is the change in next-token negative log-likelihood (nats per token) after skipping the source.}
\end{table}

\paragraph{Write strength decays faster with the gate.}
For all 855 long-range cells, $R_{ij}$ is smaller in the gated
checkpoint. To summarize decay across depth, we fit a per-layer
retention factor $\rho$ by least squares to the log of median write
strength over gaps $g=1,\ldots,12$:
\[
 r_g=\operatorname{median}_{i\in I} R_{i,i+g},\qquad
 \log r_g\approx a+(g-1)\log\rho,\qquad
 h_{1/2}=\frac{\log(1/2)}{\log\rho}.
\]
Across the five gated checkpoints, the fitted decay $1-\rho$ is
$8$--$15\%$ per layer, corresponding to a write-strength half-life of
approximately four to eight layers. At gap 12, gated checkpoints retain
$18$--$39\%$ of their initial write strength, compared with
$83$--$89\%$ for ungated checkpoints.

In ungated models, about half the decay by gap 12 occurs by gap 3.
In rank-1 DDL the erase acts along one key. GDL also scales the
entire state by $\gamma_l$ (Eq.~\eqref{eq:gddl_impl_update}).

\paragraph{Sublayer-scale attenuation.}
The first read and the read six layers downstream are separated by ten
sublayer updates. If the carry factor alone explains the additional
decay, its implied fractional attenuation per sublayer is
\[
 \alpha_{\rm implied}=1-\left(\frac{r_6^{G}}{r_6^{U}}\right)^{1/10}.
\]
For the three rank-1 pairs with $s_\lambda=0.05$, this estimate is
$3.3$--$4.6\%$. The implementation gives
$\alpha_l\approx\beta_l\bar\lambda_l/(1+\bar\lambda_l)$, or
$4.8\%$ when $\beta_l=1$ and $\bar\lambda_l=0.05$
(Appendix~\ref{app:conv_impl}). At a separation of 12 sublayers,
gating reduces write strength for all 60 MLP sources and 58 of 60
attention sources. The exceptions are attention writes from layers 0
and 2 in the DDL-2-CLI pair.

\paragraph{A larger initial write can offset faster decay.}
The absolute contribution depends on both the first write and the
fraction retained.
\[
 \frac{C_{ij}^{G}}{C_{ij}^{U}}
 =\underbrace{\frac{C_{i,i+1}^{G}}{C_{i,i+1}^{U}}}_{\text{ratio of first writes}}
  \underbrace{\frac{R_{ij}^{G}}{R_{ij}^{U}}}_{\text{ratio of retained fractions}}.
\]
At gap six, gating reduces retention in all 60 comparisons and
absolute contribution in 33. GDL-CC-EC starts with larger writes at
all 12 sources and still contributes more at nine. At gaps of six or
more layers, gating reduces the absolute contribution in 719 of 855
cells. The median falls by $35$--$66\%$ in four pairs and rises in CC-EC.

\paragraph{Skip sensitivity is less affected than pathwise retention.}
For a checkpoint, let
$m(M)=\operatorname{median}_{(i,j)\in\mathcal F}M_{ij}$. Across the
five pairs, the ratios of checkpoint-level medians fall in the ranges
\[
 \operatorname{range}\!\left(\frac{m(R^{G})}{m(R^{U})}\right)
 \approx[0.24,0.52],\qquad
 \operatorname{range}\!\left(\frac{m(Q^{G})}{m(Q^{U})}\right)
 \approx[0.92,1.17].
\]
Gating increases $Q_{ij}$ in 440 of 855 cells. Across the ten matched
checkpoints and Pre-LN, the median skip response at gap 12 is
$37$--$60\%$ of its gap-1 value.

\paragraph{The cost of skipping an early layer.}
Gating raises the cost of skipping 6 of the first 12 layers in CC,
3 in TC, 8 in CC-EC, 7 in TC-EC, and 6 in the CLI pair.
The median falls for CC and TC, rises for CC-EC and CLI, and changes
by just $0.003$ nats per token for TC-EC (Table~\ref{tab:persistence_dependence}).

\FloatBarrier

\subsection{Results For All Checkpoints}

\begin{table}[!htbp]
\centering
\DDLReportTableStyle
\renewcommand{\arraystretch}{1.02}
\caption{\textbf{Residual paths and DepthBench measurements by checkpoint.}
Path shares give the percentage of total contribution magnitude at gaps of
at least six layers or twelve sublayers.}
\label{tab:depth_inventory}
\begin{tabular*}{\linewidth}{@{}l@{\extracolsep{\fill}}rrrrrrr@{}}
\toprule
& \multicolumn{2}{c}{\textbf{Long-range share (\%)}}
& \multicolumn{5}{c}{\textbf{DepthBench probes}} \\
\cmidrule(lr){2-3}\cmidrule(lr){4-8}
\textbf{Model} & Layer & Sublayer & Angle & Skip & Pruning & Swap (\%) & Top-5 (\%) \\
\midrule
Pre-LN               & 44.5 & 40.2 & 0.110 & 0.361 & 0.066 & 1.0 & 8.5 \\
HyperConnections     & 28.3 & 24.8 & 0.217 & 0.657 & 0.394 & 9.5 & 13.4 \\
mHC                  & 43.3 & 34.1 & 0.326 & 1.189 & 1.626 & 19.1 & 8.8 \\
Linear Depth Memory  & 55.5 & 45.8 & 0.099 & 0.421 & 0.105 & 3.7 & 10.6 \\
AttnRes (Full)       & 40.6 & 30.6 & 0.187 & 0.531 & 0.307 & 3.0 & 0.2 \\
AttnRes (Block=8)    & 45.9 & 36.1 & 0.167 & 0.328 & 0.081 & 3.8 & 1.1 \\
\midrule
DDL-TC ($d_v=1$)     & 45.3 & 42.9 & 0.113 & 0.456 & 0.142 & 1.5 & 13.9 \\
DDL-CC               & 50.2 & 47.6 & 0.102 & 0.496 & 0.272 & 4.5 & 22.6 \\
GDL-CC     & 41.1 & 37.7 & 0.117 & 0.492 & 0.190 & 2.5 & 13.2 \\
DDL-TC               & 54.1 & 50.9 & 0.139 & 0.390 & 0.261 & 3.9 & 28.9 \\
GDL-TC     & 37.2 & 34.0 & 0.139 & 0.403 & 0.172 & 2.5 & 29.6 \\
DDL-CC-EC            & 46.7 & 43.5 & 0.107 & 0.474 & 0.175 & 2.5 & 22.5 \\
GDL-CC-EC  & 41.5 & 38.0 & 0.118 & 0.546 & 0.234 & 3.1 & 24.0 \\
DDL-TC-EC            & 53.2 & 49.7 & 0.122 & 0.405 & 0.210 & 2.9 & 21.1 \\
GDL-TC-EC  & 42.5 & 39.2 & 0.123 & 0.432 & 0.213 & 2.4 & 15.9 \\
\midrule
DDL-2-Fixed                 & 53.0 & 50.1 & 0.124 & 0.536 & 0.370 & 5.4 & 26.2 \\
GDL-2-UniformInit & 37.1 & 32.8 & 0.135 & 0.521 & 0.244 & 4.5 & 15.2 \\
DDL-2-CLI             & 49.2 & 45.8 & 0.107 & 0.480 & 0.192 & 4.0 & 20.7 \\
GDL-2-CLI   & 34.6 & 30.4 & 0.115 & 0.515 & 0.213 & 3.5 & 17.4 \\
\bottomrule
\end{tabular*}
\DDLTableNote{Layer and Sublayer use $S_6$ and $S_{12}$ in Eq.~\eqref{eq:depth_path_scores}.
Angle averages the 24 adjacent-layer distances (Eq.~\eqref{eq:depth_angle_score}).
Skip uses gap 6 (Eq.~\eqref{eq:depth_skip_score}). Skip and Pruning use sources 0--11.
Pruning is in nats per token and Swap covers 23 adjacent pairs (Eq.~\eqref{eq:depth_loss_scores}).
Top-5 reports $O_{12}$ (Eq.~\eqref{eq:depth_lens_scores}).}
\end{table}

\FloatBarrier
\subsection{Correction Rank And Prediction Loss}
\label{app:correction_rank}

\paragraph{Correction matrix.}
We examine one token and one sublayer at a time. For the normalized
keys $\Kb_l$ used in the forward pass, let
$\Delta_l=\Vb_l-\Kb_l^\top\Xb_l$ and $\Bb_l=\eta_l\Pib_l\Delta_l$.
Equation~\eqref{eq:actual_correction} gives $\Ub_l=\Kb_l\Bb_l$.
We measure $\Ub_l$ before any residual branch scaling and use
the forward pass's actual carry factor $\gamma_l$, including its
lower bound. Subtracting $\Xb_l$ would include the effect of the gate.
Using only the injected values $\eta_l\Kb_l\Pib_l\Vb_l$ would omit
the subtraction of $\eta_l\Kb_l\Pib_l\Kb_l^\top\Xb_l$.

\paragraph{Spectrum in value space.}
For these models $\Ub_l$ has size $1{,}024\times4$. We can compute
its singular values from a $4\times4$ matrix. Write $\Sbb_l$ for
the Gram matrix of the active normalized keys. Then
\begin{equation}
  \Sbb_l=\Kb_l^\top\Kb_l,\qquad
  \Ub_l^\top\Ub_l
  =(\Kb_l\Bb_l)^\top\Kb_l\Bb_l
  =\Bb_l^\top\Sbb_l\Bb_l.
  \label{eq:correction_gram}
\end{equation}
The weights already appear in $\Bb_l$, so $\Sbb_l$ is unweighted.
We form it directly from the keys. In the block algorithm it equals
the active submatrix of the Gram matrix in Appendix~\ref{app:block_state}.
The weighted matrix $\Pib_l^{1/2}\Sbb_l\Pib_l^{1/2}$ serves another
purpose. Its largest eigenvalue enters the step size in
Algorithm~\ref{alg:block-forward}.

Suppress $l$ and write the thin singular value decomposition as
$\Ub=\Pb\boldsymbol{\Sigma}\Qb^\top$. Since $\Pb^\top\Pb=\Ib$,
\[
 \Ub^\top\Ub=\Qb\boldsymbol{\Sigma}^2\Qb^\top,\qquad
 \sigma_i(\Ub)=\sqrt{\mu_i},\qquad
 p_i=\frac{\mu_i}{\sum_j\mu_j},
\]
where $\boldsymbol{\Sigma}$ contains the singular values on its diagonal
and $\mu_1\ge\cdots\ge\mu_4\ge0$ are the eigenvalues of
$\Ub^\top\Ub$. Thus $p_i$ is the energy fraction of component $i$.
The eigenvalues of $\Kb^\top\Kb$ likewise give the squared singular
values of $\Kb$. They cannot determine the correction spectrum alone.
For example, keep two orthonormal keys and equal weights. If the two
error rows coincide and are nonzero, the correction has rank 1.
If the rows are orthogonal and nonzero, it has rank 2. Both cases
have $\Sbb=\Ib_2$ and assume a nonzero step size.

\paragraph{Optimality of the rank-1 projection.}
For any unit vector $\qb\in\RR^{d_v}$ and column $\ab\in\RR^d$,
orthogonality gives
\[
  \|\Ub-\ab\qb^\top\|_F^2
  =\|\Ub\|_F^2-\|\Ub\qb\|_2^2+\|\Ub\qb-\ab\|_2^2 .
\]
At fixed $\qb$ the last term vanishes for $\ab=\Ub\qb$.
Maximizing $\|\Ub\qb\|_2^2=\qb^\top\Ub^\top\Ub\qb$ therefore
minimizes the error. A leading eigenvector $\qb_1$ attains the
maximum $\mu_1$, giving the rank-1 correction and its norm-matched (rescaled) version
\begin{equation}
   \Ub^{[1]}=\Ub\qb_1\qb_1^\top,\qquad
   \widehat{\Ub}^{[1]}=\Ub^{[1]}/\sqrt{p_1}.
   \label{eq:rank_one_edit}
\end{equation}
The minimum squared error is $\sum_{i>1}\mu_i$, proving
Eq.~\eqref{eq:tail_energy}. The norm-matched control keeps
$\|\widehat{\Ub}^{[1]}\|_F=\|\Ub\|_F$ while removing the other
directions. For singular values 4 and 3, this rescales the leading
value from 4 to $\sqrt{4^2+3^2}=5$. A zero correction needs no intervention.

\paragraph{Intervention protocol.}
We use six step-100{,}000 CC-EC checkpoints on the same 16
FineWeb-Edu windows as the other depth diagnostics. Each window
has 512 tokens and 511 next-token targets. Each model therefore
contributes $8{,}192\times48=393{,}216$ corrections and 8{,}176
predictions per forward pass. We subtract the unmodified loss of
each window from its loss under intervention, then average the
16 differences. Positive values mean worse predictions.

\begin{table}[H]
  \centering
  \DDLReportTableStyle
  \caption{Correction energy and loss under joint projection.
  Median and mean summarize $E_{>1}$ per correction. Pooled divides total
  discarded energy by total energy. Top two averages $p_1+p_2$ per
  correction. Rank 1 keeps only the leading direction of each
  correction. Norm-matched rescales that direction to the original
  Frobenius norm (Eq.~\eqref{eq:rank_one_edit}). NLL and changes in
  NLL are in nats per predicted token.}
  \label{tab:correction_results}
  \begin{tabular*}{\linewidth}{@{}l@{\extracolsep{\fill}}rrrrrrr@{}}
  \toprule
  & &\multicolumn{3}{c}{Outside rank 1 (\%)} & \multicolumn{1}{c}{Top two} & \multicolumn{2}{c}{$\Delta$NLL, all sites}\\
  \cmidrule(lr){3-5}\cmidrule(l){7-8}
  Model & NLL & Median & Mean & Pooled & (\%) & Rank 1 & Norm-matched\\
  \midrule
DDL-CC-EC & 2.69292 & 0.000 & 0.000 & 0.000 & 100.000 & --- & --- \\
GDL-CC-EC & 2.69329 & 0.000 & 0.000 & 0.000 & 100.000 & --- & --- \\
\midrule
DDL-2-Fixed & 2.70624 & 0.941 & 3.818 & 2.665 & 99.752 & $+0.15095$ & $+0.14839$ \\
DDL-2-CLI & 2.67982 & 0.024 & 2.026 & 1.264 & 99.976 & $+0.06500$ & $+0.06555$ \\
GDL-2-UniformInit & 2.69716 & 1.451 & 4.155 & 2.318 & 99.694 & $+0.33847$ & $+0.45568$ \\
GDL-2-CLI & 2.69464 & 0.131 & 1.282 & 0.422 & 99.969 & $+0.03513$ & $+0.03582$ \\
  \bottomrule
  \end{tabular*}
  \DDLTableNote{The first two models are native rank-1 controls. Their
  corrections already have zero energy beyond the first component.
  Baseline NLL here uses the diagnostic windows, a subset of validation.}
\end{table}

\paragraph{Two different interventions.}
In each of 48 separate passes we edit one sublayer at every token
and let all other sublayers compute their usual corrections.
In one additional pass we edit both sublayers in every layer
(Table~\ref{tab:correction_results}). Each edit uses the state at
that point in the new forward pass. We replace $\Bb_l$ by
$\Bb_l\qb_1\qb_1^\top$ and retain the available key and value history.
We repeat both experiments with the rescaling in
Eq.~\eqref{eq:rank_one_edit}. We compute the norm of the correction
immediately before the local edit, including the effects of earlier
edits. A model trained with one key would have a different history.

\begin{table}[H]
  \centering
  \DDLCompactTableStyle
  \caption{Mean component shares and the largest single-site increase
  in NLL for each model. Newest is the mean weight on the current key
  at the 45 sites with all four keys available. We choose the site
  using ordinary projection and report both interventions there.
  Rank 1 and Norm-matched are defined as in
  Table~\ref{tab:correction_results}.}
  \label{tab:component_shares}
  \begin{tabular*}{\linewidth}{@{}l@{\extracolsep{\fill}}rrrrrlrr@{}}
  \toprule
  & \multicolumn{4}{c}{Mean energy share (\%)} & & & \multicolumn{2}{c}{$\Delta$NLL}\\
  \cmidrule(lr){2-5}\cmidrule(l){8-9}
  Model & $p_1$ & $p_2$ & $p_3$ & $p_4$ & Newest (\%) & Site & Rank 1 & Norm-matched\\
  \midrule
DDL-2-Fixed & 96.1822 & 3.5702 & 0.2317 & 0.0159 & 25.0 & MLP~1 & $+0.01023$ & $+0.00873$ \\
DDL-2-CLI & 97.9744 & 2.0021 & 0.0234 & 0.0001 & 70.0 & Attn.~21 & $+0.04677$ & $+0.04806$ \\
GDL-2-UniformInit & 95.8450 & 3.8488 & 0.2969 & 0.0092 & 30.4 & MLP~1 & $+0.32117$ & $+0.32462$ \\
GDL-2-CLI & 98.7183 & 1.2504 & 0.0303 & 0.0011 & 66.3 & Attn.~18 & $+0.01949$ & $+0.01927$ \\
  \bottomrule
  \end{tabular*}
\end{table}
\end{document}